\documentclass{article}
\usepackage[utf8]{inputenc}
\usepackage[T1]{fontenc}
\usepackage{graphicx}
\usepackage{booktabs}
\usepackage{amsmath,amssymb,amsfonts}
\usepackage{amsthm}
\newtheorem{proposition}{Proposition}
\usepackage{microtype}
\usepackage{xcolor}
\usepackage{colortbl}
\usepackage{url}
\usepackage[hidelinks]{hyperref}

\usepackage[preprint]{icml2027}
\hypersetup{pdfsubject={}}
\usepackage[capitalize,noabbrev]{cleveref}
\crefname{appendix}{Appendix}{Appendices}
\Crefname{appendix}{Appendix}{Appendices}
\crefname{proposition}{Proposition}{Propositions}
\usepackage{multirow}
\usepackage{array}
\usepackage{makecell}
\usepackage{wrapfig}
\usepackage{placeins}
\usepackage{enumitem}
\usepackage{needspace}
\usepackage{tikz}
\usepackage{pgfplots}
\usetikzlibrary{arrows.meta,positioning,calc,fit,backgrounds}
\pgfplotsset{compat=1.18}

\definecolor{GroupRow}{RGB}{247,247,247}
\definecolor{OursRow}{HTML}{BFD8F2}
\definecolor{SameSupRow}{RGB}{255,255,255}
\definecolor{SameSupHead}{RGB}{242,242,242}
\definecolor{ExtraSupHead}{RGB}{247,247,247}
\newcommand{\method}{\mbox{GO-Flow}}

\newcommand{\best}[1]{\textbf{#1}}
\newcommand{\second}[1]{\underline{#1}}
\DeclareRobustCommand{\oursbox}[1]{{\setlength{\fboxsep}{1pt}\colorbox{OursRow}{#1}}}

\newcommand{\rev}[1]{#1}
\newcommand{\revf}[1]{#1}
\definecolor{revmaroon}{RGB}{128,0,0}

\renewcommand{\topfraction}{0.92}
\renewcommand{\bottomfraction}{0.7}

\renewcommand{\textfraction}{0.06}
\renewcommand{\floatpagefraction}{0.68}

\icmltitlerunning{GO-Flow: Positive-Only Graph Learning from Conditional Flow Fields}

\begin{document}

\twocolumn[
\icmltitle{GO-Flow: Positive-Only Graph Learning from Conditional Flow Fields}

\begin{icmlauthorlist}
\icmlauthor{Ofir Gilad}{}
\hspace{1.5em}
\icmlauthor{Inon Baluka}{}
\hspace{1.5em}
\icmlauthor{Andrei Sharf}{}
\hspace{1.5em}
\icmlauthor{Moshe Eliasof}{}
\par\vspace{0.6ex}
{\normalfont Ben-Gurion University of the Negev, Israel}
\end{icmlauthorlist}

\icmlkeywords{positive-unlabeled learning, link prediction, flow matching, graph neural networks}

\vskip 0.3in
]

\makeatletter\global\icml@noticeprintedtrue\makeatother

\begin{abstract}
In many graph prediction problems, observed positives are reliable while unobserved objects are ambiguous: a missing edge may be an undiscovered relation. We study positive-only graph learning, where the model is fit from observed positives alone, with no negative or unlabeled training examples. We introduce \method{}, which fits a conditional flow \emph{only} on observed positives and ranks candidates by contrasting conditional and background densities. With per-dataset selection on sampled validation non-edges, \method{} improves over the learned one-class baselines on all eight link-prediction datasets and compares favorably with the positive-only baselines on seven, and extends to drug--target interaction and node ranking. Methods that also train on negative or unlabeled examples remain stronger in some regimes but degrade when hidden positives are labeled negative.
\end{abstract}

\section{Introduction}
\label{sec:intro}

Graph-learning problems often contain an asymmetry in the available labels: positive observations are reliable, while the status of the remaining graph objects is uncertain. In link prediction, an observed edge confirms a relation, but a missing edge may simply be undiscovered. In node prediction, observed positives identify members of a target class, while many other nodes remain unresolved. This ambiguity is common in discovery settings such as drug--target interaction (DTI) \citetext{\citealp{Peng2017ScreeningDI}\revf{; \citealp{nguyen2026graphdti}}}, knowledge-graph completion \citetext{\citealp{3600270.3600879}\revf{; \citealp{li2025kgc}}}, citation discovery \citep{10.1007/s00799-020-00288-2,long2024recommendingmissedcitationsidentified}, and graph positive--unlabeled learning \citep{3692070.3694282}.

Learned rankers commonly resolve this ambiguity by labeling the remainder. Link predictors sample non-edges as negatives, and positive--unlabeled (PU) methods keep the remainder in the objective as unlabeled examples. Both train on the objects whose status is uncertain, and when some of them are undiscovered positives, the labels they supply are partly incorrect, as our contamination experiment in \Cref{sec:pair-information} illustrates. In this work, we instead fit the model on the observed positives alone and rank the remaining candidates without training on them.

Prior work offers valuable tools for this setting. PU learning characterizes when positive and unlabeled data identify a classifier and how to estimate its risk \citep{10.1145/1401890.1401920,3294771.3294931,MORDELET2014201}, and graph PU methods extend it to nodes under heterophily \citep{3692070.3694282} and to edge-incomplete link prediction \citep{10.1609/aaai.v39i17.33966}; these methods, however, train on the unlabeled candidates. One-class methods are the closest supervision match and estimate the support or compactness of positive examples \citep{6790022,10.1023/B:MACH.0000008084.60811.49,pmlr-v80-ruff18a}, but a candidate relation depends on both endpoints and their neighborhoods \citep{3327345.3327423,3540261.3540954}, and membership in a fixed positive region need not capture this conditional structure. Work on out-of-distribution detection, a different topic, shows that generative likelihood is confounded by background statistics and that a ratio against a background model corrects it \citep{nalisnick2019deepgenerativemodelsknow,3454287.3455604}, and conditional flow matching (CFM) learns conditional densities without simulating the flow during training \citep{lipman2023flowmatchinggenerativemodeling,tong2024improvinggeneralizingflowbasedgenerative}. Ranking graph objects by what their graph context adds to a positive-only conditional density connects these lines of work, and it is the idea we develop here.

\begin{figure*}[t]
\begin{center}
\begin{tikzpicture}[x=1cm,y=1cm,>=Latex,font=\footnotesize]

\colorlet{obsblue}{blue!70!black}
\colorlet{obsfill}{blue!14}
\colorlet{candred}{red!75!black}
\colorlet{candfill}{red!14}
\colorlet{unkgray}{black!40}
\colorlet{ctxviol}{violet!75!black}
\colorlet{ctxfill}{violet!12}
\colorlet{nullgray}{black!45}

\tikzset{
  obsedge/.style={draw=obsblue, line width=0.8pt},
  obsnode/.style={circle, draw=obsblue, fill=obsfill, line width=0.6pt, minimum size=3.0mm, inner sep=0pt},
  candedge/.style={draw=candred, dashed, line width=0.8pt},
  candnode/.style={circle, draw=candred, fill=candfill, line width=0.6pt, minimum size=3.0mm, inner sep=0pt},
  stepmark/.style={circle, draw=black!45, text=black!60, font=\tiny\bfseries, inner sep=0.9pt, minimum size=3.4mm},
  stage/.style={->, line width=1.4pt, black!30},
  sym/.style={font=\scriptsize, inner sep=1pt},
  tag/.style={font=\tiny, text=black!55, inner sep=0pt},
  ndot/.style={circle, fill=black!35, minimum size=1.3mm, inner sep=0pt},
  vdot/.style={circle, fill=ctxviol, minimum size=1.3mm, inner sep=0pt}
}

\foreach \k/\xx in {1/1.65,2/5.25,3/8.85,4/12.40}{ \node[stepmark] at (\xx,3.12) {\k}; }
\draw[stage] (3.28,1.65) -- (3.66,1.65);
\draw[stage] (6.88,1.65) -- (7.26,1.65);
\draw[stage] (10.46,1.65) -- (10.84,1.65);

\node[obsnode] (g1) at (0.45,2.25) {};
\node[obsnode] (g2) at (1.00,2.70) {};
\node[obsnode] (g3) at (1.25,1.90) {};
\node[obsnode] (g4) at (0.55,1.30) {};
\node[obsnode] (g5) at (1.95,2.55) {};
\node[obsnode] (g6) at (2.60,2.15) {};
\node[obsnode] (g7) at (2.25,1.25) {};
\node[obsnode] (g8) at (2.90,1.55) {};
\node[candnode] (gc) at (1.55,0.80) {};
\draw[obsedge] (g1)--(g2)--(g3)--(g1)--(g4);
\draw[obsedge] (g5)--(g6)--(g8)--(g7);
\draw[obsedge] (gc)--(g4);
\draw[obsedge] (gc)--(g7);
\draw[candedge] (g3)--(g5);
\node[sym] at (1.65,0.30) {$\textcolor{obsblue}{\mathcal P_{\rm train}}\;\;\textcolor{candred}{\mathcal C}$};

\fill[ctxfill] (5.00,2.32) ellipse [x radius=0.48, y radius=0.46];
\node[obsnode] (p1) at (5.22,2.62) {};
\node[obsnode] (p2) at (5.25,2.02) {};
\node[candnode] (pu) at (4.05,2.32) {};
\node[obsnode, draw=candred] (pv) at (4.82,2.32) {};
\draw[obsedge] (pv)--(p1); \draw[obsedge] (pv)--(p2);
\draw[candedge] (pu)--(pv);
\node[tag] at (4.55,1.72) {pair};

\fill[ctxfill] (4.55,0.95) ellipse [x radius=0.62, y radius=0.44];
\node[obsnode] (q1) at (4.10,1.18) {};
\node[obsnode] (q2) at (5.00,1.18) {};
\node[obsnode] (q3) at (4.12,0.70) {};
\node[obsnode] (q4) at (5.00,0.70) {};
\node[candnode] (qi) at (4.55,0.95) {};
\draw[obsedge] (qi)--(q1); \draw[obsedge] (qi)--(q2); \draw[obsedge] (qi)--(q3); \draw[obsedge] (qi)--(q4);
\node[tag] at (4.55,0.30) {node};

\foreach \xx/\op in {6.02/25,6.16/60,6.30/35,6.44/70,6.58/45}{
  \filldraw[draw=candred, fill=candred!\op, line width=0.35pt] (\xx,1.94) rectangle ++(0.12,0.12);
}
\foreach \xx/\op in {6.02/50,6.16/25,6.30/65,6.44/35,6.58/55}{
  \filldraw[draw=ctxviol, fill=violet!\op, line width=0.35pt] (\xx,1.30) rectangle ++(0.12,0.12);
}
\node[sym, text=candred] at (6.36,2.28) {$z_1$};
\node[sym, text=ctxviol] at (6.36,1.08) {$c$};
\draw[->, black!55, line width=0.5pt] (5.45,1.62) -- (5.94,1.66);

\foreach \xx/\yy in {7.55/1.80,7.72/1.45,7.88/1.92,7.95/1.58,7.62/1.62,7.80/1.28,8.02/1.76,7.70/2.02}{
  \node[ndot] at (\xx,\yy) {};
}
\node[tag] at (7.78,0.95) {$z_0$};
\foreach \dy in {-0.10,0.00,0.10}{
  \draw[ctxviol, line width=0.8pt, ->] (8.10,1.72+\dy) .. controls (8.70,1.80+\dy) and (9.20,2.40+0.4*\dy) .. (9.72,2.38+0.3*\dy);
}
\foreach \yy in {0.78,1.05,1.32}{
  \draw[nullgray, dashed, line width=0.7pt, ->] (8.10,1.55) .. controls (8.70,1.45) and (9.10,\yy+0.10) .. (9.66,\yy);
}
\foreach \xx/\yy in {9.86/2.42,9.98/2.30,10.06/2.46,9.92/2.52,10.12/2.34,10.00/2.40}{
  \node[vdot] at (\xx,\yy) {};
}
\foreach \xx/\yy in {9.85/0.72,10.10/0.95,9.95/1.22,10.20/1.40,9.80/1.05,10.15/0.62}{
  \node[circle, draw=nullgray, fill=white, minimum size=1.3mm, inner sep=0pt, line width=0.4pt] at (\xx,\yy) {};
}
\node[sym, text=ctxviol] at (8.80,2.42) {$c$};
\node[sym, text=nullgray] at (8.78,0.92) {$\varnothing$};
\node[sym] at (8.85,0.30) {$v_\theta$};

\begin{scope}[shift={(11.05,0.45)}]
  \fill[ctxfill] (0.65,0) -- plot[domain=0.65:2.05, samples=60, smooth]
    (\x,{1.85*exp(-((\x-1.35)*(\x-1.35))/0.06)}) -- (2.05,0) -- cycle;
  \draw[nullgray, dashed, line width=0.7pt] plot[domain=0:2.70, samples=50, smooth]
    (\x,{0.60*exp(-((\x-1.10)*(\x-1.10))/0.90)});
  \draw[ctxviol, line width=1.0pt] plot[domain=0.65:2.05, samples=60, smooth]
    (\x,{1.85*exp(-((\x-1.35)*(\x-1.35))/0.06)});
  \draw[->, black!60, line width=0.45pt] (0,0) -- (2.78,0);
  \draw[candred, line width=0.8pt] (1.42,-0.06) -- (1.42,0.06);
  \node[sym, text=candred] at (1.42,-0.18) {$z_1$};
  \draw[{Latex[length=1.2mm]}-{Latex[length=1.2mm]}, line width=0.6pt] (1.42,0.57) -- (1.42,1.66);
  \node[sym] at (1.68,1.12) {$s$};
  \node[sym, text=ctxviol] at (1.02,1.90) {$c$};
  \node[sym, text=nullgray] at (2.42,0.36) {$\varnothing$};
\end{scope}

\end{tikzpicture}
\caption{\textbf{Overview of \method{}.} (1)~Only observed positives (blue) fit the model, and candidates (red) stay unlabeled. (2)~Each object yields a target $z_1$ (red) and a graph context $c$ (violet). (3)~One conditional flow transports noise $z_0$ to targets given $c$ and given the null context $\varnothing$. (4)~A candidate relation is scored by the gap $s$ between the density of its target under its context and under the null context.}
\label{fig:paradigm}
\end{center}
\end{figure*}
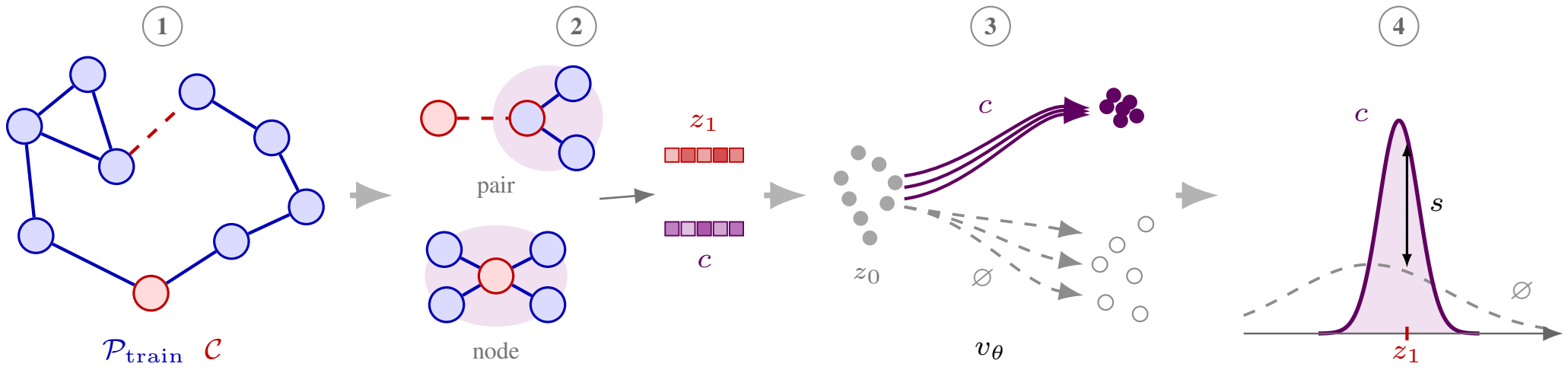

\textbf{Our approach.}
We introduce \method{} (\textbf{G}raph learning from \textbf{O}bserved positives with conditional \textbf{Flow}s), a method for positive-only graph learning whose graph objects may be relations or nodes. The guiding idea is that a true relation makes the attributes of one endpoint more plausible in the graph context of the other. The endpoints are the two nodes $u$ and $v$ of a candidate pair; in the cross-endpoint construction, the target is the attributes of $u$ and the context is the representation of $v$ from a graph encoder trained jointly with the flow, and both directions are averaged. \method{} fits one conditional flow on observed positives only, trained with conditional flow matching, and, by occasionally hiding the context during training, also learns the background density of targets without context. It then scores a candidate relation by how much its graph context raises the density of its target over this background, as illustrated in \Cref{fig:paradigm}; for nodes, the target is the attributes of a node, the context its graph representation, which aggregates its neighbors and, through the residual connection, also contains its own attributes, and the same family of readouts applies. We prove that ranking by this conditional-to-background contrast is Bayes-optimal when non-relations pair a target with an independent context, and that at full weight it equals the pointwise mutual information of the positive distribution. Empirically, a better fit of the positive density does not by itself rank better, whereas the contrast does. \method{} also fuses this score with a positive-only structural encoding (PSE) of the candidate, with a fusion weight selected on validation, and we ablate both components.

\Needspace{6\baselineskip}
\textbf{Contributions.}
Our main contributions are as follows:
\begin{itemize}[leftmargin=*,itemsep=1pt,topsep=2pt]
\item We study positive-only graph learning, in which the trainable parameters are fit from observed positives while the unlabeled candidates stay out of the objective, and we instantiate it for relations and nodes in \Cref{sec:method}.
\item We introduce \method{}, which fits a conditional flow on observed positives and scores candidates by a conditional-to-background contrast that is Bayes-optimal under a stated model of non-relations and equals the pointwise mutual information of the positive distribution at full weight, as we prove in \Cref{prop:pmi}. \rev{Conditional flow matching \citep{lipman2023flowmatchinggenerativemodeling}, the contrastive field term \citep{stoica2025contrastive}, conditioning dropout \citep{ho2022classifierfreediffusionguidance}, and likelihood ratios to a background model \citep{3454287.3455604} are inherited; what is new for graphs is the cross-endpoint construction, in which the target is the attributes of one endpoint and the context the jointly trained representation of the other, the null-context density of the same flow as the background of the contrast, which needs no second model, and standard structural features computed and fused in rank space without any negative label.}
\item We show that positive-density quality and ranking are distinct objectives: minibatch optimal-transport coupling raises held-out positive log-likelihood on all five tested graphs yet lowers the area under the ROC curve (ROC-AUC) on four of them, as we report in \Cref{sec:analysis}.\revf{\ Our ablations in \Cref{sec:analysis} also show that the conditional-to-background contrast, rather than conditional flow matching alone, produces the ranking signal of the flow.}
\item Across eight link-prediction datasets, \method{} compares favorably with the positive-only baselines on seven with per-dataset model selection, and on the four DTI families it improves over the strongest positive-only baseline on each family and compares favorably with the published PU methods on three, as we show in \Cref{sec:main-results,sec:dti-main}; the PU, sampled-negative, contamination, and hard-negative comparisons of \Cref{sec:pair-information} characterize when extra supervision helps, and \Cref{app:roadmap} maps every appendix to these questions.\revf{\ For nodes, we evaluate node positive--unlabeled ranking and, with one recipe fixed in advance, 45 class-as-positive discovery tasks from eight graphs, as we report in \Cref{sec:main-results,sec:analysis}.}
\end{itemize}

\section{Related Work}
\label{sec:related}

\textbf{Positive-unlabeled and one-class learning.}
PU learning assumes labeled positives together with unlabeled examples. nnPU stabilizes empirical risk estimation for flexible models \citep{3294771.3294931}, while Bagging-PU trains ensembles against different subsets of the unlabeled data \citep{MORDELET2014201}. On graphs, GPL studies node-level PU learning under heterophily \citep{3692070.3694282}, while PULL treats unconnected node pairs as unlabeled candidates and introduces latent variables for edge-incomplete link prediction \citep{10.1609/aaai.v39i17.33966}. These methods use the unlabeled candidates during training, whereas \method{} fits its trainable parameters from observed positives only. One-class methods provide the closest supervision match: OC-SVM \citep{6790022}, isolation forest \citep{4781136}, Deep SVDD \citep{pmlr-v80-ruff18a}, and OCGNN \citep{10.1007/s00521-021-05924-9} estimate the support or compactness of positive examples. These methods offer a principled account of what positives alone determine. Nonetheless, they score a candidate by its position relative to a fixed positive region, whereas \method{} scores how much the graph context of a candidate raises the density of its target.

\textbf{Flow matching and likelihood-based scoring.}
Flow matching learns a velocity field that transports a base distribution to the data distribution without simulating the flow's ordinary differential equation during training \citep{lipman2023flowmatchinggenerativemodeling}. Optimal-transport couplings and reflow modify the geometry of this transport and are commonly studied for generative quality and sampling efficiency \citep{tong2024improvinggeneralizingflowbasedgenerative,liu2022flowstraightfastlearning}. Continuous normalizing flows recover likelihoods through the instantaneous change-of-variables formula \citep{3327757.3327764}. Likelihood alone is not always a useful discriminative score: generative models can assign high likelihood to out-of-distribution inputs because of background input statistics \citep{nalisnick2019deepgenerativemodelsknow} and input complexity \citep{serra2020inputcomplexityoutofdistributiondetection}. Likelihood ratios against a background model reduce this effect \citep{3454287.3455604}, and diffusion likelihoods can also serve directly as classifiers \citep{li2023diffusion}. Positive-only data arise in many applications where only confirmed positives are available: species distribution models are fit from presence-only records \citep{10.1145/1015330.1015412,pmlr-v202-cole23a}, recommender systems learn from implicit feedback in which only positive interactions are observed \citep{4781145}, and GeoCFM uses positive-only conditional flow matching to sample mineral occurrences from geophysical images \citep{eliasof2026geocfm}. Distinctively, in this paper we focus on positive-only learning on graphs, where \method{} applies the background idea conditionally on graph context: for a candidate relation, it compares the conditional density of the target with its background density under a null context.

\textbf{Graph link prediction.}
Modern link predictors combine learned node representations with structural information about the candidate pair\revf{\ \citep{sun2026gnnlink}}. SEAL learns from enclosing subgraphs \citep{3327345.3327423}; BUDDY uses precomputed subgraph sketches for scalable prediction \citep{chamberlain2023graphneuralnetworkslink}; NCNC studies how graph incompleteness affects common-neighbor features and learns to complete the missing structure \citep{wang2024neuralcommonneighborcompletion}; and LPFormer learns pairwise encodings with attention \citep{10.1145/3637528.3672025}. These methods are trained with sampled negatives, as is SGDiff, which scores a candidate by the likelihood of its enclosing subgraph under a diffusion model \citep{li2024subgraphbaseddiffusionmodel}. HeaRT replaces easy random negatives at evaluation time with heuristic-related hard negatives, producing a more demanding ranking test \citep{3666122.3666291}. BGRL \citep{thakoor2023largescalerepresentationlearninggraphs} provides a negative-free representation baseline and helps test whether the gain comes from the relation score or from the graph encoder alone.

\section{Positive-Only Graph Learning with \method{}}
\label{sec:method}

Positive-only graph learning starts from a set of graph objects whose positive members are observed and whose remaining members are unlabeled candidates. Let $G=(V,E_{\rm train})$ be the observed graph, with $n=|V|$ nodes, node attributes $\mathbf{X}\in\mathbb R^{n\times d_x}$, and observed edges $E_{\rm train}$, and let $\Omega(G)$ denote the objects to be ranked: in this paper, $\Omega(G)$ is either a set of nodes or a set of node pairs. Let $\mathcal P_{\rm train}\subset\Omega(G)$ be the observed positives, which are the edges $E_{\rm train}$ themselves for relations and a subset of $V$ for nodes, and $\mathcal C\subset\Omega(G)$ the candidate set. \method{} fits its trainable parameters using $\mathcal P_{\rm train}$ only. Each positive object induces a target--context pair $(z_1,c)$, and the learned conditional flow scores a candidate by the conditional density of its target, optionally contrasted with its background density under a null context. The task enters through the construction of the target and context, while the training objective and the family of readouts are shared.

\rev{\Cref{fig:arch} in \Cref{app:protocol} shows how the encoder, the flow, the background density, and the structural encoding fit together.} Relation ranking is the primary instantiation and requires an additional pair construction, which we spell out in \Cref{sec:method-flow,sec:method-ranking}. For node prediction, $\Omega(G)=V$ and a positive node $i$ yields $(z_1,c)=(\mathbf{X}[i],\mathbf{H}[i])$, with $\mathbf{H}$ computed as below. Candidate nodes are scored with the readouts of \Cref{eq:ratio}, and model selection picks $w=0$, the conditional log-density, on both node graphs; we give the node protocol in \Cref{app:node-dti}. \method{} also fuses its score with a positive-only structural encoding (PSE) of the candidate, which we define in \Cref{sec:method-ranking}; for nodes, the PSE counts walks into the observed positives, as we detail in \Cref{app:prior}.

\textbf{Notation.} Bold capitals denote matrices, and $\mathbf{Z}[u]$ is the row of $\mathbf{Z}$ for node $u$. For vectors, $\|\cdot\|_2$ is the Euclidean norm, $\odot$ the elementwise product, $\Vert$ concatenation, and $|\cdot|$ the elementwise absolute value; $\operatorname{tr}$ is the trace of a square matrix, $\mathbb E$ the expectation, $\mathcal N(0,\mathbf{I}_d)$ the standard Gaussian on $\mathbb R^d$, and $U[0,1]$ the uniform distribution on $[0,1]$.

\subsection{Positive-Only Conditional Modeling}
\label{sec:method-flow}

\textbf{Relation instantiation: graph representation and positive pairs.}
For relation prediction, candidate pairs form the set $\mathcal C$ and are not assigned labels in the training objective. We encode the observed graph as
\begin{equation}
\mathbf{H}=\operatorname{Enc}(G,\mathbf{X})\in\mathbb R^{n\times d_h},
\label{eq:graph-encoding}
\end{equation}
where $\mathbf{H}[u]$ is the graph-conditioned representation of node $u$. The encoder is optimized jointly with the velocity field. Self-loops are removed, but the residual connection still adds $\mathbf{X}[u]$ to
$\mathbf{H}[u]$. Training edges stay in the message-passing graph, whereas validation and test pairs are kept out of it, so no evaluated pair contributes its own edge to its context, as we detail in \Cref{app:protocol}.

Each observed positive relation defines target--context examples $(z_1,c)$ with $z_1\in\mathbb R^{d_z}$ and $c\in\mathbb R^{d_c}$, whose construction we give in \Cref{sec:method-ranking}. For every example we draw
$z_0\sim\mathcal N(0,\mathbf{I}_{d_z})$ and $t\sim U[0,1]$, set
$z_t=(1-t)z_0+t z_1$, and train the conditional velocity field
$v_\theta:\mathbb R^{d_z}\times[0,1]\times\mathbb R^{d_c}\rightarrow\mathbb R^{d_z}$, with trainable parameters $\theta$, by minimizing
\begin{equation}
\mathcal L_{\rm CFM}
=
\mathbb E_{(z_1,c),z_0,t}
\left[
\left\|
v_\theta(z_t,t,c)-(z_1-z_0)
\right\|_2^2
\right].
\label{eq:cfm}
\end{equation}
No sampled non-edge or unlabeled candidate pair enters \Cref{eq:cfm}. Following Contrastive Flow Matching
\citep{stoica2025contrastive}, we retain a small field correction built from positive tuples,
\begin{equation}
\mathcal L
=
\mathcal L_{\rm CFM}
-
\lambda\,
\mathbb E
\left[
\left\|
v_\theta(z_t,t,c)-(\tilde z_1-\tilde z_0)
\right\|_2^2
\right],
\label{eq:cfm-contrastive}
\end{equation}
where $(\tilde z_0,\tilde z_1)$ is formed by permuting source--target tuples within the positive
minibatch and $\lambda$ is a small weight, a hyperparameter listed in \Cref{app:hparams}. This term contrasts positive tuples without declaring any candidate pair negative, and we analyze how it shifts the velocity field in \Cref{app:protocol}.

\textbf{Conditional and null contexts.}
A positive density can be high for two different reasons: the candidate relation may explain the target, or the target may simply be common among positives. The ranking score should separate these effects. During training we therefore replace $c$ by a distinguished null context $\varnothing$ with probability $0.2$, which we call conditioning dropout. The same velocity field then defines both the conditional density $p_\theta(z\mid c)$, which measures the target in the context of the candidate relation, and the background density $p_\theta(z\mid\varnothing)$, which measures how plausible the target is without relation-specific information.

\subsection{Scoring and the Relation Instantiation}
\label{sec:method-ranking}

\textbf{Conditioning a relation.}
The main parameterization predicts across the endpoints of an observed relation. For each positive
edge $(u,v)$, cross-endpoint conditioning creates
\begin{equation}
(z_1,c)=(\mathbf{X}[u],\mathbf{H}[v]),
\qquad
(z_1,c)=(\mathbf{X}[v],\mathbf{H}[u]).
\label{eq:cross-endpoint}
\end{equation}
Each direction asks whether the attributes of one endpoint are compatible with the graph context of
the other. We also use joint conditioning, a symmetric parameterization, on datasets where it validates better (\Cref{app:cond}).
For any representation matrix $\mathbf{Z}\in\mathbb R^{n\times d}$, define $\phi(\mathbf{Z},u,v)\in\mathbb R^{2d}$ as
\begin{equation}
\phi(\mathbf{Z},u,v)=
\left[
\mathbf{Z}[u]\odot \mathbf{Z}[v]
\,\Vert\,
\left|\mathbf{Z}[u]-\mathbf{Z}[v]\right|
\right].
\label{eq:joint-descriptor}
\end{equation}
Joint conditioning uses $z_1=\phi(\mathbf{X},u,v)$ and $c=\phi(\mathbf{H},u,v)$, so $d_z=2d_x$ and $d_c=2d_h$, whereas cross-endpoint conditioning has $d_z=d_x$ and $d_c=d_h$.

\textbf{From conditional density to a candidate score.}
For a fixed context $c$, the velocity field defines
\begin{equation}
\frac{\mathrm d z(t)}{\mathrm d t}=v_\theta(z(t),t,c).
\label{eq:flow-ode}
\end{equation}
With $p_0=\mathcal N(0,\mathbf{I}_{d_z})$ and $z(t)$ the solution of \Cref{eq:flow-ode} with $z(1)=z_1$, continuous change of variables gives
\begin{equation}
\log p_\theta(z_1\mid c)
=
\log p_0(z(0))
-
\int_0^1
\operatorname{tr}\!
\left(
\tfrac{\partial v_\theta}{\partial z}(z(t),t,c)
\right)\!
\mathrm dt,
\label{eq:cnf-density}
\end{equation}
computed with $20$ Euler steps and two Hutchinson probes, which estimate the trace stochastically \citep{DBLP:conf/iclr/GrathwohlCBSD19}, on attributes compressed by principal component analysis (PCA) to $64$ standardized dimensions, as we detail in \Cref{app:protocol}; readouts that avoid this integration are in \Cref{app:qcost} and runtimes in \Cref{app:runtime}. The conditional log-density alone still rewards targets that are likely regardless of the candidate context. We therefore use
\begin{equation}
\begin{gathered}
r_w(z_1,c)
=
\log p_\theta(z_1\mid c)
-
w\log p_\theta(z_1\mid\varnothing),\\
w\in\{0, 0.25, 0.5, 0.75, 1\}.
\end{gathered}
\label{eq:ratio}
\end{equation}
We call $r_w$ the conditional-to-background contrast; it is the core scoring principle of \method{}. At $w=0$ it is the conditional log-density, at $w=1$ it retains only the evidence that the candidate context adds beyond the null context, and intermediate values interpolate between the two. If positives are selected completely at random, $r_1$ is the pointwise mutual information of the positive distribution, and ranking by $r_w$ is Bayes-optimal when non-relations pair a target drawn from a marginal proportional to $p(z_1)^w$ with an independent context, where $p$ is the distribution of positive target--context pairs, as we prove in \Cref{prop:pmi} of \Cref{app:theory}. \rev{This is the interpretation of the score under that model of non-relations, not a ranking guarantee for real graphs: there, the independence of target and context holds only approximately and the target marginal of non-relations is unknown, which is why $w$ is selected on validation rather than derived (\Cref{app:theory}).}

For relation prediction, the node-pair score averages the two directed scores under cross-endpoint conditioning, or
scores the symmetric pair once under joint conditioning:
\begin{equation}
s_w(u,v)
=
\begin{cases}
\begin{aligned}[t]
&\tfrac{1}{2}\big[r_w(\mathbf{X}[u],\mathbf{H}[v])\\[-0.5mm]
&\quad+r_w(\mathbf{X}[v],\mathbf{H}[u])\big],
\end{aligned}
& \text{cross-endpt.}, \\[2mm]
r_w\!\left(\phi(\mathbf{X},u,v),\phi(\mathbf{H},u,v)\right),
& \text{joint}.
\end{cases}
\label{eq:pair-score}
\end{equation}

\textbf{Explicit pairwise structure through a positive-only encoding.}
The context $\mathbf{H}[v]$ is a node-level representation, and scores built from node-level representations do not always distinguish pairs that differ only in the structure between them \citep{3540261.3540954}. \method{} therefore adds a parameter-free positive-only structural encoding (PSE) of the pair. Its 13 coordinates are standard structural features: path counts of length $2$ to $4$ between the endpoints, as in the Katz and local-path indices \citep{katz1953new,PhysRevE.80.046122}, endpoint degrees \citep{10.1145/956863.956972}, and random-walk return probabilities, as in random-walk structural encodings \citep{dwivedi2022graphneuralnetworkslearnable,3600270.3601324,3692070.3692285}. We compute them from the observed graph alone, mask walks through the candidate edge \citep{10.1145/3616855.3635786}, and average their ranks over the candidate set into a PSE score $\psi(u,v)$, so no weight is learned and no pair is labeled negative; we motivate each choice in \Cref{app:prior}. With $\operatorname{rk}_{\mathcal C}(\cdot)\in[0,1]$ the normalized rank among the candidates in $\mathcal C$, \method{} ranks candidates by
\begin{equation}
\begin{gathered}
S_\alpha(u,v)
=
(1-\alpha)\operatorname{rk}_{\mathcal C}\!\left(s_w(u,v)\right)\\
+\,
\alpha\operatorname{rk}_{\mathcal C}\!\left(\psi(u,v)\right),
\quad
\alpha\in\{0,0.25,0.5,0.75\},
\end{gathered}
\label{eq:fusion}
\end{equation}
where the fusion weight $\alpha$ is a hyperparameter selected on validation and $\alpha=0$ recovers the flow score $s_w$. We ablate both components in \Cref{sec:analysis}.

\textbf{Training supervision and model selection.}
All trainable encoder and flow parameters are fit using observed positive objects only: observed edges in the relation experiments and observed positive nodes in the node experiments. Neither sampled non-edges nor unlabeled candidates are training examples in \Cref{eq:cfm,eq:cfm-contrastive}. The main protocol selects the encoder, the conditioning parameterization and its implementation, the readout and its weight, the number of reflow steps, and the fusion weight $\alpha$ by validation ROC-AUC on held-out positives and sampled validation non-edges. We therefore use \emph{positive-only training} for the supervision that fits the learned parameters, not for model selection. \rev{This limits the setting: without trusted validation non-edges, one configuration fixed in advance gives up $0.061$ ROC-AUC on average relative to per-dataset selection, while still improving over every positive-only baseline on average (\Cref{app:selection}).}

\section{Experiments}
\label{sec:experiments}

In this section, we evaluate \method{} on relation and node ranking from observed positives. Our experiments address four questions: (Q1) does \method{} rank relations and nodes better than positive-only baselines; (Q2) does it transfer to DTI discovery; (Q3) how does it compare with methods that also train on unlabeled candidates or sampled negatives, and when do these labels hurt; and (Q4) which of its components produce its ranking signal?

\textbf{Baselines.}
We compare \method{} with three categories of baselines, grouped by the pair information used for fitting: (1) \emph{positive-only methods}, namely feature cosine similarity, the Adamic--Adar common-neighbor index \citep{ADAMIC2003211}, 3-path counts on bipartite graphs \citep{kovacs2019network}, PSE-only, OC-SVM, isolation forest, and Deep SVDD/OCGNN, which receive the same observed positives as \method{} and assess whether the conditional flow improves on parameter-free scores and one-class objectives; (2) \emph{PU methods}, namely Naive PU, which labels all unlabeled candidates negative \citep{10.1145/1401890.1401920}, nnPU, Bagging-PU, PULL, and GPL for nodes, which also train on the unlabeled candidates and measure what this information adds; and (3) \emph{sampled-negative methods}, namely SEAL, BUDDY, LPFormer, and NCNC, which train on non-edges labeled negative. Their encoder selection, code sources, and hyperparameters are detailed in \Cref{app:baselines}; main-text tables report means over three held-out seeds (ten for the contamination study), with population standard deviations in the appendix.

\textbf{Datasets.}
Relation prediction uses eight link-prediction datasets: two citation graphs (Cora and CiteSeer \citep{10.1609/aimag.v29i3.2157}), two knowledge graphs (UMLS \citep{10.1145/1273496.1273551} and WN18RR \citep{3504035.3504256}), two bipartite biomedical association graphs (DISEASES gene--disease \citep{PLETSCHERFRANKILD201583} and Drug--Disease \citep{Gottlieb2011PREDICTAM}), and two protein interaction graphs (PPI \citep{3294771.3294869} and Ohmnet \citep{10.1093/bioinformatics/btx252}). Node prediction uses node PU ranking on Cora and CiteSeer and a class-as-positive study of 45 tasks from eight graphs. We provide the datasets and protocols in \Cref{app:data}.

\subsection{Relation and Node Ranking}
\label{sec:main-results}

\begin{table*}[t]
\caption{\textbf{\method{} is competitive with positive-only baselines.} ROC-AUC $\uparrow$, all rows fit on observed positives only; \oursbox{blue} marks \method{}, best in \textbf{bold}, second \underline{underlined}; 3-path is defined only on bipartite graphs; standard deviations are reported in \Cref{app:fullp0}.}
\label{tab:mainlink-revised}
\begin{center}
\small\renewcommand{\arraystretch}{0.95}
\setlength{\tabcolsep}{2.4pt}
\begin{tabular}{lccccccccc}
\toprule
Method & Cora & CiteSeer & UMLS & WN18RR & DISEASES & Drug--Disease & PPI & Ohmnet & Avg. \\
\midrule
\rowcolor{GroupRow}\multicolumn{10}{l}{\textit{Parameter-free scores}} \\
Feature cosine & \second{.763} & .833 & .781 & .573 & .522 & .518 & .473 & .620 & .635 \\
Adamic--Adar & .718 & .664 & \second{.923} & .565 & .500 & .500 & .867 & \second{.882} & .702 \\
3-path & -- & -- & -- & -- & \second{.914} & \best{.825} & -- & -- & -- \\
PSE-only & .695 & .592 & .856 & \second{.735} & .708 & \second{.800} & \second{.884} & .870 & \second{.768} \\
\midrule
\rowcolor{GroupRow}\multicolumn{10}{l}{\textit{Learned one-class models}} \\
OC-SVM & .743 & \second{.876} & .420 & .651 & .653 & .503 & .462 & .750 & .632 \\
Isolation forest & .529 & .572 & .808 & .573 & .687 & .503 & .527 & .864 & .633 \\
Deep SVDD / OCGNN & .680 & .673 & .815 & .541 & .796 & .661 & .800 & .759 & .716 \\
\midrule
\rowcolor{OursRow}\textbf{\method{} (Ours)} & \best{.913} & \best{.935} & \best{.937} & \best{.751} & \best{.920} & .797 & \best{.889} & \best{.894} & \best{.880} \\
\bottomrule
\end{tabular}
\end{center}
\end{table*}
\textbf{Link prediction.}
As \Cref{tab:mainlink-revised} shows, \method{} compares favorably with the positive-only baselines on seven of eight datasets and improves over the learned one-class baselines on all eight, with an average ROC-AUC of $0.880$ compared with $0.768$ for the strongest positive-only baseline. For instance, on Cora \method{} reaches $0.913$, compared with $0.763$ for the next method, and the 3-path count is higher only on Drug--Disease. A negative-free BGRL encoder scored by endpoint cosine similarity is below \method{} on Cora and CiteSeer (\Cref{app:controls}).

\textbf{Node ranking.}
We report node PU ranking in \Cref{app:node-dti}. \method{} is competitive with the positive-only baselines on both graphs, reaching $0.925$ on Cora and $0.924$ on CiteSeer, $0.024$ above the strongest positive-only baseline on Cora and on par with feature cosine on CiteSeer. Bagging-PU, which also trains on the unlabeled candidates, remains higher at $0.956$ and $0.932$, and we discuss our reimplementation of GPL in \Cref{app:reimpl}.

\subsection{Drug--Target Interaction}
\label{sec:dti-main}

\begin{table*}[t]
\caption{\textbf{\method{} improves over the positive-only baselines, and is competitive with the PU methods.} ROC-AUC $\uparrow$ under the PUDTI protocol \citep{Peng2017ScreeningDI}; PU results as published; best in \textbf{bold}, second \underline{underlined}; standard deviations are reported in \Cref{app:node-dti}.}
\label{tab:dti-main-revised}
\begin{center}
\small\renewcommand{\arraystretch}{0.95}
\setlength{\tabcolsep}{4.2pt}
\begin{tabular}{lccccc}
\toprule
Method & Enzyme & Ion channel & GPCR & Nuclear receptor & Avg. \\
\midrule
\rowcolor{GroupRow}\multicolumn{6}{l}{\textit{Positive-only baselines}} \\
Strongest positive-only baseline & .798 & .825 & .790 & \rev{.738} & .788 \\
\midrule
\rowcolor{GroupRow}\multicolumn{6}{l}{\textit{Published PU methods}} \\
WNN-GIP \citep{vanLaarhoven2013PredictingDI} & .861 & .775 & .872 & .839 & .837 \\
PUDT-Lan \citep{10.1016/j.neucom.2016.03.080} & .884 & .831 & .878 & \rev{\second{.885}} & .870 \\
PUDTI \citep{Peng2017ScreeningDI} & \second{.898} & \second{.875} & \second{.894} & \best{.907} & \second{.894} \\
\midrule
\rowcolor{OursRow}\textbf{\method{} (Ours)} & \rev{\best{.963}} & \rev{\best{.966}} & \rev{\best{.954}} & \rev{.854} & \rev{\best{.934}} \\
\bottomrule
\end{tabular}
\vspace{-2mm}
\end{center}
\end{table*}
DTI discovery is a second relation-ranking domain in which an unobserved pair need not be a true negative. We evaluate on the four families of \citet{10.1093/bioinformatics/btn162} under the PUDTI protocol and report the results in \Cref{tab:dti-main-revised}. \method{} improves over the positive-only baselines on all four families, by \rev{$0.165$} on Enzyme, \rev{$0.141$} on Ion channel, \rev{$0.164$} on GPCR, and \rev{$0.116$} on Nuclear receptor, and compares favorably with the published PU methods on three of the four, with an average ROC-AUC of \rev{$0.934$} compared with $0.894$ for PUDTI; on Nuclear receptor, the smallest family, PUDTI is higher ($0.907$ against \rev{$0.854$}). One of the two settings of \method{} also compares favorably in mean reciprocal rank (MRR) and Hits@10 on three of the four families (\Cref{app:dti-ranking}), with all settings in \Cref{app:node-dti}.

\subsection{Methods with Additional Pair Information}
\label{sec:pair-information}

We next compare with methods that train on more pair information, first under their standard protocols and then under controlled changes to the reliability of negative labels.

\textbf{Edge-incomplete graphs.}
PULL is the closest graph PU method because it learns from the unlabeled candidates directly. On PULL's own candidate sets for Cora-full \citep{bojchevski2018deepgaussianembeddinggraphs}, PubMed \citep{10.1609/aimag.v29i3.2157}, and the chameleon, crocodile, and Facebook graphs \citep{10.1093/comnet/cnab014}, with missing-edge ratio $m=0.10$, the fraction of edges removed from the observed graph, \method{} exceeds PULL on PubMed and crocodile, is on par on chameleon, and is lower on Cora-full and Facebook, and the same pattern holds at $m=0.20$ (\Cref{tab:pull-full} in \Cref{app:pull}).

\textbf{PU and sampled-negative methods.}
In \Cref{tab:additional-pairs-revised}, \method{} remains within $0.024$ to $0.057$ ROC-AUC of the strongest method with additional pair information on five of six datasets; on WN18RR, sampled negatives add a much larger gain.

\begin{table*}[t]
\caption{\textbf{\method{} is competitive with methods that use additional pair information.} ROC-AUC $\uparrow$; each heading states the training signal; standard deviations in \Cref{app:fullp0}.}
\label{tab:additional-pairs-revised}
\begin{center}
\small\renewcommand{\arraystretch}{0.95}
\setlength{\tabcolsep}{6pt}
\begin{tabular}{lcccccc}
\toprule
Method & Cora & CiteSeer & UMLS & WN18RR & PPI & Ohmnet \\
\midrule
\rowcolor{GroupRow}\multicolumn{7}{l}{\textit{Positives and unlabeled candidates}} \\
Naive PU & .764 & .779 & .985 & .744 & .888 & .904 \\
nnPU & .737 & .743 & .964 & .666 & .888 & .897 \\
Bagging-PU & .845 & .858 & .994 & .755 & .908 & .915 \\
\midrule
\rowcolor{GroupRow}\multicolumn{7}{l}{\textit{Positives and sampled negatives}} \\
SEAL & .889 & .861 & .987 & .930 & .913 & .933 \\
BUDDY & .945 & .964 & .986 & .777 & .836 & .884 \\
LPFormer & .917 & .946 & .964 & .827 & .882 & .903 \\
NCNC & .965 & .966 & .970 & .837 & .896 & .928 \\
\midrule
\rowcolor{GroupRow}\multicolumn{7}{l}{\textit{Observed positives only}} \\
\rowcolor{OursRow}\textbf{\method{} (Ours)} & .913 & .935 & .937 & .751 & .889 & .894 \\
\bottomrule
\end{tabular}
\end{center}
\end{table*}

\begin{table}[t]
\caption{\textbf{Retention under false-negative contamination.} ROC-AUC at $40\%$ contamination divided by ROC-AUC at $0\%$ ($\uparrow$); full results in \Cref{app:contam}; best in \textbf{bold} and second \underline{underlined} among methods trained with negatives.}
\label{tab:pair-boundary}
\begin{center}
\small\renewcommand{\arraystretch}{0.95}
\setlength{\tabcolsep}{2.4pt}
\resizebox{\columnwidth}{!}{%
\begin{tabular}{lcccccc}
\toprule
Method & Cora & CiteSeer & PubMed & PPI & WN18RR & Ohmnet \\
\midrule
\rowcolor{GroupRow}\multicolumn{7}{l}{\textit{Trained with negatives}} \\
NCNC & .954 & \second{.976} & \second{.988} & \best{.999} & .946 & \second{.994} \\
BUDDY & \second{.966} & \second{.976} & \best{.989} & .937 & .886 & .975 \\
LPFormer & .946 & .945 & .952 & .925 & .944 & .941 \\
SEAL & \best{.977} & \best{.983} & .986 & \second{.995} & \best{.971} & \second{.994} \\
PULL & .861 & .822 & .931 & .990 & \second{.953} & \best{1.019} \\
\midrule
\rowcolor{GroupRow}\multicolumn{7}{l}{\textit{Observed positives only}} \\
\rowcolor{OursRow}\textbf{\method{} (Ours)} & 1.000 & 1.000 & 1.000 & 1.000 & 1.000 & 1.000 \\
\bottomrule
\end{tabular}}
\end{center}
\end{table}
\textbf{False-negative contamination.}
In this experiment, one third of the training positives is hidden and a fraction of each method's sampled-negative training set is replaced by those hidden true edges. \method{} does not use the affected labels, so its training data are unchanged, and its model selection uses clean validation non-edges, so the comparison isolates the training channel. At $40\%$ contamination (\Cref{tab:pair-boundary}), PULL loses the most on Cora and CiteSeer, BUDDY loses $6.3\%$ on PPI and $11.4\%$ on WN18RR, NCNC and SEAL lose at most $5.4\%$ and $2.9\%$, and LPFormer loses $4.8\%$ to $7.5\%$ on all six graphs; on PubMed it starts $0.006$ above \method{} and ends $0.040$ below it (\Cref{tab:contam-pubmed}). Negative-trained methods are therefore not uniformly fragile; rather, positive-only fitting avoids this sensitivity by construction, and \method{} stays at $0.881$ on Cora at every contamination level (\Cref{app:contam}\rev{, \Cref{fig:contam}}). \rev{Taken with \Cref{tab:additional-pairs-revised}, this states when each supervision regime is preferable: under the standard protocol the strongest method trained with negatives or unlabeled pairs is $0.024$ to $0.057$ above \method{} on five of six datasets and $0.179$ above on WN18RR, while \method{} is above the PU methods and SEAL on Cora and CiteSeer and above BUDDY on PPI and Ohmnet; when the missing pairs cannot be trusted as negatives, as in discovery, the training data of \method{} are unchanged, which is the regime it is designed for.} \rev{The uniform draw is the mild case: with the same number of false negatives placed on the hidden edges with the most common-neighbor evidence, the four sampled-negative methods lose up to $0.150$ more average precision on PPI, Ohmnet, and WN18RR (\Cref{tab:contam-localized}), and the test positives with the most common-neighbor evidence lose rank (\Cref{tab:contam-groups}).}

\textbf{Hard negatives.}
HeaRT reverses the intervention: each true edge is ranked against 500 heuristic-related hard negatives by MRR, and the sampled-negative methods have seen negative pairs during training. Here this extra information helps: LPFormer reaches an MRR of $0.1452$ on Cora and $0.2714$ on CiteSeer, compared with $0.1011$ and $0.1824$ for \method{} (\Cref{tab:heart-full}). On PubMed, \method{} is above our NCNC reproduction but below LPFormer, BUDDY, and SEAL, and we report Hits@10 and Hits@20 in \Cref{app:heart}. \rev{Hard negatives are chosen to resemble true edges, and a method trained on sampled negatives can learn to reject them.}

\textbf{Degree-aware evaluation.}
Uniformly sampled non-edges are concentrated on low-degree pairs, which rewards a scorer that prefers well-connected endpoints \citep{pmlr-v267-aiyappa25a,doi:10.1073/pnas.2416646122}, and the PSE contains endpoint degrees. We therefore re-evaluate on \emph{degree-corrected} non-edges, whose endpoints are drawn in proportion to their training degree, and on \emph{degree-matched} non-edges, drawn from the degree bins of each test positive (\Cref{app:degree}). On Cora, CiteSeer, UMLS, and DISEASES the flow keeps $0.840$ to $0.915$ ROC-AUC on degree-corrected non-edges, while the PSE alone falls to $0.540$ on Cora, $0.459$ on CiteSeer, and $0.530$ on DISEASES: on these graphs the PSE is largely a degree score and the flow is not. On WN18RR, Drug--Disease, PPI, and Ohmnet, whose attributes carry little pair information, \method{} and the PSE fall to $0.505$ to $0.630$, whereas the methods trained with sampled negatives keep $0.58$ to $0.87$ on WN18RR, PPI, and Ohmnet. On the four DTI families the validation-selected \method{} loses $0.018$ to $0.077$ and stays at $0.777$ to $0.946$, whereas the PSE alone falls to $0.296$ to $0.584$: the drug and target similarity profiles carry pair information, and the DTI results do not rest on degree.

\subsection{Ablation and Analysis}
\label{sec:analysis}

We study which components of \method{} produce its ranking signal on relation prediction, where the density model and the pair construction can be varied directly.

\textbf{Conditional-to-background contrast.}
Subtracting the background density improves ROC-AUC on all five datasets, as can be seen from \Cref{tab:components}: relative to the conditional log-density ($w=0$), the full contrast ($w=1$) raises ROC-AUC from $0.803$ to $0.911$ on Cora, from $0.736$ to $0.808$ on PPI, and from $0.561$ to $0.622$ on Drug--Disease, and selecting $w$ adds further gains on PPI and Drug--Disease. We report the component and encoder studies in \Cref{app:components} and the conditioning mode in \Cref{app:cond}, because their preferred choices vary by dataset.

\textbf{Flow and PSE.}
Removing each component of \method{} shows that the two carry different signals (\Cref{app:pse-ablation}). Removing the PSE leaves Cora, CiteSeer \rev{and} DISEASES unchanged, because the selected fusion weight there is $\alpha=0$, \rev{and changes the four DTI families by at most $0.002$}, and lowers ROC-AUC most on Drug--Disease, from $0.797$ to $0.639$, Ohmnet, from $0.894$ to $0.746$, and WN18RR, from $0.751$ to $0.656$. Removing the flow, which leaves PSE-only, lowers it most on CiteSeer, from $0.935$ to $0.592$, and on Cora, from $0.913$ to $0.695$.

\textbf{Generative quality and ranking.}
A better positive-density fit does not by itself improve ranking. Minibatch optimal-transport (OT) coupling \citep{tong2024improvinggeneralizingflowbasedgenerative} improves held-out positive log-likelihood by $4.7$ to $13.6$ nats on all five tested datasets, yet ROC-AUC decreases on four of them, by $0.009$ on CiteSeer, $0.073$ on UMLS, $0.058$ on DISEASES, and $0.034$ on PPI, while Cora changes by $+0.003$, within noise, and one reflow pass changes it by at most $0.002$ (\Cref{app:genrank}).\revf{\ From these results and \Cref{tab:components}, we find that ranking improves with the conditional-to-background contrast and not with a closer fit of the positive density. Therefore, the contrast, rather than conditional flow matching alone, produces the ranking signal of the flow.}

\textbf{Direct estimators.}
A direct positive-only alternative trains a classifier to separate matched positive target--context pairs from recombined positive pairs. \method{} is higher than the better of a bilinear and a multilayer perceptron (MLP) direct estimator on six of eight datasets, while the direct estimators are higher on UMLS and WN18RR and score candidates over $100\times$ faster; \Cref{app:direct,app:runtime,app:qcost} give the accuracy--cost trade-off and our guidance for choosing between them.\revf{\ The conditional-to-background contrast is therefore not tied to the flow, and a direct estimator provides a less expensive estimate of it.}

\textbf{When recovery is possible.}
Feature separability predicts recovery. The class-as-positive study, which treats 45 node classes from eight graphs as discovery tasks\revf{\ with one recipe fixed in advance} and exceeds the chance area under the precision--recall curve (AUPRC) in $95.4\%$ of its 1,800 runs, characterizes when positive-only recovery is easiest; we give its protocol in \Cref{app:class45}. The lift of \method{} at $\alpha=0.5$, its AUPRC divided by the positive rate, has Spearman correlation $\rho=0.822$ with feature separability over the $45$ tasks, measured by a feature-only logistic probe, compared with $0.366$ for label informativeness and $0.180$ for adjusted homophily \citep{3666122.3666147}. Feature separability also has the largest coefficient after controlling for dataset identity (\Cref{app:recov-controls}), whereas the gain of PSE-only over \method{} with $\alpha=0$ follows adjusted homophily (\Cref{app:priorgain}).

\textbf{Model selection.}
Re-selecting configurations with positive validation statistics only lowers mean test ROC-AUC by $0.065$ without the PSE and $0.049$ with it, while several datasets are unchanged or improve\rev{, and removing selection altogether, with one configuration fixed in advance on all eight datasets, lowers it by $0.061$, from $0.880$ to $0.819$, which is still above the $0.768$ of the strongest positive-only baseline and above every learned one-class baseline on all datasets but CiteSeer}; model selection without trusted negative or unlabeled validation pairs remains open (\Cref{app:selection}). \rev{Our practical guidance is to use the fixed configuration when no reliable validation non-edges exist and to select on a small set of trusted non-edges when they do: without them, the fixed configuration is $0.137$ lower on CiteSeer and $0.077$ lower on PPI; without the PSE it is $0.186$ lower on PPI, where positive-only selection is $0.264$ lower.}

\section{Conclusions}
\label{sec:conclusion}

Many discovery problems on graphs share one asymmetry: the observed relations can be trusted, while an unobserved relation may simply be undiscovered. We introduced \method{}, which learns a conditional flow from the observed positives alone and ranks each candidate relation by how much its graph context raises the density of its target over a background, without ever labeling a candidate as negative. This conditional-to-background contrast turns a conditional generative model into a principled ranker, Bayes-optimal under a stated model of non-relations, and ranking improves with the contrast rather than with a closer fit of the positive density. Across link prediction, drug--target interaction, and node ranking, \method{} is strong among positive-only methods and competitive with methods that also train on negative or unlabeled pairs, and, unlike them, its training data are unchanged when undiscovered positives are mislabeled as negatives. \revf{The score of \method{} ranks candidates, and it also supports decisions.} \rev{Under \Cref{prop:pmi}, the score is the posterior log-odds up to a constant that includes the class prior, which positives do not identify: calibrated probabilities need that prior, whereas a decision threshold at a chosen recall can be set from held-out positives. \revf{Because this constant is the same for every candidate, the ranking does not depend on the class prior. In discovery settings such as drug--target interaction, knowledge-graph completion, and citation discovery, ranking and prioritizing candidates are central objectives.} Model selection uses validation non-edges, whereas a configuration fixed in advance uses none.} \revf{With one configuration fixed in advance for all eight link-prediction datasets, \method{} remains above the strongest positive-only baseline on average, and the class-as-positive study fixes one recipe in advance for all 45 tasks.} More broadly, the positives a field has already confirmed carry a strong signal for what remains to be found, and we envision a positive impact in drug discovery and related screening settings.

\clearpage

\ificmlshowauthors
\section*{Acknowledgements}
ME acknowledges support from the Israel Science Foundation through a personal grant (ISF 3062/26) and an equipment grant (ISF 3066/26), as well as support from the Israeli Ministry of Innovation, Science \& Technology.
\fi

\section*{Impact Statement}
This paper presents work whose goal is to advance the field of Machine Learning. There are many potential societal consequences of our work, none which we feel must be specifically highlighted here.

\subsection*{AI use statement}
Generative AI tools were used to assist with language editing, manuscript organization and presentation, and literature-oriented checks. All scientific ideas, methodological choices, experimental decisions, mathematical statements, interpretations, and conclusions included in the final manuscript were independently evaluated and approved by the authors. AI-assisted outputs were reviewed by the authors for correctness. The authors take full responsibility for the final content of the paper, including all text, claims, and artifacts produced with the assistance of generative AI.

\subsection*{Reproducibility statement}
We describe the method in \Cref{sec:method}, prove \Cref{prop:pmi} in \Cref{app:theory}, and give the datasets and evaluation protocols in \Cref{app:data}, the baselines in \Cref{app:baselines}, and the hyperparameters in \Cref{app:hparams}. The code will be published upon acceptance.
\bibliographystyle{icml2027}
\bibliography{references}
\clearpage
\appendix
\crefalias{section}{appendix}
\crefalias{subsection}{appendix}
\renewcommand{\topfraction}{0.9}
\renewcommand{\bottomfraction}{0.8}
\renewcommand{\textfraction}{0.07}
\renewcommand{\floatpagefraction}{0.8}
\setcounter{topnumber}{3}
\setcounter{totalnumber}{5}
\twocolumn[{%
\captionof{table}{\textbf{Appendix roadmap.} Each appendix and the method component or research question of \Cref{sec:experiments} that it supports.}
\label{tab:roadmap}
\begin{center}
\small
\setlength{\tabcolsep}{4pt}
\begin{tabular}{llc}
\toprule
Appendix & Content & Supports \\
\midrule
\rowcolor{GroupRow}\multicolumn{3}{l}{\textit{Method details}} \\
\Cref{app:theory} & \Cref{prop:pmi} and its proof & Method \\
\Cref{app:protocol} & Message passing, the $\lambda$ term, and density numerics & Method \\
\Cref{app:prior} & PSE construction & Method \\
\Cref{app:hparams} & Hyperparameters & All \\
\midrule
\rowcolor{GroupRow}\multicolumn{3}{l}{\textit{Experimental setup}} \\
\Cref{app:data} & Datasets and evaluation protocols & All \\
\Cref{app:baselines} & Descriptions of all compared methods & All \\
\Cref{app:reimpl} & Reimplemented GPL and SGDiff & Q1, Q3 \\
\midrule
\rowcolor{GroupRow}\multicolumn{3}{l}{\textit{Full results}} \\
\Cref{app:fullp0} & Full standard link-prediction results with standard deviations & Q1, Q3 \\
\Cref{app:node-dti} & Node PU ranking and DTI protocols and full results & Q1, Q2 \\
\Cref{app:dti-ranking} & Ranking metrics for DTI & Q2 \\
\Cref{app:controls} & Representation and supervision controls & Q1 \\
\Cref{app:contam} & False-negative contamination on five graphs\rev{, uniform and localized} & Q3 \\
\Cref{app:pull} & PULL candidate sets at a second missing-edge ratio & Q3 \\
\Cref{app:heart} & HeaRT MRR, Hits@10, and Hits@20 & Q3 \\
\midrule
\rowcolor{GroupRow}\multicolumn{3}{l}{\textit{Analysis}} \\
\Cref{app:components} & Component, readout, PSE, and encoder ablations & Q4 \\
\Cref{app:cond} & Conditioning mode & Q4 \\
\Cref{app:genrank} & Generative quality against ranking & Q4 \\
\Cref{app:direct} & Direct estimators of the contrast & Q4 \\
\Cref{app:selection} & Positive-only model selection & Q4 \\
\Cref{app:class45} & Class-as-positive study, oracle, and GPL & Q1, Q3, Q4 \\
\Cref{app:recov-controls} & Dataset controls on the recoverability correlation & Q4 \\
\Cref{app:priorgain} & When the PSE helps & Q4 \\
\Cref{app:runtime} & Runtime measurements & Q4 \\
\Cref{app:qcost} & Scoring budget and the quality--cost frontier & Q4 \\
\rev{\Cref{app:degree}} & \rev{Degree-aware evaluation and positive-only decision thresholds} & \rev{Q3, Q4} \\
\bottomrule
\end{tabular}
\end{center}
\vskip 0.2in
}]
\section{Appendix Roadmap}
\label{app:roadmap}
The appendix is organized in four parts, method details, the experimental setup, full results, and analyses, and we map each appendix to the part of the paper it supports in \Cref{tab:roadmap}. Evaluations with different split definitions or candidate sets are reported separately throughout.

\section{What the Score Estimates}
\label{app:theory}
Let $p(z_1,c)$ be the distribution of target--context examples induced by true relations, with marginals $p(z_1)$ and $p(c)$. Conditioning dropout trains $p_\theta(z_1\mid\varnothing)$ on the same positive targets with the context removed, so it estimates the positive target marginal $p(z_1)$, while $p_\theta(z_1\mid c)$ estimates $p(z_1\mid c)$.

\begin{proposition}\label{prop:pmi}
Assume (i) the observed positives are selected completely at random from the true relations, so their target--context distribution is $p(z_1,c)$; and (ii) a candidate is a true relation with probability $\pi\in(0,1)$ and otherwise a non-relation whose target and context are independent, $q(z_1,c)=q_w(z_1)\,p(c)$ with $q_w(z_1)=p(z_1)^w/\zeta_w$ for some $w\in[0,1]$ and finite $\zeta_w=\int p(z)^w\,\mathrm dz$, which for $w=0$ requires a bounded target domain. Then the posterior log-odds that a candidate is a true relation equal $r_w(z_1,c)+\log\{\pi\zeta_w/(1-\pi)\}$. Ranking candidates by $r_w$ computed with exact densities is therefore Bayes-optimal and maximizes the population ROC-AUC. At $w=1$, $r_1=\log\{p(z_1,c)/(p(z_1)p(c))\}$ is the pointwise mutual information of the positive distribution.
\end{proposition}
\begin{proof}
By Bayes' rule the log-odds are
\[
\begin{aligned}
&\log\{\pi\,p(z_1,c)\}-\log\{(1-\pi)\,q_w(z_1)\,p(c)\}\\
&\qquad=\log p(z_1\mid c)-w\log p(z_1)+\log\{\pi\zeta_w/(1-\pi)\},
\end{aligned}
\]
where the $\log p(c)$ terms cancel. The last term is the same for every candidate, and by the Neyman--Pearson lemma any strictly increasing function of the likelihood ratio between the two classes gives the ROC-optimal ordering.
\end{proof}
The two ends of the grid correspond to two models of what a non-relation looks like. At $w=1$ its target is distributed like a positive target, so only the dependence on the context separates the classes; at $w=0$ the non-relation target distribution is flat and typical targets are rewarded as well. Intermediate values describe non-relations whose targets are less concentrated than positive ones, as when candidate endpoints are less typical than observed endpoints, for example under degree bias. Because this distribution is unknown, $w$ is selected rather than derived. \rev{The proposition is therefore the interpretation of $r_w$ under a stated model and not a ranking guarantee for real graphs, where the independence of target and context in assumption (ii) holds only approximately: on a real graph the non-relations a ranker meets share endpoints, and therefore contexts, with true relations, and the candidate endpoints are drawn from a different degree distribution than the observed ones. The empirical counterpart is \Cref{tab:components}: the full contrast improves on the conditional log-density on all five datasets, and selecting $w$ below $1$ improves further on PPI and Drug--Disease. \Cref{app:degree} evaluates the score on non-edges whose endpoint degrees match the positives.} The statement concerns exact densities: the learned velocity field approximates them, the $\lambda$ term shifts it slightly, as we show in \Cref{app:protocol}, and cross-endpoint scoring averages two directional scores, each covered by the proposition separately.

\section{Protocol Details: Message Passing, the $\lambda$ Term, and Density Numerics}
\label{app:protocol}
\textbf{Construction (\Cref{fig:paradigm}).} Only the observed positives $\mathcal P_{\rm train}$ fit the model, and no candidate pair or node in $\mathcal C$ is labeled negative. Each object yields a target $z_1$, the attributes of one node, and a context $c$, the encoder representation of a node. For a pair $(u,v)$, $z_1=\mathbf{X}[u]$ and $c=\mathbf{H}[v]$, together with the reverse direction; for a node $i$, $z_1=\mathbf{X}[i]$ and $c=\mathbf{H}[i]$. The velocity field $v_\theta$ is trained by conditional flow matching to transport noise $z_0$ to the targets given their context, and for relations conditioning dropout also teaches it the null context $\varnothing$, under which it produces the broader background distribution. A relation candidate is scored by the gap $s$ between $\log p_\theta(z_1\mid c)$ and $\log p_\theta(z_1\mid\varnothing)$, the contrast of \Cref{eq:ratio}; for nodes, model selection picks $w=0$, so the background density is not subtracted. We fit a separate model for each task. \rev{\Cref{fig:arch} shows the full relation pipeline, and its caption gives the equation of each stage.}

\begin{figure*}[t]
\begin{center}
\begin{tikzpicture}[x=1cm,y=1cm,>=Latex,font=\footnotesize]
\colorlet{obsblue}{blue!70!black}
\colorlet{obsfill}{blue!14}
\colorlet{candred}{red!75!black}
\colorlet{candfill}{red!14}
\colorlet{ctxviol}{violet!75!black}
\colorlet{ctxfill}{violet!12}
\colorlet{nullgray}{black!45}
\colorlet{psegreen}{green!45!black}
\tikzset{
  tile/.style={rounded corners=1.4mm, line width=0.5pt},
  ttl/.style={font=\scriptsize\bfseries, inner sep=0pt},
  flow/.style={->, draw=black!50, line width=0.6pt},
  back/.style={->, draw=brown!60, densely dotted, line width=0.7pt},
  nullin/.style={->, draw=black!45, dashed, line width=0.5pt},
  tip/.style={-{Latex[length=1.3mm,width=1.0mm]}},
  gnode/.style={circle, draw=obsblue, fill=obsfill, line width=0.5pt, minimum size=2.6mm, inner sep=0pt},
  cnode/.style={circle, draw=candred, fill=candfill, line width=0.5pt, minimum size=2.6mm, inner sep=0pt},
  mini/.style={circle, draw=obsblue, fill=obsfill, line width=0.4pt, minimum size=1.7mm, inner sep=0pt},
  minic/.style={circle, draw=candred, fill=candfill, line width=0.4pt, minimum size=1.7mm, inner sep=0pt},
  mode/.style={font=\tiny\itshape, text=black!60, inner sep=0pt, anchor=west},
  tag/.style={font=\tiny, text=black!60, inner sep=0pt, anchor=west},
  sym/.style={font=\scriptsize, inner sep=0pt},
  lab/.style={font=\scriptsize, inner sep=1pt}
}

\begin{scope}[shift={(0,4.55)}]
\node[gnode] (g1) at (0.25,1.55) {};
\node[gnode] (gv) at (0.85,1.95) {};
\node[gnode] (g3) at (1.50,1.60) {};
\node[gnode] (g4) at (1.65,1.05) {};
\node[gnode] (g5) at (1.15,0.70) {};
\node[gnode] (gu) at (0.50,0.95) {};
\draw[obsblue, line width=0.5pt] (g1)--(gv)--(g3)--(g4)--(g5)--(gu)--(g1);
\draw[obsblue, line width=1.5pt] (gu)--(gv);
\node[lab, text=obsblue] at (0.85,2.22) {$v$};
\node[lab, text=obsblue] at (0.30,0.72) {$u$};
\node[sym] at (0.95,0.30) {$G,\ \mathbf{X}$};

\draw[tile, draw=blue!45, fill=blue!10] (2.20,0.35) rectangle (3.55,2.15);
\node[ttl, text=blue!60!black] at (2.875,1.93) {Encoder};
\fill[violet!12] (2.875,1.10) circle (0.48);
\node[mini] (e0) at (2.875,1.12) {};
\node[mini] (e1) at (2.875,1.46) {};
\node[mini] (e2) at (2.59,0.90) {};
\node[mini] (e3) at (3.16,0.90) {};
\draw[obsblue, line width=0.4pt] (e0)--(e1) (e0)--(e2) (e0)--(e3);

\draw[tile, draw=red!40, fill=red!5] (4.05,0.35) rectangle (8.30,2.15);
\node[ttl, text=candred] at (6.175,1.93) {Target and context};
\foreach \k in {0,1,2,3}{
  \draw[candred, fill=red!30, line width=0.3pt] (5.74+0.11*\k,1.57) rectangle ++(0.11,0.11);
  \draw[ctxviol, fill=violet!30, line width=0.3pt] (7.21+0.11*\k,1.57) rectangle ++(0.11,0.11);
}
\node[sym, text=candred, anchor=west] at (6.24,1.625) {$z_1$};
\node[sym, text=ctxviol, anchor=west] at (7.71,1.625) {$c$};
\node[mode] at (4.17,1.19) {cross-endpoint};
\node[sym, text=candred] at (6.08,1.33) {$\mathbf{X}[u]$};
\node[sym, text=ctxviol] at (7.53,1.33) {$\mathbf{H}[v]$};
\node[sym, text=candred] at (6.08,1.05) {$\mathbf{X}[v]$};
\node[sym, text=ctxviol] at (7.53,1.05) {$\mathbf{H}[u]$};
\draw[black!18, line width=0.35pt] (4.17,0.86) -- (8.18,0.86);
\node[mode] at (4.17,0.62) {joint};
\node[sym, text=candred] at (6.08,0.62) {$\phi(\mathbf{X},u,v)$};
\node[sym, text=ctxviol] at (7.53,0.62) {$\phi(\mathbf{H},u,v)$};

\draw[tile, draw=violet!45, fill=violet!9] (9.00,0.35) rectangle (11.25,2.15);
\node[ttl, text=ctxviol] at (10.125,1.93) {Velocity field};
\foreach \ys/\ye/\dx in {1.36/1.66/0.05,1.28/1.57/0.0,1.20/1.48/0.03}{
  \fill[black!45] ({9.44+(\dx)},\ys) circle (0.022);
  \draw[tip, ctxviol, line width=0.5pt] ({9.48+(\dx)},\ys) to[bend left=10] (10.36,\ye);
}
\foreach \dx/\dy in {0/0.02,0.09/0.10,0.06/-0.07,0.16/0.00,0.13/0.15,0.22/0.08}{
  \fill[ctxviol] (10.46+\dx,1.55+\dy) circle (0.028);
}
\node[sym, text=ctxviol] at (10.98,1.60) {$c$};
\foreach \ys/\ye/\dx in {1.10/1.04/0.0,1.02/0.93/0.04,0.94/0.82/0.01}{
  \fill[black!45] ({9.44+(\dx)},\ys) circle (0.022);
  \draw[tip, nullgray, dashed, line width=0.4pt] ({9.48+(\dx)},\ys) -- (10.36,\ye);
  \draw[nullgray, line width=0.4pt] (10.46,\ye) circle (0.032);
}
\draw[nullgray, line width=0.4pt] (10.58,0.99) circle (0.032);
\draw[nullgray, line width=0.4pt] (10.58,0.87) circle (0.032);
\node[sym, text=nullgray] at (10.98,0.93) {$\varnothing$};
\node[font=\tiny, text=black!55, inner sep=0pt] at (9.21,1.15) {$z_0$};
\node[sym] at (10.125,0.55) {$v_\theta(z_t,t,c)$};
\node[draw=black!40, fill=black!6, rounded corners=0.6mm, inner sep=1.5pt, font=\scriptsize, text=nullgray] (nul) at (8.65,0.62) {$\varnothing$};
\draw[nullin] (nul.east) -- (9.00,0.62);

\draw[tile, draw=brown!55, fill=brown!12] (11.70,0.35) rectangle (13.95,2.15);
\node[ttl, text=brown!60!black] at (12.825,1.93) {Training objective};
\node[font=\small] at (12.825,1.22) {$\mathcal{L}$};
\node[sym, text=obsblue] at (12.825,0.55) {$\mathcal{P}_{\mathrm{train}}$};

\draw[flow] (1.85,1.25) -- (2.20,1.25);
\draw[flow] (3.55,1.25) -- (4.05,1.25) node[midway, above=1pt, font=\scriptsize, inner sep=0pt] {$\mathbf{H}$};
\draw[flow] (2.02,1.25) |- (6.175,2.42) -- (6.175,2.15);
\node[font=\scriptsize, inner sep=0pt] at (2.875,2.55) {$\mathbf{X}$};
\draw[flow] (8.30,1.25) -- (9.00,1.25);
\draw[flow] (11.25,1.25) -- (11.70,1.25);
\draw[back] (12.825,0.35) |- (10.125,0.05) -- (10.125,0.35);
\draw[back] (10.125,0.05) -| (2.875,0.35);

\node[font=\footnotesize, text=blue] at (6.98,-0.32) {(a) Training on observed positives.};
\end{scope}

\begin{scope}[shift={(0,0.55)}]
\node[gnode] (h1) at (0.25,2.30) {};
\node[gnode] (h2) at (0.85,2.72) {};
\node[cnode] (hv) at (1.50,2.42) {};
\node[gnode] (h4) at (1.65,1.88) {};
\node[gnode] (h5) at (1.15,1.52) {};
\node[cnode] (hu) at (0.50,1.75) {};
\draw[obsblue, line width=0.5pt] (h1)--(h2)--(hv)--(h4)--(h5)--(hu)--(h1) (hu)--(h2);
\draw[candred, dashed, line width=0.9pt] (hu)--(hv);
\node[lab, text=candred] at (1.70,2.62) {$v$};
\node[lab, text=candred] at (0.30,1.52) {$u$};
\node[sym] at (0.95,1.15) {$(u,v)\in{\color{candred}\mathcal{C}}$};

\draw[tile, draw=violet!45, fill=violet!11] (2.75,1.40) rectangle (6.55,2.95);
\node[ttl, text=ctxviol] at (4.65,2.74) {Log-density};
\draw[tip, black!45, line width=0.4pt] (2.95,1.72) -- (4.62,1.72);
\draw[nullgray, dashed, line width=0.5pt] plot[domain=2.98:4.55, samples=50] (\x,{1.72+0.30*exp(-((\x-3.72)^2)/0.26)});
\draw[ctxviol, line width=0.7pt, fill=violet!18, fill opacity=0.6] plot[domain=3.38:4.20, samples=50] (\x,{1.72+0.68*exp(-((\x-3.78)^2)/0.022)});
\draw[candred, line width=0.8pt] (3.80,1.66) -- (3.80,1.78);
\node[font=\tiny, text=candred, inner sep=0pt] at (3.80,1.56) {$z_1$};
\node[sym, text=ctxviol, anchor=west] at (4.78,2.28) {$\log p_\theta(z_1\mid c)$};
\node[sym, text=nullgray, anchor=west] at (4.78,1.92) {$\log p_\theta(z_1\mid\varnothing)$};

\draw[tile, draw=orange!60, fill=orange!14] (7.05,1.40) rectangle (8.70,2.95);
\node[ttl, text=orange!55!black] at (7.875,2.74) {Contrast};
\draw[ctxviol, line width=0.7pt] (7.40,2.44) -- (8.00,2.44);
\draw[nullgray, dashed, line width=0.6pt] (7.40,2.08) -- (8.00,2.08);
\draw[{Latex[length=1.2mm,width=1.0mm]}-{Latex[length=1.2mm,width=1.0mm]}, line width=0.5pt] (8.22,2.47) -- (8.22,2.05);
\node[sym] at (7.875,1.66) {$r_w(z_1,c)$};

\draw[tile, draw=cyan!55!black!50, fill=cyan!10] (9.15,1.40) rectangle (13.05,2.95);
\node[ttl, text=cyan!45!black] at (11.10,2.74) {Node-pair score};
\node[mode] at (9.27,2.37) {cross-endpoint};
\node[font=\tiny, text=candred, inner sep=0pt] at (10.78,2.37) {$u$};
\node[minic] (p1) at (11.02,2.37) {};
\node[minic] (p2) at (11.76,2.37) {};
\node[font=\tiny, text=candred, inner sep=0pt] at (12.00,2.37) {$v$};
\draw[tip, ctxviol, line width=0.5pt] (p1) to[bend left=35] (p2);
\draw[tip, ctxviol, line width=0.5pt] (p2) to[bend left=35] (p1);
\node[tag] at (12.20,2.37) {mean};
\node[mode] at (9.27,1.98) {joint};
\node[font=\tiny, text=candred, inner sep=0pt] at (10.78,1.98) {$u$};
\draw[ctxviol, fill=violet!14, line width=0.5pt, rounded corners=1.1mm] (10.89,1.865) rectangle (11.89,2.095);
\node[minic] (q1) at (11.02,1.98) {};
\node[minic] (q2) at (11.76,1.98) {};
\draw[candred, dashed, line width=0.5pt] (q1) -- (q2);
\node[font=\tiny, text=candred, inner sep=0pt] at (12.00,1.98) {$v$};
\node[tag] at (12.20,1.98) {one pair};
\node[sym] at (11.10,1.62) {$s_w(u,v)$};

\draw[tile, draw=green!45!black!55, fill=green!10] (2.75,-0.10) rectangle (6.55,0.95);
\node[ttl, text=psegreen] at (4.65,0.76) {PSE};
\node[mini] (s0) at (3.10,0.56) {};
\node[minic] (s1) at (3.30,0.26) {};
\node[mini] (s2) at (3.80,0.46) {};
\node[mini] (s3) at (4.30,0.24) {};
\node[minic] (s4) at (4.78,0.46) {};
\node[mini] (s5) at (5.15,0.26) {};
\draw[obsblue, line width=0.4pt] (s0)--(s1) (s4)--(s5);
\draw[psegreen, line width=1.2pt] (s1)--(s2)--(s3)--(s4);
\node[sym] at (5.85,0.38) {$\psi(u,v)$};

\draw[tile, draw=yellow!70!brown, fill=yellow!22] (9.15,-0.10) rectangle (13.05,0.95);
\node[ttl, text=yellow!40!black] at (11.10,0.76) {Fusion};
\node[sym] at (11.10,0.32) {$S_\alpha(u,v)$};
\node[font=\scriptsize, text=candred, inner sep=0pt] at (13.62,0.92) {$\mathcal{C}$};
\draw[candred, fill=yellow!55!brown!40, line width=0.5pt] (13.35,0.66) rectangle (13.95,0.76);
\fill[yellow!55!brown!45] (13.35,0.48) rectangle (13.83,0.58);
\fill[yellow!55!brown!45] (13.35,0.30) rectangle (13.74,0.40);
\fill[yellow!55!brown!45] (13.35,0.12) rectangle (13.62,0.22);

\draw[flow] (1.90,2.18) -- (2.75,2.18) node[midway, above=1pt, font=\scriptsize, inner sep=0pt] {$(z_1,c)$};
\draw[flow] (6.55,2.18) -- (7.05,2.18);
\draw[flow] (8.70,2.18) -- (9.15,2.18);
\draw[flow] (11.10,1.40) -- (11.10,0.95);
\draw[flow] (0.95,0.95) |- (2.75,0.42);
\draw[flow] (6.55,0.42) -- (9.15,0.42);
\draw[flow] (13.05,0.42) -- (13.30,0.42);

\node[font=\footnotesize, text=blue] at (6.98,-0.52) {(b) Scoring a candidate pair.};
\end{scope}
\end{tikzpicture}
\caption{\rev{\textbf{GO-Flow, from observed positives to a ranking of candidates.} (a) For an observed edge $(u,v)$, the target $z_1$ comes from the attributes $\mathbf{X}$ and the context $c$ from the encoder output $\mathbf{H}$, under cross-endpoint or joint conditioning. The training objective, on $\mathcal{P}_{\mathrm{train}}$ only, trains the encoder and the velocity field together (dotted arrows), and $c$ is replaced by the null context $\varnothing$ with probability $0.2$. (b) A candidate pair is scored by the contrast between the log-densities of its target under $c$ and under $\varnothing$, averaged over the two directions or computed once for the joint pair, and fused by rank with the positive-only structural encoding (PSE: path counts, degrees and return probabilities). Equations: encoder (1); target and context (4), (5); velocity field and objective (2), (3); log-density (6), (7); contrast (8); node-pair score (9); fusion (10). Colors follow Figure~1, with dashed grey for the null context and green for the PSE.}}
\label{fig:arch}
\end{center}
\end{figure*}

\textbf{Target edges in message passing.} Training edges remain in $E_{\rm train}$ while their own contexts are computed, so for a training positive $(u,v)$ the context $\mathbf{H}[v]$ has aggregated $\mathbf{X}[u]$. Validation and test pairs are kept out of the message-passing graph, and during model selection the validation positives are removed from it as well, so no evaluated pair contributes to its own context and validation ROC-AUC is not inflated by this path; the effect is a shift between training and evaluation contexts, the distribution shift that \citet{10.1145/3616855.3635786} describe for target links in message passing. Because this path does not reach evaluated pairs, it does not raise test scores directly; we measure its effect on training in \Cref{tab:target-edge}. We remove each minibatch's target edges from message passing at every training step, with one configuration on all three graphs (GCN encoder, FiLM conditioning, cross-endpoint conditioning, the $s_{w=1}$ readout, no reflow) and three seeds. Because masking also acts as edge dropout, a control drops the same number of uniformly chosen training edges. Without the PSE ($\alpha=0$), masking raises ROC-AUC by $0.025$ on Cora and $0.034$ on CiteSeer, where the random drop already adds $0.012$ and $0.030$, so removing the target edges adds $0.013$ and $0.004$ beyond edge dropout. On PPI, masking lowers ROC-AUC by $0.112$, or $0.082$ relative to the random drop, because the model uses the training edges during fitting. With the PSE ($\alpha=0.5$), masking is within $0.021$ of the random drop on all three graphs. \rev{The reading is therefore graph-dependent: on the citation graphs the flow does not rely on seeing the target edge during training and even benefits from not seeing it, so the training--evaluation context shift is not what carries its ranking there; on PPI the model uses the training edge during fitting, and with the PSE the effect is within $0.021$ of the random drop. In every case the evaluated pairs are absent from the message-passing graph, so the reported scores are for relations the model has not seen.}

\begin{table*}[t]
\caption{\textbf{Target-edge masking during training.} Test ROC-AUC $\uparrow$, mean $\pm$ population standard deviation over three seeds, one configuration on all three graphs; ``Random drop'' removes the same number of uniformly chosen training edges.}
\label{tab:target-edge}
\begin{center}
\small
\setlength{\tabcolsep}{8pt}
\begin{tabular}{lccc}
\toprule
Training graph & Cora & CiteSeer & PPI \\
\midrule
\rowcolor{GroupRow}\multicolumn{4}{l}{\textit{Without the PSE ($\alpha=0$)}} \\
Unmasked & .917$_{\pm.003}$ & .925$_{\pm.004}$ & .642$_{\pm.008}$ \\
Target edges masked & .942$_{\pm.005}$ & .959$_{\pm.001}$ & .530$_{\pm.011}$ \\
Random drop & .929$_{\pm.003}$ & .955$_{\pm.002}$ & .613$_{\pm.011}$ \\
\midrule
\rowcolor{GroupRow}\multicolumn{4}{l}{\textit{With the PSE ($\alpha=0.5$)}} \\
Unmasked & .855$_{\pm.005}$ & .798$_{\pm.007}$ & .812$_{\pm.004}$ \\
Target edges masked & .884$_{\pm.007}$ & .833$_{\pm.004}$ & .783$_{\pm.006}$ \\
Random drop & .879$_{\pm.005}$ & .847$_{\pm.002}$ & .804$_{\pm.005}$ \\
\bottomrule
\end{tabular}
\end{center}
\end{table*}

\textbf{Residual connection.} Self-loops are removed, but the encoder adds each layer's input to its output when the widths match, and GIN adds a learned self term, so $\mathbf{H}[u]$ contains $\mathbf{X}[u]$. For nodes this places the target inside its own context.

\textbf{The $\lambda$ term.} At a point $(z_t,t,c)$ the objective of \Cref{eq:cfm-contrastive} is $\mathbb E\|v-y\|_2^2-\lambda\,\mathbb E\|v-\tilde y\|_2^2$ with $y=z_1-z_0$ and $\tilde y=\tilde z_1-\tilde z_0$. For $\lambda<1$ it is strictly convex in $v$, with gradient $2(1-\lambda)v-2(y^\star-\lambda\tilde y^\star)$, where $y^\star=\mathbb E[y\mid z_t,c]$ and $\tilde y^\star=\mathbb E[\tilde y\mid z_t,c]$, so it is minimized at $v=(y^\star-\lambda\tilde y^\star)/(1-\lambda)$. With $\lambda=0.05$ this is a small shift of the CFM field, and \Cref{eq:cnf-density} is the density of the shifted velocity field. In the component study of \Cref{app:components}, the $w=1$ readout with $\lambda=0$ and with $\lambda=0.05$ differ by at most $0.006$ ROC-AUC on all five graphs.

\textbf{Density numerics.} Log-densities use $20$ Euler steps and two Rademacher Hutchinson probes \citep{DBLP:conf/iclr/GrathwohlCBSD19}. Targets are continuous: attributes are PCA-compressed to $64$ standardized dimensions (PPI's $50$ are standardized; graphs without attributes use a $64$-dimensional SVD of the training adjacency), so $d_z$ is $64$ for cross-endpoint and $128$ for joint targets ($50$ and $100$ on PPI), with context width $32$ and $64$. The targets are therefore not raw binary bag-of-words vectors, and no dequantization is applied. One observation qualifies the density reading: on Ohmnet, ROC-AUC rises as the number of integration steps falls, from $0.785$ at twenty steps to $0.832$ at two, as reported in \Cref{app:qcost}, so integration error plausibly contributes to the ranking on that graph.

\section{Positive-Only Structural Encoding Details}
\label{app:prior}
Let $\mathbf{A}\in\{0,1\}^{n\times n}$ be the adjacency matrix of the training graph, $\deg u$ the degree of node $u$, and $\mathbf{P}=\mathbf{D}^{-1}\mathbf{A}$ the random-walk transition matrix with $\mathbf{D}$ the diagonal degree matrix. The PSE collects standard structural features, and we do not claim them as new. We choose them so that they cover the local and global structural factors of link formation, which complement the feature proximity that the node-level context of \method{} captures and which rarely dominate the same edges \citep{mao2024revisitinglinkpredictiondata}; our contribution is how they are computed and combined without negative labels.

\textbf{Path counts.} Three coordinates, $\log(1+\mathbf{A}^k[u,v])$ for $k\in\{2,3,4\}$, count walks between the endpoints. Length $2$ is the common-neighbor count, and longer lengths add the wider connectivity that the Katz and local-path indices weight \citep{katz1953new,PhysRevE.80.046122}. Both parities are needed. In the bipartite association graphs, DISEASES, Drug--Disease, and the DTI graph, a candidate pair joins nodes of different types, so only odd-length walks connect it and length $3$ carries the signal, as in the length-three principle for protein interactions \citep{kovacs2019network}.

\textbf{Endpoint statistics.} Five coordinates per endpoint: $\log(1+\deg u)$, the degree signal behind preferential attachment \citep{10.1145/956863.956972}, and the random-walk return probabilities $(\mathbf{P}^k)[u,u]$ for $k=1,\ldots,4$ (at $k=1$ this is zero for every node because self-loops are removed, so the coordinate is constant and leaves the ranking unchanged), the random-walk structural encoding of \citet{dwivedi2022graphneuralnetworkslearnable}, also used in graph transformers \citep{3600270.3601324,3692070.3692285}, which describes the cycle structure around each endpoint.

\textbf{Masking.} Walks that would traverse the pair itself are removed at $k=3$, where every observed edge contributes them; at $k=4$ an observed edge contributes only through triangles at its endpoints, which cannot occur on the bipartite graphs; $k=1$ is excluded because it is $1$ for every training edge and $0$ for every candidate, which would be a train/test shift rather than a signal. This follows the practice of keeping a target link out of its own structural features \citep{10.1145/3616855.3635786}. At $k=4$ these walks are not removed on the non-bipartite graphs, so a training edge keeps this small triangle-based contribution to its own coordinate.

\textbf{Combination.} The 13 coordinates are rank-transformed over the candidate set and then averaged. Ranks put coordinates of very different scales, such as counts and probabilities, on one scale, and the unweighted average needs no fitted weight, so the PSE has no parameters and uses neither negative labels nor unlabeled candidates as training examples.

\textbf{Node PSE.} For nodes, the PSE is the node analogue of the path counts: for each candidate node $i$ and $k\in\{1,2,3\}$ it counts the walks of length $k$ from $i$ into the observed positives, $\log\bigl(1+\sum_{j\in\mathcal P_{\rm train}}(\mathbf{A}^k)[i,j]\bigr)$, rank-normalizes each count over the candidate set, and averages the three. This is a truncated, unnormalized form of propagating the positive labels along walks, as in label propagation \citep{2981345.2981386}, and at $k=1$ it is the observed-positive neighbor count. Like the relation PSE, it reads only the observed graph and the observed positives and does not label any node negative.

\section{Hyperparameters and Reproducibility}
\label{app:hparams}
The score grid is $w\in\{0,0.25,0.5,0.75,1\}$; conditioning dropout, as in classifier-free guidance \citep{ho2022classifierfreediffusionguidance}, is $0.2$; the contrastive weight is $\lambda=0.05$, and the reported DTI runs use both, as noted in \Cref{app:node-dti}; and the fusion weight is selected from $\alpha\in\{0,0.25,0.5,0.75\}$, where $\alpha=0$ turns the PSE off. Encoders are selected from GCN \citep{kipf2017semisupervisedclassificationgraphconvolutional}, GAT \citep{velickovic2018graphattentionnetworks}, GIN \citep{xu2019powerfulgraphneuralnetworks}, and a multi-hop alternative, and are trained jointly with the velocity field under a single optimizer. The context enters the velocity field either by concatenation at the input or through FiLM modulation \citep{3504035.3504518}, which generates a per-block scale and shift from $c$; FiLM is selected on six of the eight standard link-prediction datasets, and a null context then yields the context-free scale and shift of the block, as \Cref{eq:ratio} requires. Reflow \citep{liu2022flowstraightfastlearning} is available as a post-training pass that refits the velocity field on its own simulated pairs; it is off on seven of the eight datasets and set to $400$ steps on Ohmnet. Model selection uses a validation subset of the positives, with sampled non-edges used only to compute validation ROC-AUC. Each reported model is an ensemble of three flows that differ only in their seed; the search trains a single flow per configuration and retrains the selected one as an ensemble. The encoder and the velocity field are trained jointly with AdamW (weight decay $10^{-4}$), a cosine-annealed learning rate starting at $2\times10^{-3}$ for relations and $10^{-3}$ for nodes, gradient clipping at norm $1$, and $1{,}500$ steps on minibatches of $512$ relations or $256$ nodes. Every encoder has two layers of width $64$, an output width of $32$ for relations and $64$ for nodes, and no self-loops; GAT uses four heads, and the multi-hop encoder aggregates three hops. The velocity field projects $z_t$, a $32$-dimensional sinusoidal embedding of $t$, and, without FiLM, the context to width $128$, applies three residual blocks of width $128$ with SiLU activations, and maps linearly back to the target dimension. The search trains $32$ configurations per relation dataset, from four encoders, two conditioning modes, FiLM on or off, and reflow on or off, and $16$ per node dataset, and scores each under every readout and fusion weight. It holds out $15\%$ of the training positives for validation, with ten sampled non-edges per validation positive and at most $20{,}000$; seed $0$ is used only for this search and is excluded from the reported seeds\rev{; for DTI the search instead runs inside every cross-validation fold (\Cref{app:node-dti})}. Experiments ran on one NVIDIA RTX 5090 GPU and NVIDIA RTX 6000 Ada GPUs.

\section{Data and Evaluation Details}
\label{app:data}
The standard link-prediction experiment uses Cora and CiteSeer \citep{10.1609/aimag.v29i3.2157}, UMLS \citep{10.1145/1273496.1273551}, WN18RR \citep{3504035.3504256}, the DISEASES gene--disease associations \citep{PLETSCHERFRANKILD201583}, the Drug--Disease associations of \citet{Gottlieb2011PREDICTAM} as distributed with LAGCN \citep{10.1093/bib/bbaa243}, the PPI graphs \citep{3294771.3294869} built from the tissue networks of \citet{10.1093/bioinformatics/btx252}, and Ohmnet, the BioSNAP release of those tissue networks. Ten percent of edges are held out as test positives and paired with sampled non-edges for evaluation. SEAL on PPI and Ohmnet uses one hop; LPFormer on WN18RR uses a personalized PageRank tolerance of $\epsilon=10^{-5}$. The HeaRT experiment uses the HeaRT splits of Cora, CiteSeer, and PubMed with 500 hard negatives per positive, MRR and Hits metrics, and pessimistic tie-breaking. The PULL comparison uses a random edge split together with PULL's own candidate sets. DTI follows the ten-trial, five-fold pair-level protocol of PUDTI on the families of \citet{10.1093/bioinformatics/btn162}. Because these evaluations use different splits and candidate sets, their values are reported separately.

\section{Compared Methods}
\label{app:baselines}
This appendix describes every method we compare against, in the three supervision
groups used in \Cref{sec:experiments} plus the controls. Each entry states
what the method does, not how it is written down; the original papers give the
formal definitions. The grouping is by \emph{what pair labels a method may use
during training}, because that is what makes a comparison like-for-like or not. Naive PU, nnPU, and Deep SVDD/OCGNN select their encoder from the four encoders of \method{} on the same validation split by validation ROC-AUC, and train with the widths, steps, and optimizer of \Cref{app:hparams}; Bagging-PU reuses the encoder selected for Naive PU with ten bags. OC-SVM ($\nu=0.1$) and isolation forest are fit once on the Hadamard product of the endpoint attributes, without a search. SEAL, BUDDY, NCNC, and LPFormer run from their official repositories with the per-dataset hyperparameters their authors publish, on our splits, and are evaluated at the best-validation epoch each repository uses for its own test result. PULL runs from its official code with its default settings on its own protocol (\Cref{app:pull}), and GPL is our reimplementation with fixed settings (\Cref{app:reimpl}). \method{} searches a larger grid than the PU baselines, because its conditioning mode, FiLM, reflow, readout, and fusion weight are selected as well (\Cref{app:hparams}).

\subsection{Positive-Only Scores without Learning}

\textbf{Feature cosine.}
\label{app:bl-featcos}
Scores a candidate by how similar the two endpoints' attribute vectors are, with no
training at all. It is the most direct form of ``similar things link'', and it measures
how much of a benchmark is already decided by node attributes before any graph model
is involved.

\textbf{Adamic--Adar.}
\label{app:bl-aa}
A classical topological heuristic. It counts the neighbors the two endpoints share
and weights each shared neighbor by how rare it is, so a common contact that links
to few other nodes counts for more than a hub that links to everything. It uses no
attributes and fits no parameters \citep{ADAMIC2003211}.

\textbf{3-path.}
\label{app:bl-3path}
Counts paths of length three between the two endpoints. This is the natural
heuristic for bipartite association graphs, where two nodes of the same type are
not adjacent and the shortest meaningful connection between them passes through
two intermediate nodes. It is a raw form of the length-three principle of \citet{kovacs2019network}, and we report it only on the bipartite datasets.

\textbf{PSE-only.}
\label{app:bl-prior}
Our own parameter-free topological score, reported as a standalone row so that the
contribution of the PSE to \method{} can be
attributed. It reads a small set of path-count and
random-walk statistics off the observed graph, converts each one to a rank over the
candidate set, and averages them. It fits no parameters and does not treat any pair as
negative. We list its coordinates in \Cref{app:prior}.

\subsection{Learned from Observed Positives Only}

\textbf{One-class SVM.}
\label{app:bl-ocsvm}
Fits a single boundary that encloses the training examples while keeping that
boundary as far as possible from the origin, and scores a new example by which side
of it the example falls on. Here the training examples are descriptors of observed
edges, so the model learns what an edge looks like and scores candidates by how well
they fit that description \citep{6790022}.

\textbf{Isolation forest.}
\label{app:bl-iforest}
Builds an ensemble of random trees, each splitting on a randomly chosen coordinate
at a randomly chosen threshold. An example that gets separated from the rest after
only a few splits is treated as anomalous, and one that needs many splits as typical.
A candidate whose descriptor is hard to isolate therefore resembles the observed
edges and scores highly \citep{4781136}.

\textbf{Deep SVDD.}
\label{app:bl-dsvdd}
The neural form of the one-class boundary. A network is trained to map the observed
examples as close as it can to a single fixed center in its output space, and a new
example is scored by its distance from that center. Without negatives, the network learns what the positive examples have in common
\citep{pmlr-v80-ruff18a}.

\textbf{OCGNN.}
\label{app:bl-ocgnn}
Applies the same enclosing-region objective to graph neural network embeddings, so
the region is defined over graph-aware representations instead of raw attributes
\citep{10.1007/s00521-021-05924-9}. Our implementation shares its training loop with
Deep SVDD and differs in the encoder, which is why the two appear on one row of
\Cref{tab:mainlink-revised}.

\subsection{Learned from Positives and Unlabeled Candidates}

\textbf{Naive PU.}
\label{app:bl-naivepu}
Treats every unobserved pair as a negative and trains an ordinary binary classifier.
This is less a PU method than the assumption most supervised link predictors make, stated plainly, and it is the starting point that the two estimators below correct.

\textbf{nnPU.}
\label{app:bl-nnpu}
Keeps that classifier but repairs its training objective. Given an estimate of what
fraction of unobserved pairs are really positive, it removes the expected
contribution of those hidden positives from the negative part of the objective, and
floors the result at zero so the correction stays bounded. The classifier is then
no longer penalized for ranking a hidden positive highly
\citep{3294771.3294931}.

\textbf{Bagging-PU.}
\label{app:bl-bagpu}
Trains many classifiers, each against a small fresh random sample of unlabeled pairs
treated as negatives, and averages their scores. A hidden positive is drawn as a
negative by only some of the classifiers, so the penalty it wrongly receives is
diluted across the ensemble \citep{MORDELET2014201}.

\textbf{PULL.}
\label{app:bl-pull}
A graph-specific positive--unlabeled link predictor built on the same premise as
ours, that an unobserved pair is unlabeled rather than negative
\citep{10.1609/aaai.v39i17.33966}. It alternates between training a link predictor
and promoting that predictor's most confident unlabeled pairs to positives, so the
graph it trains on is progressively completed, and it redraws its negative sample on
every inner epoch. It is the closest published method to our setting that still uses
the unlabeled candidates.

\subsection{Learned from Positives and Sampled Negatives}

\textbf{SEAL.}
\label{app:bl-seal}
Extracts the small subgraph surrounding each candidate pair, labels every node in it
by its distance to the two endpoints, and classifies the subgraph as a whole
\citep{3327345.3327423}. The classifier therefore sees local structure directly
rather than through a heuristic chosen in advance. The cost is that one subgraph is
extracted and processed per candidate.

\textbf{BUDDY.}
\label{app:bl-buddy}
Keeps the use of local structure but replaces the per-candidate subgraph with
sketches of each node's neighborhood computed once in advance, from which the
overlap statistics of any pair can be recovered cheaply
\citep{chamberlain2023graphneuralnetworkslink}. Its computation is mainly per node rather than per candidate, which makes it scalable.

\textbf{NCNC.}
\label{app:bl-ncnc}
Starts from common-neighbor counting and corrects for the observed graph being
incomplete: it first predicts which neighbors are missing and then computes the
common-neighbor evidence on the completed neighborhood
\citep{wang2024neuralcommonneighborcompletion}. Its cost is dominated by a single
encoder pass and not by per-candidate work, which is why its scaling behavior in
\Cref{app:runtime} differs from the other three.

\textbf{LPFormer.}
\label{app:bl-lpformer}
Learns the pairwise structure with attention instead of fixing it in advance. For
each candidate it attends over the nodes that connect the two endpoints, so which
parts of the local structure matter is learned per dataset rather than chosen by the
designer \citep{10.1145/3637528.3672025}.

\subsection{Matched Controls}

\textbf{BGRL.}
\label{app:bl-bgrl}
A self-supervised graph encoder trained without negatives, by making two augmented
views of the graph agree \citep{thakoor2023largescalerepresentationlearninggraphs}. We rank candidates by the cosine
similarity of the two endpoint embeddings. It is the control for whether a good
negative-free encoder is already sufficient, which separates representation quality
from the contribution of the relation score.

\textbf{Clean-negative control.}
\label{app:bl-cleanneg}
The same network trained with node pairs known to be non-edges. It is the
measure of what reliable negative supervision adds on this architecture, and not a claim about supervised link prediction in general.

\subsection{Reimplemented Comparators}

\textbf{GPL.}
\label{app:bl-gpl}
A graph positive--unlabeled method concerned with heterophily: when linked nodes tend
to be dissimilar, propagating labels along observed edges misleads the risk estimate.
It learns a weighting over the existing edges that suppresses the misleading ones
before propagating \citep{3692070.3694282}.

\textbf{SGDiff.}
\label{app:bl-sgdiff}
Scores a candidate by how likely its enclosing subgraph is under a diffusion model
trained on subgraphs, modeling structure and features separately
\citep{li2024subgraphbaseddiffusionmodel}. It is the closest published method to ours in its use of generative likelihood; the principal difference is supervision, since it trains with sampled negatives.

We reimplemented both from their papers, and we discuss what this implies for their numbers in \Cref{app:reimpl}.

\section{Two Reimplemented Comparators}
\label{app:reimpl}
Two published methods close to this setting required reimplementation from their papers. Their numbers therefore characterize our reimplementations rather than the original methods, and we include them because a measured comparison is more informative than a citation alone.

\textbf{GPL}, described in \Cref{app:bl-gpl}, studies how heterophily affects graph PU learning when the unlabeled nodes participate in training. Our reimplementation reaches $0.925\pm0.002$ on Cora and $0.891\pm0.002$ on CiteSeer in node PU ranking, on par with \method{} on Cora and $0.033$ below it on CiteSeer, and below nnPU and Bagging-PU on both. The GPL paper does not specify six implementation details, for which we use three propagation steps, 20 inner and 200 outer steps over five rounds, an edge mask initialized close to the given graph, the known positive rate as the class prior, a held-out half of the believed positives at each inner step so that the label-propagation loss is not trivially satisfied, and ROC-AUC as the metric. We identified and corrected an implementation issue that initially prevented gradients from reaching the learnable edge weights, and we report the corrected version.

\textbf{SGDiff}, described in \Cref{app:bl-sgdiff}, scores a candidate by the conditional likelihood of its enclosing subgraph under a diffusion model, which makes it the closest published method to ours in its use of generative likelihood; the principal difference is supervision, since SGDiff trains with sampled negatives. Our reimplementation reaches $0.637$ on Cora against $0.913$ for \method{}. The SGDiff paper does not specify five implementation details, for which we use a fixed stratified set of diffusion times at inference rather than a Monte Carlo evidence bound, so that a candidate receives the same score on repeated evaluation; a marginal-prior transition matrix for the discrete structure diffusion; 10 structure and 50 feature diffusion steps; our compressed node features; and the same sampled non-edges as the other sampled-negative methods.

\section{Full Standard-Link Results}
\label{app:fullp0}
This appendix supports \Cref{sec:main-results,sec:pair-information}. We report every standard link-prediction result with its standard deviation, one table per supervision group: positive-only methods in \Cref{tab:full-link}, PU methods in \Cref{tab:full-link-pu}, and sampled-negative methods in \Cref{tab:full-link-neg}.
\method{} remains within $0.024$ to $0.052$ of the strongest sampled-negative method on five of six datasets; the exception is WN18RR.
\begin{table*}[t]
\caption{\textbf{Standard link prediction, positive-only methods.} ROC-AUC $\uparrow$, mean $\pm$ standard deviation over three held-out seeds; best in \textbf{bold}, second \underline{underlined}; 3-path is defined only on the two bipartite graphs.}
\label{tab:full-link}
\begin{center}
\small
\setlength{\tabcolsep}{1.9pt}
\begin{tabular}{lcccccccc}
\toprule
Method & Cora & CiteSeer & UMLS & WN18RR & DISEASES & Drug--Dis. & PPI & Ohmnet \\
\midrule
\rowcolor{GroupRow}\multicolumn{9}{l}{\textit{Parameter-free scores}} \\
Feature cosine & \second{.763$_{\pm.004}$} & .833$_{\pm.002}$ & .781$_{\pm.011}$ & .573$_{\pm.004}$ & .522$_{\pm.012}$ & .518$_{\pm.005}$ & .473$_{\pm.004}$ & .620$_{\pm.003}$ \\
Adamic--Adar & .718$_{\pm.008}$ & .664$_{\pm.006}$ & \second{.923$_{\pm.007}$} & .565$_{\pm.001}$ & .500$_{\pm.000}$ & .500$_{\pm.000}$ & .867$_{\pm.005}$ & \second{.882$_{\pm.001}$} \\
3-path & -- & -- & -- & -- & \second{.914$_{\pm.013}$} & \best{.825$_{\pm.002}$} & -- & -- \\
PSE-only & .695$_{\pm.004}$ & .592$_{\pm.007}$ & .856$_{\pm.003}$ & \second{.735$_{\pm.003}$} & .708$_{\pm.011}$ & \second{.800$_{\pm.003}$} & \second{.884$_{\pm.001}$} & .870$_{\pm.002}$ \\
\midrule
\rowcolor{GroupRow}\multicolumn{9}{l}{\textit{Learned one-class models}} \\
OC-SVM & .743$_{\pm.021}$ & \second{.876$_{\pm.002}$} & .420$_{\pm.106}$ & .651$_{\pm.003}$ & .653$_{\pm.043}$ & .503$_{\pm.004}$ & .462$_{\pm.005}$ & .750$_{\pm.003}$ \\
Isolation forest & .529$_{\pm.005}$ & .572$_{\pm.016}$ & .808$_{\pm.013}$ & .573$_{\pm.004}$ & .687$_{\pm.010}$ & .503$_{\pm.004}$ & .527$_{\pm.010}$ & .864$_{\pm.002}$ \\
\makecell[l]{Deep SVDD\\/ OCGNN} & .680$_{\pm.013}$ & .673$_{\pm.023}$ & .815$_{\pm.017}$ & .541$_{\pm.033}$ & .796$_{\pm.047}$ & .661$_{\pm.062}$ & .800$_{\pm.037}$ & .759$_{\pm.015}$ \\
\midrule
\rowcolor{OursRow}\textbf{\method{} (Ours)} & \best{.913$_{\pm.005}$} & \best{.935$_{\pm.001}$} & \best{.937$_{\pm.004}$} & \best{.751$_{\pm.002}$} & \best{.920$_{\pm.009}$} & .797$_{\pm.003}$ & \best{.889$_{\pm.000}$} & \best{.894$_{\pm.002}$} \\
\bottomrule
\end{tabular}
\end{center}
\end{table*}

\begin{table*}[t]
\caption{\textbf{\method{} is competitive with PU methods that also train on the unlabeled candidate pairs.} ROC-AUC $\uparrow$, mean $\pm$ standard deviation over three held-out seeds; each heading states the training signal, and \method{} is repeated from \Cref{tab:full-link} for comparison. Best in \textbf{bold}, second \underline{underlined}.}
\label{tab:full-link-pu}
\begin{center}
\small
\setlength{\tabcolsep}{1.9pt}
\begin{tabular}{lcccccccc}
\toprule
Method & Cora & CiteSeer & UMLS & WN18RR & DISEASES & Drug--Dis. & PPI & Ohmnet \\
\midrule
\rowcolor{GroupRow}\multicolumn{9}{l}{\textit{Positives and unlabeled candidates}} \\
Naive PU & .764$_{\pm.012}$ & .779$_{\pm.011}$ & \second{.985$_{\pm.002}$} & .744$_{\pm.007}$ & .850$_{\pm.016}$ & \second{.842$_{\pm.002}$} & .888$_{\pm.001}$ & \second{.904$_{\pm.003}$} \\
nnPU & .737$_{\pm.009}$ & .743$_{\pm.005}$ & .964$_{\pm.003}$ & .666$_{\pm.001}$ & .837$_{\pm.019}$ & .840$_{\pm.002}$ & .888$_{\pm.002}$ & .897$_{\pm.004}$ \\
Bagging-PU & \second{.845$_{\pm.004}$} & \second{.858$_{\pm.007}$} & \best{.994$_{\pm.001}$} & \best{.755$_{\pm.002}$} & \second{.903$_{\pm.014}$} & \best{.869$_{\pm.001}$} & \best{.908$_{\pm.001}$} & \best{.915$_{\pm.003}$} \\
\midrule
\rowcolor{GroupRow}\multicolumn{9}{l}{\textit{Observed positives only}} \\
\rowcolor{OursRow}\textbf{\method{} (Ours)} & \best{.913$_{\pm.005}$} & \best{.935$_{\pm.001}$} & .937$_{\pm.004}$ & \second{.751$_{\pm.002}$} & \best{.920$_{\pm.009}$} & .797$_{\pm.003}$ & \second{.889$_{\pm.000}$} & .894$_{\pm.002}$ \\
\bottomrule
\end{tabular}
\end{center}
\end{table*}

\begin{table*}[t]
\caption{\textbf{Standard link prediction, methods trained with sampled negatives.} ROC-AUC $\uparrow$, mean $\pm$ standard deviation over three held-out seeds; not run on the two bipartite graphs; \method{} repeated from \Cref{tab:full-link}; best in \textbf{bold}, second \underline{underlined}.}
\label{tab:full-link-neg}
\begin{center}
\small
\setlength{\tabcolsep}{4pt}
\begin{tabular}{lcccccc}
\toprule
Method & Cora & CiteSeer & UMLS & WN18RR & PPI & Ohmnet \\
\midrule
\rowcolor{GroupRow}\multicolumn{7}{l}{\textit{Positives and sampled negatives}} \\
SEAL & .889$_{\pm.005}$ & .861$_{\pm.008}$ & \best{.987$_{\pm.002}$} & \best{.930$_{\pm.005}$} & \best{.913$_{\pm.002}$} & \best{.933$_{\pm.001}$} \\
BUDDY & \second{.945$_{\pm.005}$} & \second{.964$_{\pm.001}$} & \second{.986$_{\pm.001}$} & .777$_{\pm.005}$ & .836$_{\pm.003}$ & .884$_{\pm.002}$ \\
LPFormer & .917$_{\pm.008}$ & .946$_{\pm.006}$ & .964$_{\pm.004}$ & .827$_{\pm.005}$ & .882$_{\pm.004}$ & .903$_{\pm.003}$ \\
NCNC & \best{.965$_{\pm.004}$} & \best{.966$_{\pm.003}$} & .970$_{\pm.001}$ & \second{.837$_{\pm.002}$} & \second{.896$_{\pm.002}$} & \second{.928$_{\pm.001}$} \\
\midrule
\rowcolor{GroupRow}\multicolumn{7}{l}{\textit{Observed positives only}} \\
\rowcolor{OursRow}\textbf{\method{} (Ours)} & .913$_{\pm.005}$ & .935$_{\pm.001}$ & .937$_{\pm.004}$ & .751$_{\pm.002}$ & .889$_{\pm.000}$ & .894$_{\pm.002}$ \\
\bottomrule
\end{tabular}
\end{center}
\end{table*}

\section{Node PU Ranking and DTI Evaluations}
\label{app:node-dti}
This appendix supports \Cref{sec:main-results,sec:dti-main}. \subsection{Node Positive--Unlabeled Ranking}
For node PU ranking, the largest class is positive, $25\%$ of its nodes are held out, and all remaining nodes form the candidate set. \method{} is instantiated for nodes by taking the target to be the attributes $\mathbf{X}[i]$ of a node and the context to be its representation $\mathbf{H}[i]$ from an encoder without self-loops; the residual connection still adds $\mathbf{X}[i]$ to $\mathbf{H}[i]$, so the context is not restricted to the neighborhood, as we discuss in \Cref{app:protocol}. The conditional flow is trained on the observed positive nodes alone, with the same conditioning dropout ($0.2$) and $\lambda$ as for relations. The readout is selected from the same grid as for relations, and model selection picks $w=0$, the conditional log-density, on both graphs. The class-as-positive study instead trains without conditioning dropout and fixes $w=0$ in advance; it uses a different construction, which we report separately in \Cref{app:class45}.
\begin{table}[!h]
\caption{\textbf{\method{} is competitive with the positive-only baselines for node PU ranking, while the strongest PU method remains higher.} ROC-AUC $\uparrow$, mean $\pm$ standard deviation over three held-out seeds; PU methods also train on the unlabeled candidates. Among positive-only methods, best in \textbf{bold}, second \underline{underlined}.}
\label{tab:node-full}
\begin{center}
\small
\begin{tabular}{lcc}
\toprule
Method & Cora & CiteSeer \\
\midrule
\rowcolor{GroupRow}\multicolumn{3}{l}{\textit{Observed positives only}} \\
Feature cosine & .890$_{\pm.002}$ & \second{.922$_{\pm.008}$} \\
Feature-centroid distance & .599$_{\pm.007}$ & .507$_{\pm.016}$ \\
Observed-positive neighbor rate & \second{.901$_{\pm.015}$} & .844$_{\pm.019}$ \\
PSE-only & .868$_{\pm.021}$ & .841$_{\pm.012}$ \\
OC-SVM & .831$_{\pm.006}$ & .864$_{\pm.002}$ \\
Isolation forest & .406$_{\pm.016}$ & .480$_{\pm.014}$ \\
Deep SVDD / OCGNN & .833$_{\pm.025}$ & .737$_{\pm.007}$ \\
\rowcolor{OursRow}\textbf{\method{} (Ours)} & \best{.925$_{\pm.008}$} & \best{.924$_{\pm.004}$} \\
\midrule
\rowcolor{GroupRow}\multicolumn{3}{l}{\textit{Positives and unlabeled candidates}} \\
Naive PU & .920$_{\pm.005}$ & .895$_{\pm.007}$ \\
nnPU & .944$_{\pm.009}$ & .914$_{\pm.007}$ \\
Bagging-PU & .956$_{\pm.003}$ & .932$_{\pm.006}$ \\
GPL (reimpl.) & .925$_{\pm.002}$ & .891$_{\pm.002}$ \\
\bottomrule
\end{tabular}
\end{center}
\end{table}
As \Cref{tab:node-full} shows, \method{} is $0.024$ above the strongest positive-only baseline on Cora and on par with feature cosine on CiteSeer within the reported spread. Bagging-PU is higher on both datasets and also uses the unlabeled candidates during training.

\subsection{DTI under the PUDTI Protocol}
The DTI experiment uses the four families of \citet{10.1093/bioinformatics/btn162} with ten trials of five-fold pair-level cross-validation, as in PUDTI \citep{Peng2017ScreeningDI}. We report the full comparison in \Cref{tab:dti-full}. Published PUDTI results are taken from the original evaluation and are not remeasured. For the methods evaluated in our experiments, the reported standard deviations do not specify which population they aggregate, so we do not combine those uncertainty values with the published rows. Nuclear receptor is the smallest family, with $90$ known interactions and $18$ per test fold.

\textbf{Features and selection.} Drugs and targets are nodes of one bipartite graph. Node attributes are block-diagonal similarity profiles (a drug's row holds its drug--drug chemical similarities and a target's row its target--target genomic similarities), jointly PCA-compressed to $64$ standardized dimensions, and in each fold the encoder graph is that fold's training interactions. \rev{The configuration is selected inside every cross-validation fold, on $15\%$ of that fold's training interactions with ten non-interactions each, drawn from pairs that are not test candidates of the fold; on GPCR and Nuclear receptor, whose candidate pool is every non-interaction, those negatives are removed from the fold's test pool (at most $3.7\%$ and $8.4\%$ of it). No test pair, positive or negative, informs any choice.} \rev{Validation selects $\alpha=0$ in $100\%$, $78\%$ and $99\%$ of the folds on Enzyme, Ion channel and GPCR and in $41\%$ on Nuclear receptor, where the two settings differ by $0.002$, so the gains of \Cref{tab:dti-main-revised} come from the conditional flow.} The flow is trained with conditioning dropout $0.2$ and $\lambda=0.05$, as for the other relation tasks.
\begin{table*}[t]
\caption{\textbf{DTI under the PUDTI protocol, full results.} ROC-AUC $\uparrow$, mean $\pm$ standard deviation for the methods we evaluate; published PU results as reported by their authors; best in \textbf{bold}, second \underline{underlined}.\rev{\ Bold and underline do not include the nested-selection row, which selects the configuration inside every cross-validation fold.}}
\label{tab:dti-full}
\begin{center}
\small
\setlength{\tabcolsep}{5pt}
\begin{tabular}{lcccc}
\toprule
Method & Enzyme & Ion channel & GPCR & Nuclear receptor \\
\midrule
\rowcolor{GroupRow}\multicolumn{5}{l}{\textit{Observed positives only}} \\
Feature cosine & .545$_{\pm.000}$ & .510$_{\pm.000}$ & .477$_{\pm.000}$ & .484$_{\pm.000}$ \\
Weighted profile & .758$_{\pm.000}$ & .709$_{\pm.000}$ & .790$_{\pm.000}$ & \rev{.738$_{\pm.000}$} \\
PSE-only & .798$_{\pm.000}$ & .825$_{\pm.000}$ & .661$_{\pm.000}$ & \rev{.487$_{\pm.007}$} \\
Deep SVDD / OCGNN & .798$_{\pm.008}$ & .805$_{\pm.005}$ & .732$_{\pm.006}$ & .554$_{\pm.021}$ \\
\rowcolor{OursRow}\textbf{\method{} (Ours)} & \rev{\best{.963$_{\pm.002}$}} & \rev{\best{.966$_{\pm.000}$}} & \rev{\best{.954$_{\pm.002}$}} & \rev{.854$_{\pm.006}$} \\
\midrule
\rowcolor{GroupRow}\multicolumn{5}{l}{\textit{Published PU methods}} \\
DBSI \citep{cheng2012prediction} & .806 & .803 & .803 & .759 \\
NetLapRLS \citep{xia2010semi} & .802 & .793 & .826 & .761 \\
KBMF2K \citep{10.1093/bioinformatics/bts360} & .812 & .802 & .840 & .810 \\
NetCBP \citep{chen2013semi} & .825 & .803 & .823 & .838 \\
WNN-GIP \citep{vanLaarhoven2013PredictingDI} & .861 & .775 & .872 & .839 \\
PUDT-Lan \citep{10.1016/j.neucom.2016.03.080} & .884 & .831 & .878 & \rev{\second{.885}} \\
PUDTI \citep{Peng2017ScreeningDI} & \second{.898} & \second{.875} & \second{.894} & \best{.907} \\
\bottomrule
\end{tabular}
\end{center}
\end{table*}

\section{Ranking Metrics for DTI}
\label{app:dti-ranking}
This appendix supports \Cref{sec:dti-main}. ROC-AUC measures whether positives separate from the candidates, whereas a screening campaign is concerned with the top of the ranking. We therefore computed MRR, Hits@$k$, and Precision@$k$ on the same cross-validation folds as the ROC-AUC values, recomputing the whole DTI table on a single machine so that both metric families share one set of folds. Ties are broken pessimistically, as in the HeaRT evaluation, so a constant score earns an MRR of $1/(N+1)$ rather than $1$, where $N$ is the number of negatives ranked against each positive.

One of the two settings of \method{} compares favorably in MRR, Hits@10, and Precision@$10$ on three of the four families. On MRR, the better setting reaches \rev{$0.061$} against $0.036$ for the strongest positive-only baseline on Enzyme, \rev{$0.017$} against $0.005$ on GPCR, and \rev{$0.118$} against \rev{$0.085$} on Nuclear receptor. On Ion channel, the weighted-profile baseline ranks the top candidates higher, with an MRR of $0.039$ against \rev{$0.033$}, a Hits@10 of $0.064$ against \rev{$0.063$}, and a Precision@$10$ of $0.873$ against \rev{$0.676$}. The PU DTI literature reports ROC-AUC only, so these values characterize ranking behavior and do not extend a published comparison.

\section{Matched Representation and Supervision Controls}
\label{app:controls}
This appendix supports \Cref{sec:main-results}. BGRL \citep{thakoor2023largescalerepresentationlearninggraphs} provides a negative-free encoder, and we rank candidate pairs by the cosine similarity of their endpoint embeddings. It gives $0.902$ on Cora and $0.853$ on CiteSeer, compared with $0.913$ and $0.935$ for \method{}. On Ohmnet and Drug--Disease, BGRL gives $0.774$ and $0.559$, compared with $0.894$ and $0.797$ for \method{}. Standard deviations are not available for this control.

A second control keeps the same network but trains it with known non-edges as negatives. It gives $0.868$ on Cora, $0.872$ on CiteSeer, and $0.919$ on Ohmnet, compared with $0.913$, $0.935$, and $0.746$ for \method{} with $\alpha=0$. UMLS does not admit the same construction because most unordered pairs are already training edges or evaluation candidates. These comparisons separate representation quality from the effect of reliable negative supervision; they are not intended to claim superiority over supervised link prediction in general.

\section{Contamination Details}
\label{app:contam}
\begin{figure*}[t]
\begin{center}
\includegraphics[width=\textwidth]{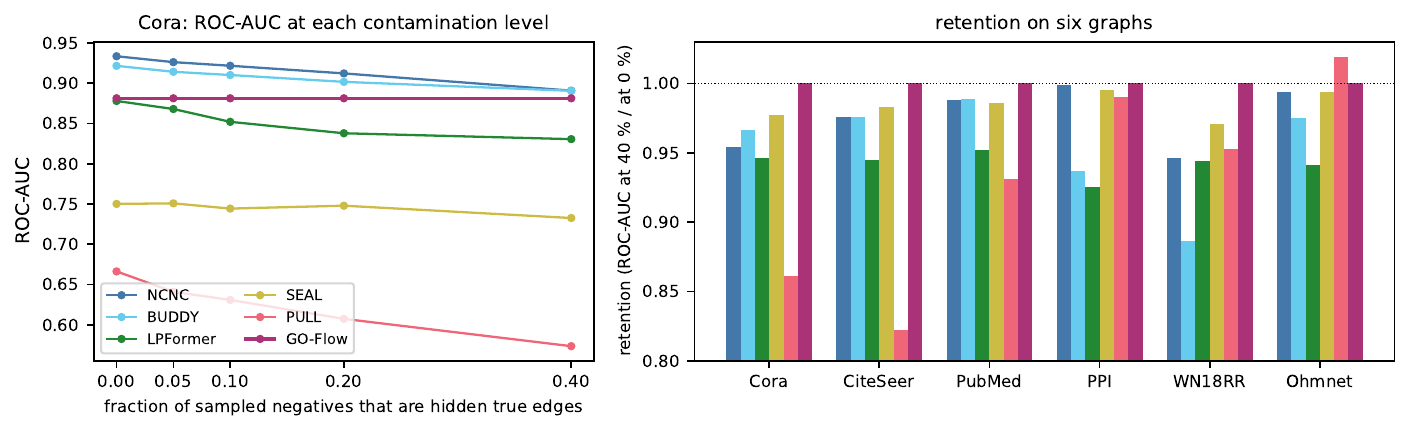}
\caption{\rev{\textbf{False-negative contamination.} Left: ROC-AUC on Cora as the fraction of sampled negatives that are hidden true edges increases (\Cref{tab:contam-cora}); \method{} does not train on them and is flat. Right: retention, ROC-AUC at $40\%$ divided by ROC-AUC at $0\%$, on the six graphs of \Cref{tab:contam-graphs}.}}
\label{fig:contam}
\end{center}
\end{figure*}

This appendix supports \Cref{sec:pair-information}. For the contamination experiment, one third of the training positives is hidden. A fraction $\gamma\in\{0, 0.05, 0.10, 0.20, 0.40\}$ of each fixed training-negative set is then replaced by hidden true edges. Runs use 10 seeds with nested contaminated subsets. The six graphs are Cora, CiteSeer, PubMed, PPI, WN18RR, and Ohmnet. PubMed \citep{10.1609/aimag.v29i3.2157}, with 19,717 nodes and 44,324 edges, is not among the eight link-prediction datasets of \Cref{tab:mainlink-revised}: it uses its raw attributes, as Cora and CiteSeer do, each baseline runs with its authors' published PubMed configuration, and the configuration of \method{} is selected on its validation split from the same grid (multi-hop encoder, cross-endpoint conditioning, $s_{w=1}$, $\alpha=0$). Because \method{} does not train on sampled negatives, its training set is unchanged across contamination levels. We report the full Cora sweep in \Cref{tab:contam-cora}. Retention is ROC-AUC at $\gamma=0.40$ divided by ROC-AUC at $\gamma=0$, computed from seed means, so a value below $1$ means that a method lost accuracy as its sampled negatives were replaced by hidden true edges; \Cref{tab:contam-graphs} reports it on all six graphs. The reference row is \method{} with each graph's selected configuration and $\alpha=0$; with the PSE, its retention would also be $1$, because the PSE is computed from observed positives only. \rev{\Cref{fig:contam} plots the Cora sweep and the retention on all six graphs.}

\begin{table*}[t]
\caption{\textbf{False-negative contamination on Cora.} ROC-AUC $\uparrow$ at each contamination level $\gamma$, mean $\pm$ standard deviation over ten seeds, and retention; among methods trained with negatives, best in \textbf{bold} and second \underline{underlined}.}
\label{tab:contam-cora}
\begin{center}
\small
\begin{tabular}{lcccccc}
\toprule
Method $\downarrow$ / $\gamma\rightarrow$ & $0$ & $0.05$ & $0.10$ & $0.20$ & $0.40$ & retention \\
\midrule
\rowcolor{GroupRow}
\multicolumn{7}{l}{\textit{Methods trained with negatives}} \\
NCNC & \best{.933$_{\pm.005}$} & \best{.926$_{\pm.006}$} & \best{.922$_{\pm.007}$} & \best{.912$_{\pm.007}$} & \best{.891$_{\pm.006}$} & .954 \\
BUDDY & \second{.922$_{\pm.005}$} & \second{.914$_{\pm.005}$} & \second{.910$_{\pm.005}$} & \second{.902$_{\pm.004}$} & \second{.890$_{\pm.005}$} & \second{.966} \\
LPFormer & .878$_{\pm.007}$ & .868$_{\pm.008}$ & .852$_{\pm.010}$ & .838$_{\pm.010}$ & .830$_{\pm.010}$ & .946 \\
SEAL & .750$_{\pm.019}$ & .751$_{\pm.019}$ & .744$_{\pm.015}$ & .748$_{\pm.021}$ & .733$_{\pm.016}$ & \best{.977} \\
PULL (frozen negatives) & .666$_{\pm.021}$ & .641$_{\pm.024}$ & .631$_{\pm.020}$ & .607$_{\pm.020}$ & .574$_{\pm.011}$ & .861 \\
\midrule
\rowcolor{GroupRow}
\multicolumn{7}{l}{\textit{Ours, observed positives only}} \\
\rowcolor{OursRow}
\textbf{\method{} (Ours)}, $\alpha=0$ & .881$_{\pm.005}$ & .881$_{\pm.005}$ & .881$_{\pm.005}$ & .881$_{\pm.005}$ & .881$_{\pm.005}$ & 1.000 \\
\bottomrule
\end{tabular}
\end{center}
\end{table*}
At $\gamma=0.40$, 1,017 of the 2,542 Cora training negatives are hidden true edges. PULL's own negative sampler gives $0.827\pm0.014$ at $\gamma=0$, compared with $0.666\pm0.021$ using the frozen pool. We interpret the contamination experiment through each method's change from its own clean value rather than through absolute scores across different samplers. LPFormer samples its own training negatives, so in its runs the contaminated negatives are passed to that sampler, and every method trains on the same contaminated set.

We ran the same intervention on five further graphs so that the pattern does not rest on one citation network, and we report retention per method and graph in \Cref{tab:contam-graphs} because absolute scores are not comparable across methods that draw their negatives differently.

\begin{table*}[t]
\caption{\textbf{Retention under contamination on six graphs.} Retention from seed means; among methods trained with negatives, best in \textbf{bold} and second \underline{underlined}, ties underlined.}
\label{tab:contam-graphs}
\begin{center}
\small
\begin{tabular}{lcccccc}
\toprule
Method & Cora & CiteSeer & PubMed & PPI & WN18RR & Ohmnet \\
\midrule
\rowcolor{GroupRow}\multicolumn{7}{l}{\textit{Trained with negatives}} \\
NCNC & 0.954 & \second{0.976} & \second{0.988} & \best{0.999} & 0.946 & \second{0.994} \\
BUDDY & \second{0.966} & \second{0.976} & \best{0.989} & 0.937 & 0.886 & 0.975 \\
LPFormer & 0.946 & 0.945 & 0.952 & 0.925 & 0.944 & 0.941 \\
SEAL & \best{0.977} & \best{0.983} & 0.986 & \second{0.995} & \best{0.971} & \second{0.994} \\
PULL (frozen) & 0.861 & 0.822 & 0.931 & 0.990 & \second{0.953} & \best{1.019} \\
\midrule
\rowcolor{GroupRow}\multicolumn{7}{l}{\textit{Observed positives only}} \\
\rowcolor{OursRow}\textbf{\method{} (Ours)}, $\alpha=0$ & 1.000 & 1.000 & 1.000 & 1.000 & 1.000 & 1.000 \\
\bottomrule
\end{tabular}
\end{center}
\end{table*}

\Cref{tab:contam-pubmed} gives the full sweep on PubMed, the largest of the six graphs. LPFormer is $0.006$ above \method{} without contamination and $0.040$ below it at $\gamma=0.40$; NCNC, BUDDY, and SEAL lose $1.1\%$ to $1.4\%$, and PULL loses the most. PULL's own negative sampler gives $0.950\pm0.002$ at $\gamma=0$, compared with $0.919\pm0.008$ using the frozen pool.

\begin{table*}[t]
\caption{\textbf{False-negative contamination on PubMed.} ROC-AUC $\uparrow$ at each contamination level $\gamma$, mean $\pm$ standard deviation over ten seeds, and retention; among methods trained with negatives, best in \textbf{bold} and second \underline{underlined}.}
\label{tab:contam-pubmed}
\begin{center}
\small
\begin{tabular}{lcccccc}
\toprule
Method $\downarrow$ / $\gamma\rightarrow$ & $0$ & $0.05$ & $0.10$ & $0.20$ & $0.40$ & retention \\
\midrule
\rowcolor{GroupRow}
\multicolumn{7}{l}{\textit{Methods trained with negatives}} \\
NCNC & \best{.978$_{\pm.001}$} & \best{.974$_{\pm.002}$} & \best{.973$_{\pm.001}$} & \best{.971$_{\pm.001}$} & \best{.966$_{\pm.002}$} & \second{.988} \\
BUDDY & \second{.970$_{\pm.001}$} & \second{.967$_{\pm.001}$} & \second{.966$_{\pm.001}$} & \second{.963$_{\pm.001}$} & \second{.959$_{\pm.002}$} & \best{.989} \\
LPFormer & .964$_{\pm.001}$ & .954$_{\pm.002}$ & .947$_{\pm.001}$ & .938$_{\pm.003}$ & .918$_{\pm.005}$ & .952 \\
SEAL & .936$_{\pm.005}$ & .936$_{\pm.005}$ & .932$_{\pm.006}$ & .933$_{\pm.005}$ & .923$_{\pm.007}$ & .986 \\
PULL (frozen negatives) & .919$_{\pm.008}$ & .914$_{\pm.011}$ & .911$_{\pm.010}$ & .899$_{\pm.012}$ & .855$_{\pm.025}$ & .931 \\
\midrule
\rowcolor{GroupRow}
\multicolumn{7}{l}{\textit{Ours, observed positives only}} \\
\rowcolor{OursRow}
\textbf{\method{} (Ours)}, $\alpha=0$ & .958$_{\pm.002}$ & .958$_{\pm.002}$ & .958$_{\pm.002}$ & .958$_{\pm.002}$ & .958$_{\pm.002}$ & 1.000 \\
\bottomrule
\end{tabular}
\end{center}
\end{table*}

PULL on Ohmnet is the only case with retention above $1$ ($1.019$), that is, the only cell whose ROC-AUC increases as sampled negatives are replaced by hidden true edges; we do not interpret this increase.

\rev{\Cref{app:selection} repeats this intervention with the validation set contaminated as well (\Cref{tab:contam-val}).}

\rev{\textbf{Localized contamination.} The intervention above draws the false negatives uniformly at random from the hidden edges, which is the mild case: relations missing from a real graph are not missing at random, they concentrate on structurally plausible pairs. We therefore repeated it on the five graphs other than PubMed, changing only which hidden edges carry the negative label: those ranked highest by common-neighbor evidence in the observed graph, by the Adamic--Adar index \citep{ADAMIC2003211} on the observed training edges, with pairs without a common neighbor ranked by their number of three-step paths. The observed positives, the hidden edges, the true negatives and their positions, the validation and test pairs, and the number of false negatives at each $\gamma$ are those of the uniform intervention, and the localized sets are nested across $\gamma$. \method{} reads no negative label, so its training set and its scores are identical under both placements. \Cref{tab:contam-localized} reports the resulting change in test average precision for the four sampled-negative methods over seeds 1 to 3, paired by seed. On PPI and Ohmnet, the localized placement gives the lower average precision in all three seeds in each of the 24 cells with $\gamma\le0.20$, and on WN18RR in 9 of 12. The same number of false negatives costs SEAL $0.017$ average precision on PPI at $\gamma=0.20$ when they are drawn uniformly and $0.167$ when they are localized. On Cora and CiteSeer the change is within $0.05$ and is lower in all three seeds in 9 of 24 cells. Test ROC-AUC changes by at most $0.030$ on all five graphs, so the loss sits at the top of the ranking, which average precision weights. At $\gamma=0.40$ the two placements share $80\%$ of their false negatives and the difference narrows. On PPI, Ohmnet, and WN18RR, the uniform draw therefore understates the sensitivity that positive-only fitting avoids.}

\begin{table*}[t]
\caption{\rev{\textbf{Localized against uniform false negatives.} Change in test average precision when the false negatives are the hidden edges with the most common-neighbor evidence instead of a uniform draw, at the same contamination level $\gamma$: localized minus uniform, mean over seeds 1 to 3 paired by seed; in parentheses, the number of the three seeds in which the localized placement is lower. \method{} reads no negative label, so its change is exactly $0$.}}
\label{tab:contam-localized}
\begin{center}
\small
\setlength{\tabcolsep}{5pt}
\begin{tabular}{llcccc}
\toprule
Graph & Method & $\gamma=0.05$ & $\gamma=0.10$ & $\gamma=0.20$ & $\gamma=0.40$ \\
\midrule
Cora & SEAL & \rev{$+0.003$ (2)} & \rev{$-0.019$ (3)} & \rev{$-0.038$ (2)} & \rev{$-0.002$ (2)} \\
 & BUDDY & \rev{$-0.001$ (2)} & \rev{$-0.003$ (3)} & \rev{$0.000$ (1)} & \rev{$-0.001$ (2)} \\
 & NCNC & \rev{$-0.008$ (2)} & \rev{$-0.019$ (3)} & \rev{$-0.006$ (2)} & \rev{$-0.005$ (2)} \\
 & LPFormer & \rev{$-0.014$ (2)} & \rev{$-0.007$ (2)} & \rev{$-0.006$ (3)} & \rev{$-0.001$ (2)} \\
\midrule
CiteSeer & SEAL & \rev{$-0.011$ (3)} & \rev{$0.000$ (1)} & \rev{$-0.029$ (3)} & \rev{$-0.005$ (2)} \\
 & BUDDY & \rev{$+0.001$ (0)} & \rev{$+0.001$ (1)} & \rev{$+0.002$ (0)} & \rev{$-0.001$ (2)} \\
 & NCNC & \rev{$-0.018$ (3)} & \rev{$-0.015$ (3)} & \rev{$-0.002$ (2)} & \rev{$0.000$ (1)} \\
 & LPFormer & \rev{$-0.005$ (3)} & \rev{$-0.007$ (2)} & \rev{$+0.003$ (2)} & \rev{$-0.001$ (2)} \\
\midrule
PPI & SEAL & \rev{$-0.071$ (3)} & \rev{$-0.107$ (3)} & \rev{$-0.150$ (3)} & \rev{$-0.057$ (3)} \\
 & BUDDY & \rev{$-0.021$ (3)} & \rev{$-0.025$ (3)} & \rev{$-0.019$ (3)} & \rev{$-0.013$ (3)} \\
 & NCNC & \rev{$-0.042$ (3)} & \rev{$-0.045$ (3)} & \rev{$-0.041$ (3)} & \rev{$-0.016$ (3)} \\
 & LPFormer & \rev{$-0.082$ (3)} & \rev{$-0.074$ (3)} & \rev{$-0.084$ (3)} & \rev{$-0.026$ (3)} \\
\midrule
WN18RR & SEAL & \rev{$-0.017$ (2)} & \rev{$-0.040$ (3)} & \rev{$-0.050$ (3)} & \rev{$+0.004$ (1)} \\
 & BUDDY & \rev{$-0.042$ (3)} & \rev{$-0.016$ (3)} & \rev{$-0.008$ (3)} & \rev{$0.000$ (2)} \\
 & NCNC & \rev{$-0.019$ (3)} & \rev{$-0.016$ (3)} & \rev{$-0.012$ (3)} & \rev{$-0.005$ (3)} \\
 & LPFormer & \rev{$-0.052$ (3)} & \rev{$-0.009$ (2)} & \rev{$-0.017$ (2)} & \rev{$+0.015$ (1)} \\
\midrule
Ohmnet & SEAL & \rev{$-0.031$ (3)} & \rev{$-0.044$ (3)} & \rev{$-0.098$ (3)} & \rev{$-0.020$ (3)} \\
 & BUDDY & \rev{$-0.018$ (3)} & \rev{$-0.019$ (3)} & \rev{$-0.017$ (3)} & \rev{$-0.010$ (3)} \\
 & NCNC & \rev{$-0.041$ (3)} & \rev{$-0.066$ (3)} & \rev{$-0.063$ (3)} & \rev{$-0.018$ (3)} \\
 & LPFormer & \rev{$-0.020$ (3)} & \rev{$-0.030$ (3)} & \rev{$-0.082$ (3)} & \rev{$-0.036$ (3)} \\
\bottomrule
\end{tabular}
\end{center}
\end{table*}

\rev{\textbf{Which test positives lose rank.} We split the test positives of each graph into thirds by the score that places the localized false negatives (the Adamic--Adar index on the observed graph, then the number of three-step paths) and compute, for each third, its ROC-AUC with all test negatives. For this comparison the uniform runs are repeated with their test scores stored; with the repeated runs the differences of \Cref{tab:contam-localized} keep their sign in 74 of 80 cells, the other six being within $0.010$ of zero in \Cref{tab:contam-localized}, and change by at most $0.022$. \Cref{tab:contam-groups} reports the change at $\gamma=0.20$. On PPI, Ohmnet, and WN18RR the third with the highest evidence is ranked lower under the localized placement in all 36 method--level cells with $\gamma\le0.20$, in all three seeds in 33 of them, by $0.026$ on average and by up to $0.087$ (LPFormer on PPI), whereas the third with the lowest evidence changes by $+0.004$ on average. On Cora and CiteSeer the third with the highest evidence is lower in all 24 cells with $\gamma\le0.20$, in all three seeds in 16 of them, by $0.017$ on average. A method trained with high-evidence hidden edges labeled as negatives therefore ranks the high-evidence test edges lower, while the ROC-AUC over all test positives, the mean over the three thirds, changes by at most $0.030$; \method{} reads no negative label and is unchanged.}

\begin{table*}[t]
\caption{\rev{\textbf{The localized placement lowers the rank of the test positives with the most common-neighbor evidence.} Change in the ROC-AUC of each third of the test positives, ranked with all test negatives, when the false negatives are localized instead of uniform, at $\gamma=0.20$: localized minus uniform, mean over seeds 1 to 3 paired by seed; in parentheses, the number of the three seeds in which the localized placement is lower.}}
\label{tab:contam-groups}
\begin{center}
\small
\setlength{\tabcolsep}{5pt}
\begin{tabular}{llccccc}
\toprule
Method & Third & Cora & CiteSeer & PPI & WN18RR & Ohmnet \\
\midrule
SEAL & Highest & \rev{$-0.062$ (3)} & \rev{$-0.029$ (3)} & \rev{$-0.051$ (3)} & \rev{$-0.016$ (3)} & \rev{$-0.047$ (3)} \\
 & Middle & \rev{$+0.002$ (1)} & \rev{$-0.021$ (3)} & \rev{$-0.011$ (3)} & \rev{$+0.005$ (0)} & \rev{$-0.005$ (3)} \\
 & Lowest & \rev{$+0.006$ (1)} & \rev{$-0.014$ (3)} & \rev{$+0.004$ (1)} & \rev{$+0.006$ (0)} & \rev{$+0.005$ (0)} \\
\midrule
BUDDY & Highest & \rev{$-0.007$ (3)} & \rev{$-0.002$ (2)} & \rev{$-0.024$ (3)} & \rev{$-0.019$ (3)} & \rev{$-0.016$ (3)} \\
 & Middle & \rev{$+0.009$ (0)} & \rev{$+0.005$ (0)} & \rev{$-0.012$ (3)} & \rev{$0.000$ (1)} & \rev{$-0.003$ (3)} \\
 & Lowest & \rev{$+0.005$ (0)} & \rev{$+0.007$ (0)} & \rev{$+0.006$ (0)} & \rev{$+0.001$ (0)} & \rev{$+0.009$ (0)} \\
\midrule
NCNC & Highest & \rev{$-0.024$ (3)} & \rev{$-0.005$ (2)} & \rev{$-0.013$ (3)} & \rev{$-0.010$ (3)} & \rev{$-0.021$ (3)} \\
 & Middle & \rev{$+0.010$ (0)} & \rev{$+0.007$ (0)} & \rev{$-0.013$ (3)} & \rev{$+0.005$ (0)} & \rev{$-0.005$ (3)} \\
 & Lowest & \rev{$+0.011$ (1)} & \rev{$+0.008$ (1)} & \rev{$-0.014$ (3)} & \rev{$+0.006$ (0)} & \rev{$-0.003$ (1)} \\
\midrule
LPFormer & Highest & \rev{$-0.010$ (2)} & \rev{$-0.003$ (1)} & \rev{$-0.087$ (3)} & \rev{$-0.010$ (2)} & \rev{$-0.045$ (3)} \\
 & Middle & \rev{$+0.021$ (0)} & \rev{$-0.001$ (2)} & \rev{$-0.008$ (2)} & \rev{$+0.004$ (2)} & \rev{$-0.010$ (2)} \\
 & Lowest & \rev{$+0.016$ (1)} & \rev{$-0.001$ (2)} & \rev{$+0.011$ (1)} & \rev{$+0.004$ (2)} & \rev{$+0.021$ (0)} \\
\bottomrule
\end{tabular}
\end{center}
\end{table*}

\FloatBarrier
\section{PULL Candidate Sets}
\label{app:pull}
This appendix supports \Cref{sec:pair-information}. \method{} selects its configuration, including the fusion weight $\alpha$, on PULL's own validation candidates. We report PULL and \method{} at both missing-edge ratios, with standard deviations over ten seeds, in \Cref{tab:pull-full}. At $m=0.20$, \method{} minus PULL is $-0.0118$ on Cora-full, $+0.0083$ on PubMed, approximately $0$ on chameleon, $+0.0049$ on crocodile, and $-0.0078$ on Facebook.

\begin{table*}[t]
\caption{\textbf{\method{} is competitive with PULL at both missing-edge ratios.} ROC-AUC $\uparrow$, mean $\pm$ population standard deviation over ten seeds; the higher value on each graph is in \textbf{bold}.}
\label{tab:pull-full}
\begin{center}
\small
\setlength{\tabcolsep}{4pt}
\begin{tabular}{lccccc}
\toprule
Method & Cora-full & PubMed & chameleon & crocodile & Facebook \\
\midrule
\rowcolor{GroupRow}\multicolumn{6}{l}{\textit{Missing-edge ratio $m=0.10$}} \\
PULL & \best{.9597$_{\pm.0022}$} & .9623$_{\pm.0030}$ & \best{.9774$_{\pm.0020}$} & .9826$_{\pm.0011}$ & \best{.9780$_{\pm.0006}$} \\
\rowcolor{OursRow}\textbf{\method{} (Ours)} & .9437$_{\pm.0027}$ & \best{.9684$_{\pm.0016}$} & .9773$_{\pm.0024}$ & \best{.9856$_{\pm.0008}$} & .9687$_{\pm.0007}$ \\
\midrule
\rowcolor{GroupRow}\multicolumn{6}{l}{\textit{Missing-edge ratio $m=0.20$}} \\
PULL & \best{.9548$_{\pm.0024}$} & .9583$_{\pm.0017}$ & \best{.9760$_{\pm.0013}$} & .9800$_{\pm.0010}$ & \best{.9764$_{\pm.0004}$} \\
\rowcolor{OursRow}\textbf{\method{} (Ours)} & .9429$_{\pm.0012}$ & \best{.9666$_{\pm.0014}$} & .9759$_{\pm.0013}$ & \best{.9849$_{\pm.0005}$} & .9685$_{\pm.0008}$ \\
\bottomrule
\end{tabular}
\end{center}
\end{table*} The three graphs of the multi-scale attributed node embedding collection \citep{10.1093/comnet/cnab014}, chameleon, crocodile, and Facebook, use raw features because PULL's preprocessed features were not available to us. The candidate sets are taken from PULL's own runs and reused unchanged, so comparisons within a row are valid, while absolute values are not comparable to PULL's published table.

\section{HeaRT Hard-Negative Results}
\label{app:heart}
This appendix supports \Cref{sec:pair-information}. We report MRR, Hits@10, and Hits@20 on the HeaRT splits in \Cref{tab:heart-full}. The readout and the fusion weight $\alpha\in\{0, 0.25, 0.5, 0.75\}$ of \method{} are selected on HeaRT's validation pools, and validation selects $\alpha=0$ in all nine runs, so the rows report the flow score.
SEAL uses one-hop instead of three-hop subgraphs here, because the 500 hard negatives per positive multiply its per-candidate subgraph extraction and three hops exceeded 120\,GB of memory. On all three graphs it extracts subgraphs per batch rather than caching them, which fits the cluster's memory limit and leaves its predictions unchanged.
\begin{table*}[t]
\caption{\textbf{HeaRT hard-negative evaluation.} MRR, Hits@10, and Hits@20 $\uparrow$, mean $\pm$ population standard deviation over three seeds; best in \textbf{bold} and second \underline{underlined} per graph and metric; \mbox{``1-hop''} marks the SEAL deviation described in the text.}
\label{tab:heart-full}
\begin{center}
\small
\setlength{\tabcolsep}{5pt}
\begin{tabular}{lccc}
\toprule
Method & MRR & Hits@10 & Hits@20 \\
\midrule
\rowcolor{GroupRow}\multicolumn{4}{l}{\textit{Cora}} \\
LPFormer & \best{.1452$_{\pm.0167}$} & .3175$_{\pm.0063}$ & .4497$_{\pm.0102}$ \\
BUDDY & \second{.1394$_{\pm.0017}$} & \best{.3289$_{\pm.0024}$} & \second{.4744$_{\pm.0071}$} \\
NCNC & .1344$_{\pm.0036}$ & \second{.3213$_{\pm.0085}$} & \best{.4769$_{\pm.0065}$} \\
SEAL (1-hop) & .0923$_{\pm.0036}$ & .1828$_{\pm.0170}$ & .2644$_{\pm.0009}$ \\
\rowcolor{OursRow}\textbf{\method{} (Ours)}, $\alpha=0$ & .1011$_{\pm.0035}$ & .2441$_{\pm.0036}$ & .3681$_{\pm.0031}$ \\
\midrule
\rowcolor{GroupRow}\multicolumn{4}{l}{\textit{CiteSeer}} \\
LPFormer & \best{.2714$_{\pm.0062}$} & \best{.5201$_{\pm.0180}$} & \best{.6410$_{\pm.0231}$} \\
BUDDY & \second{.2147$_{\pm.0021}$} & \second{.4681$_{\pm.0078}$} & \second{.6147$_{\pm.0037}$} \\
NCNC & .1980$_{\pm.0029}$ & .4586$_{\pm.0010}$ & .6059$_{\pm.0045}$ \\
SEAL (1-hop) & .0981$_{\pm.0017}$ & .2037$_{\pm.0041}$ & .3121$_{\pm.0109}$ \\
\rowcolor{OursRow}\textbf{\method{} (Ours)}, $\alpha=0$ & .1824$_{\pm.0091}$ & .4044$_{\pm.0207}$ & .5114$_{\pm.0122}$ \\
\midrule
\rowcolor{GroupRow}\multicolumn{4}{l}{\textit{PubMed}} \\
LPFormer & \best{.0864$_{\pm.0076}$} & \best{.1868$_{\pm.0145}$} & \best{.3111$_{\pm.0125}$} \\
BUDDY & \second{.0729$_{\pm.0004}$} & \second{.1533$_{\pm.0012}$} & \second{.2663$_{\pm.0025}$} \\
NCNC & .0378$_{\pm.0019}$ & .0748$_{\pm.0037}$ & .1694$_{\pm.0117}$ \\
SEAL (1-hop) & .0540$_{\pm.0044}$ & .1120$_{\pm.0069}$ & .1768$_{\pm.0089}$ \\
\rowcolor{OursRow}\textbf{\method{} (Ours)}, $\alpha=0$ & .0458$_{\pm.0011}$ & .1022$_{\pm.0050}$ & .1995$_{\pm.0065}$ \\
\bottomrule
\end{tabular}
\end{center}
\end{table*}
Our reproduced LPFormer result on Cora is below the published value of $0.168$ MRR \citep{10.1145/3637528.3672025}, and our NCNC result on PubMed is below the $0.0858$ reported there, so we use both only for comparison within our reproduced HeaRT setting. On PubMed SEAL reaches $0.0540\pm0.0044$ MRR, above the $0.0458\pm0.0011$ of \method{}.

\section{Component and Encoder Studies}
\label{app:components}
This appendix supports \Cref{sec:analysis}. We report the component and readout study in \Cref{tab:components}, the ablation of the flow and the PSE in \Cref{app:pse-ablation}, and the encoder ablation in \Cref{app:encoder}.
\begin{table*}[t]
\caption{\textbf{Component and readout study.} ROC-AUC $\uparrow$, mean $\pm$ population standard deviation over three seeds; rows are separate configurations, grouped by the design choice that changes; $\lambda=0$ in the construction, $w=0$, and $w=1$ rows, and $\lambda=0.05$ in the others.}
\label{tab:components}
\begin{center}
\small
\begin{tabular}{lccccc}
\toprule
Configuration $\downarrow$ / Dataset $\rightarrow$ & Cora & UMLS & DISEASES & PPI & Drug--Disease \\
\midrule
\rowcolor{GroupRow}
\multicolumn{6}{l}{\textit{Relation construction}} \\
Transport, joint & .554$_{\pm.007}$ & .259$_{\pm.012}$ & .502$_{\pm.019}$ & .724$_{\pm.006}$ & .574$_{\pm.008}$ \\
Relative displacement, joint & .750$_{\pm.006}$ & .786$_{\pm.046}$ & .860$_{\pm.021}$ & .648$_{\pm.012}$ & .561$_{\pm.007}$ \\
Transport, cross-endpoint & .779$_{\pm.005}$ & .890$_{\pm.010}$ & .800$_{\pm.003}$ & .506$_{\pm.008}$ & .526$_{\pm.008}$ \\
\midrule
\rowcolor{GroupRow}
\multicolumn{6}{l}{\textit{Density readout}} \\
Conditional log-density, $w=0$ & .803$_{\pm.005}$ & .876$_{\pm.006}$ & .908$_{\pm.005}$ & .736$_{\pm.004}$ & .561$_{\pm.010}$ \\
Contrast, $w=1$ & .911$_{\pm.004}$ & .915$_{\pm.015}$ & .915$_{\pm.003}$ & .808$_{\pm.006}$ & .622$_{\pm.003}$ \\
Contrast, selected $w^*$ & .911$_{\pm.004}$ & .908$_{\pm.007}$ & .912$_{\pm.002}$ & .823$_{\pm.002}$ & .640$_{\pm.004}$ \\
\midrule
\rowcolor{GroupRow}
\multicolumn{6}{l}{\textit{Training / auxiliary variants}} \\
+ contrastive field term ($\lambda=0.05$) & .911$_{\pm.004}$ & .919$_{\pm.005}$ & .912$_{\pm.002}$ & .814$_{\pm.005}$ & .627$_{\pm.001}$ \\
+ PSE, $\alpha>0$ & .894$_{\pm.005}$ & .909$_{\pm.008}$ & .913$_{\pm.006}$ & .883$_{\pm.001}$ & .797$_{\pm.002}$ \\
\bottomrule
\end{tabular}
\end{center}
\end{table*}

\subsection{Ablation of the Two Components}
\label{app:pse-ablation}
\method{} fuses the conditional flow with the PSE through the weight $\alpha$ of \Cref{eq:fusion}, selected on validation from $\{0,0.25,0.5,0.75\}$. We report the selected configuration, the selected configuration without the PSE ($\alpha=0$), the selected configuration with it ($\alpha>0$), and PSE-only, which removes the flow, for link prediction in \Cref{tab:pse-ablation} and for node PU ranking and DTI in \Cref{tab:pse-ablation-node}. The selected configuration coincides with one of the two middle rows on every dataset.
\begin{table*}[t]
\caption{\textbf{Flow and PSE ablation, link prediction.} ROC-AUC $\uparrow$, mean $\pm$ standard deviation over three held-out seeds; rows are the selected configuration, the selected configuration without the PSE ($\alpha=0$) and with it ($\alpha>0$), and PSE-only.}
\label{tab:pse-ablation}
\begin{center}
\small
\setlength{\tabcolsep}{1.9pt}
\begin{tabular}{lcccccccc}
\toprule
Configuration & Cora & CiteSeer & UMLS & WN18RR & DISEASES & Drug--Dis. & PPI & Ohmnet \\
\midrule
\rowcolor{OursRow}\makecell[l]{\textbf{\method{} (Ours)}\\selected $\alpha$} & .913$_{\pm.005}$ & .935$_{\pm.001}$ & .937$_{\pm.004}$ & .751$_{\pm.002}$ & .920$_{\pm.009}$ & .797$_{\pm.003}$ & .889$_{\pm.000}$ & .894$_{\pm.002}$ \\
\makecell[l]{Without the PSE\\$\alpha=0$} & .913$_{\pm.005}$ & .935$_{\pm.001}$ & .911$_{\pm.007}$ & .656$_{\pm.001}$ & .920$_{\pm.009}$ & .639$_{\pm.002}$ & .829$_{\pm.002}$ & .746$_{\pm.110}$ \\
\makecell[l]{With the PSE\\selected $\alpha>0$} & .908$_{\pm.005}$ & .906$_{\pm.004}$ & .937$_{\pm.004}$ & .751$_{\pm.002}$ & .922$_{\pm.006}$ & .797$_{\pm.003}$ & .889$_{\pm.000}$ & .894$_{\pm.002}$ \\
\makecell[l]{Without the flow\\PSE-only} & .695$_{\pm.004}$ & .592$_{\pm.007}$ & .856$_{\pm.003}$ & .735$_{\pm.003}$ & .708$_{\pm.011}$ & .800$_{\pm.003}$ & .884$_{\pm.001}$ & .870$_{\pm.002}$ \\
\bottomrule
\end{tabular}
\end{center}
\end{table*}

\begin{table*}[t]
\caption{\textbf{On node PU ranking the PSE adds to the flow, and on DTI the flow alone is selected \rev{on most folds}.} ROC-AUC $\uparrow$, mean $\pm$ standard deviation over three held-out seeds, with the same rows as \Cref{tab:pse-ablation}.}
\label{tab:pse-ablation-node}
\begin{center}
\small
\setlength{\tabcolsep}{3pt}
\begin{tabular}{lcccccc}
\toprule
& \multicolumn{2}{c}{Node PU ranking} & \multicolumn{4}{c}{DTI} \\
\cmidrule(lr){2-3}\cmidrule(lr){4-7}
Configuration & Cora & CiteSeer & Enzyme & Ion channel & GPCR & \makecell{Nuclear\\receptor} \\
\midrule
\rowcolor{OursRow}\makecell[l]{\textbf{\method{} (Ours)}\\selected $\alpha$} & .925$_{\pm.008}$ & .924$_{\pm.004}$ & \rev{.963$_{\pm.002}$} & \rev{.966$_{\pm.000}$} & \rev{.954$_{\pm.002}$} & \rev{.854$_{\pm.006}$} \\
\makecell[l]{Without the PSE\\$\alpha=0$} & .916$_{\pm.001}$ & .919$_{\pm.006}$ & \rev{.963$_{\pm.002}$} & \rev{.967$_{\pm.001}$} & \rev{.954$_{\pm.001}$} & \rev{.853$_{\pm.004}$} \\
\makecell[l]{With the PSE\\selected $\alpha>0$} & .925$_{\pm.008}$ & .924$_{\pm.004}$ & \rev{.948$_{\pm.002}$} & \rev{.962$_{\pm.000}$} & \rev{.924$_{\pm.001}$} & \rev{.855$_{\pm.003}$} \\
\makecell[l]{Without the flow\\PSE-only} & .868$_{\pm.021}$ & .841$_{\pm.012}$ & .798$_{\pm.000}$ & .825$_{\pm.000}$ & .661$_{\pm.000}$ & \rev{.487$_{\pm.007}$} \\
\bottomrule
\end{tabular}
\end{center}
\end{table*}

\subsection{Encoder Ablation}
\label{app:encoder}
In \Cref{tab:encoder-ablation}, we compare the three encoders with the other selected settings fixed.
\begin{table}[!h]
\caption{\textbf{The encoder matters most on PPI, where GAT is $0.097$ above GCN.} ROC-AUC $\uparrow$, mean $\pm$ population standard deviation over three seeds, with the other selected settings fixed; best in \textbf{bold}, second \underline{underlined}, ties underlined.}
\label{tab:encoder-ablation}
\begin{center}
\small
\begin{tabular}{lcccc}
\toprule
Encoder & Cora & CiteSeer & UMLS & PPI \\
\midrule
GCN & \best{.917$_{\pm.003}$} & \second{.922$_{\pm.001}$} & \second{.908$_{\pm.003}$} & \second{.726$_{\pm.003}$} \\
GAT & \second{.907$_{\pm.006}$} & \best{.937$_{\pm.002}$} & \best{.911$_{\pm.007}$} & \best{.823$_{\pm.002}$} \\
GIN & .838$_{\pm.011}$ & .800$_{\pm.002}$ & \second{.908$_{\pm.007}$} & .700$_{\pm.008}$ \\
\bottomrule
\end{tabular}
\end{center}
\end{table}
The $0.097$ gap between GAT and GCN on PPI shows that performance on PPI is sensitive to the encoder choice.

\section{Conditioning Mode}
\label{app:cond}
This appendix supports \Cref{sec:analysis}. Without the PSE, cross-endpoint conditioning is selected on five of the eight standard link-prediction datasets, namely CiteSeer, Cora, DISEASES, UMLS, and WN18RR, while PPI, Drug--Disease, and Ohmnet use joint conditioning. Among configurations with $\alpha>0$, cross-endpoint conditioning is selected on every graph except Drug--Disease. As we show with the component study in \Cref{tab:components}, the choice depends on the dataset: cross-endpoint conditioning raises the ROC-AUC of the transport readout on UMLS from $0.259$ to $0.890$ but lowers it on PPI from $0.724$ to $0.506$. Other conditioning results use different readouts or configurations, and we do not combine them with these numbers.

\section{Generative Quality versus Ranking}
\label{app:genrank}
\begin{figure*}[t]
\begin{center}
\includegraphics[width=0.62\textwidth]{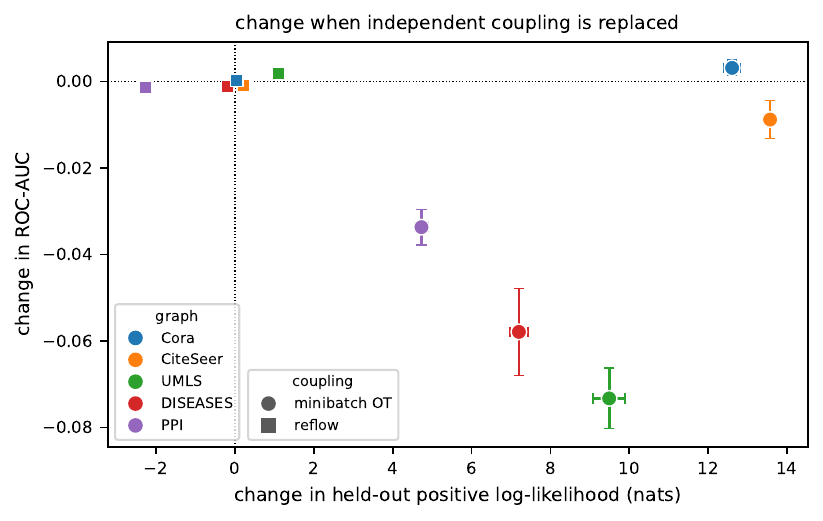}
\caption{\rev{\textbf{Positive-density quality against ranking.} Change in held-out positive log-likelihood (nats) and in ROC-AUC when independent coupling is replaced by minibatch OT (circles) or by one reflow pass (squares), mean $\pm$ population standard deviation over three seeds on the five graphs of \Cref{sec:analysis}.}}
\label{fig:genrank}
\end{center}
\end{figure*}

This appendix supports \Cref{sec:analysis}. The generative-quality experiment compares independent coupling, minibatch OT coupling, and one reflow pass on the same five graphs and three seeds. OT improves held-out positive log-likelihood on all five datasets, from $+4.7$ nats on PPI to $+13.6$ nats on CiteSeer. Candidate ROC-AUC changes by $-0.009$ on CiteSeer, $-0.034$ on PPI, $-0.058$ on DISEASES, $-0.073$ on UMLS, and $+0.003$ on Cora. Reflow remains within $\pm2$ nats in log-likelihood and $\pm0.002$ ROC-AUC. We express the comparison as paired changes relative to independent coupling and do not compare absolute log-likelihood and ROC-AUC values across couplings. \rev{\Cref{fig:genrank} plots the paired changes: OT moves every graph to the right and four of five down.}

\section{Direct Estimators of the Contrast}
\label{app:direct}
This appendix supports \Cref{sec:analysis}. To test whether a conditional flow is needed to estimate the contrast, we train classifiers that distinguish matched positive target--context pairs from independently recombined positive pairs, which estimates the $w=1$ contrast as a density ratio by classification \citep{2181148}. Both sides of this binary problem are constructed only from observed positive relations, and no non-edge is introduced as a training example. The encoder, graph, node features, conditioning mode, and dataset-specific configuration are kept fixed relative to \method{}, and we report the results in \Cref{tab:direct-full}.

\begin{table*}[t]
\caption{\textbf{Direct estimators of the contrast.} ROC-AUC $\uparrow$, mean $\pm$ population standard deviation over three held-out seeds; best in \textbf{bold}, second \underline{underlined}; \method{} is shown without the PSE ($\alpha=0$) because the direct estimators use positive relations only.}
\label{tab:direct-full}
\begin{center}
\small
\setlength{\tabcolsep}{1.9pt}
\begin{tabular}{lcccccccc}
\toprule
Estimator & Cora & CiteSeer & UMLS & WN18RR & DISEASES & Drug--Dis. & PPI & Ohmnet \\
\midrule
\rowcolor{GroupRow}\multicolumn{9}{l}{\textit{Direct estimation}} \\
Bilinear & \second{.817$_{\pm.012}$} & .805$_{\pm.009}$ & \best{.985$_{\pm.003}$} & \second{.671$_{\pm.003}$} & .678$_{\pm.012}$ & \second{.632$_{\pm.012}$} & .676$_{\pm.005}$ & .617$_{\pm.009}$ \\
MLP & .811$_{\pm.006}$ & \second{.918$_{\pm.004}$} & \second{.974$_{\pm.005}$} & \best{.715$_{\pm.002}$} & \second{.782$_{\pm.019}$} & .628$_{\pm.009}$ & \second{.711$_{\pm.018}$} & \second{.635$_{\pm.017}$} \\
\midrule
\rowcolor{GroupRow}\multicolumn{9}{l}{\textit{Flow-based scoring}} \\
\rowcolor{OursRow}\makecell[l]{\textbf{\method{} (Ours)},\\$\alpha=0$} & \best{.913$_{\pm.005}$} & \best{.935$_{\pm.001}$} & .911$_{\pm.007}$ & .656$_{\pm.001}$ & \best{.920$_{\pm.009}$} & \best{.639$_{\pm.002}$} & \best{.829$_{\pm.002}$} & \best{.746$_{\pm.110}$} \\
\bottomrule
\end{tabular}
\end{center}
\end{table*}

\begin{figure*}[t]
\begin{center}
\includegraphics[width=0.78\textwidth]{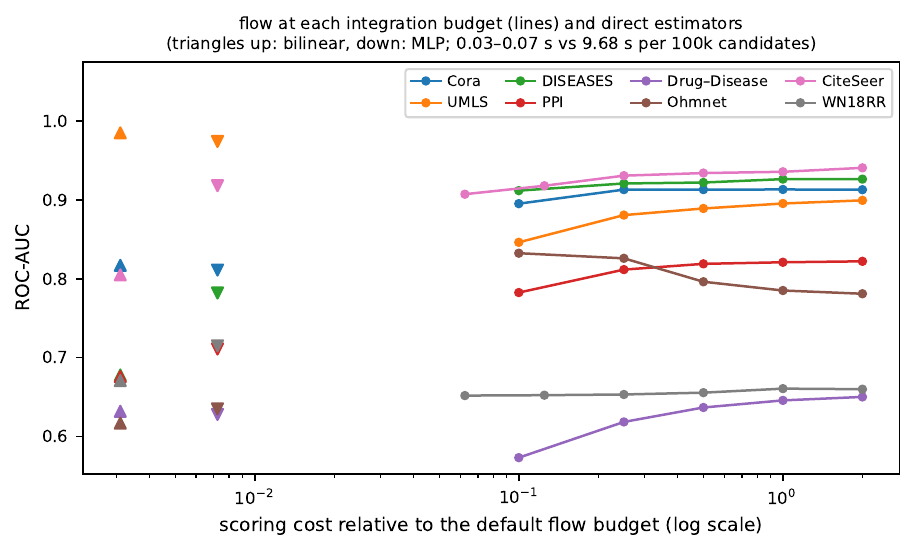}
\caption{\rev{\textbf{Accuracy against scoring cost.} ROC-AUC of the flow score at each integration budget (lines; \Cref{tab:qcost,tab:qcost-resid}, search seed, cost relative to the default budget) and of the bilinear (triangles up) and MLP (triangles down) direct estimators (\Cref{tab:direct-full}, seeds 1--3), placed at their measured $0.03$ to $0.07$\,s against the flow's $9.68$\,s per $100{,}000$ candidates.}}
\label{fig:cost}
\end{center}
\end{figure*}

The direct estimators contain $8$k to $104$k parameters, fit in $11$ to $54$ s, and score $100{,}000$ candidate pairs in $0.03$ to $0.07$ s, whereas \method{} requires $9.68$ s for the same scoring batch. The conditional flow is therefore the stronger estimator on six of eight datasets, and direct estimation is a cheaper alternative that is higher on UMLS and WN18RR. \rev{\Cref{fig:cost} places both on one accuracy--cost plane. The flow's cost is a fixed cost per call plus a term linear in the scoring budget (\Cref{app:runtime,app:qcost}), so reducing the budget at evaluation time moves it left along its line without retraining: five Euler steps instead of twenty cost a median $0.007$ ROC-AUC for a $3.3$ to $4.0\times$ speed-up, and on Ohmnet fewer steps are more accurate. The direct estimators sit two orders of magnitude further left. The margin of the flow is largest on DISEASES, PPI, and Ohmnet ($0.11$ to $0.14$) and negative on UMLS and WN18RR, so the right choice is a property of the graph that validation can decide: use the direct estimator where it matches the flow on validation, and the flow at a reduced budget elsewhere.}

\section{Model Selection with Positive-Only Validation Statistics}
\label{app:selection}
This appendix supports \Cref{sec:analysis}. The main configurations are selected by validation ROC-AUC computed from validation positives and sampled non-edges. We also tested two criteria that use positive examples only: the mean validation-positive score and a standardized gap between training-positive and validation-positive scores. Re-selecting the standard link-prediction configurations with these criteria lowers mean test ROC-AUC by $0.065$ without the PSE and $0.049$ with it, with a $0.264$ drop on PPI. Cora improves by $0.006$, UMLS by $0.011$, and Ohmnet by $0.034$, and DISEASES is unchanged. A single positive-only criterion is difficult to use across readouts because their score scales differ considerably; on CiteSeer, three readouts have mean validation-positive scores of $-117.3$, $21.0$, and $-12.5$. For this reason, we distinguish positive-only training from positive-only model selection in the main text.

\rev{\textbf{The fixed configuration.} The criteria above still choose a configuration for each dataset, so we also removed selection entirely. We fix one configuration, the default instance of the method described in \Cref{sec:method-ranking} and the configuration of \Cref{tab:target-edge}, rather than one chosen on data, and use it on all eight standard link-prediction datasets: a GCN encoder, FiLM conditioning, cross-endpoint conditioning, the $s_{w=1}$ readout, no reflow, and fusion weight $\alpha=0.5$. We evaluate it at the three reported seeds with the reported ensemble size and list the results in \Cref{tab:canonical}, together with the same configuration at $\alpha=0$. Mean test ROC-AUC falls by $0.061$ relative to per-dataset selection, from $0.880$ to $0.819$; the fixed configuration matches it on Ohmnet and is lower on the other seven datasets, and it remains above the $0.768$ of the strongest positive-only baseline on average and above the best learned one-class baseline on all datasets but CiteSeer. Without the PSE, the fixed configuration falls by $0.048$ relative to per-dataset selection at $\alpha=0$: it is higher on Cora ($+0.004$) and on Ohmnet ($+0.095$), the graph whose selected configuration at $\alpha=0$ is least stable across seeds ($0.746\pm0.110$), and lower by $0.010$ on CiteSeer, $0.115$ on UMLS, and $0.186$ on PPI. Choosing the single best configuration in hindsight, by mean validation ROC-AUC over all eight datasets, selects a multi-hop encoder with otherwise identical choices and does no better on average ($-0.048$ at $\alpha=0$ and $-0.058$ at $\alpha=0.5$), so the gap reflects differences between datasets rather than the choice of default. Per-dataset selection therefore matters, and the fixed configuration is the floor to expect when no trusted validation non-edges exist.}

\begin{table*}[t]
\caption{\rev{\textbf{One configuration fixed in advance on all eight link-prediction datasets} (GCN, FiLM, cross-endpoint conditioning, $s_{w=1}$, no reflow, $\alpha=0.5$), with the same configuration at $\alpha=0$. Test ROC-AUC, mean $\pm$ standard deviation over the three reported seeds, against per-dataset selection at the same setting in \Cref{tab:mainlink-revised,tab:pse-ablation}; $\Delta$ is fixed minus selected.}}
\label{tab:canonical}
\begin{center}
\small
\begin{tabular}{lcccccc}
\toprule
 & \multicolumn{3}{c}{\method{}, fixed, $\alpha=0.5$} & \multicolumn{3}{c}{Without the PSE, $\alpha=0$} \\
\cmidrule(lr){2-4}\cmidrule(lr){5-7}
Dataset & Fixed & Selected & $\Delta$ & Fixed & Selected & $\Delta$ \\
\midrule
Cora & \rev{.855$_{\pm.005}$} & .913 & \rev{$-$.058} & \rev{.917$_{\pm.003}$} & .913 & \rev{$+$.004} \\
CiteSeer & \rev{.798$_{\pm.007}$} & .935 & \rev{$-$.137} & \rev{.925$_{\pm.004}$} & .935 & \rev{$-$.010} \\
UMLS & \rev{.873$_{\pm.006}$} & .937 & \rev{$-$.064} & \rev{.796$_{\pm.016}$} & .911 & \rev{$-$.115} \\
WN18RR & \rev{.691$_{\pm.002}$} & .751 & \rev{$-$.060} & \rev{.574$_{\pm.002}$} & .656 & \rev{$-$.082} \\
DISEASES & \rev{.879$_{\pm.012}$} & .920 & \rev{$-$.041} & \rev{.887$_{\pm.008}$} & .920 & \rev{$-$.033} \\
Drug--Disease & \rev{.747$_{\pm.005}$} & .797 & \rev{$-$.050} & \rev{.586$_{\pm.007}$} & .639 & \rev{$-$.053} \\
PPI & \rev{.812$_{\pm.004}$} & .889 & \rev{$-$.077} & \rev{.642$_{\pm.008}$} & .829 & \rev{$-$.186} \\
Ohmnet & \rev{.894$_{\pm.001}$} & .894 & \rev{.000} & \rev{.841$_{\pm.006}$} & .746 & \rev{$+$.095} \\
\midrule
Mean & \rev{.819} & .880 & \rev{$-$.061} & \rev{.771} & .819 & \rev{$-$.048} \\
\bottomrule
\end{tabular}
\end{center}
\end{table*}

\rev{\textbf{Contaminated validation.} The contamination runs of \Cref{app:contam} select each configuration on clean validation pairs. To test whether the retention of \method{} depends on that, we repeated the intervention on the five graphs other than PubMed with the validation set contaminated as well: validation negatives are subsampled to one per validation positive, and the same fraction $\gamma$ of them is replaced by hidden true edges, so that configuration and checkpoint selection see the same contamination as training, while the test set stays clean. \Cref{tab:contam-val} reports retention over seeds 1 to 3 for \method{} and for BUDDY and NCNC, the strongest methods trained with negatives in \Cref{tab:contam-cora}. \method{} retains $0.997$ to $1.001$ on Cora, CiteSeer, PPI, and WN18RR, and $0.972$ on Ohmnet, where its ROC-AUC varies between $0.783$ and $0.840$ across contamination levels with standard deviations up to $0.035$. BUDDY and NCNC retain $0.879$ to $0.998$, so the robustness of \method{} does not rest on clean validation labels.}

\begin{table*}[t]
\caption{\rev{\textbf{Retention when validation is contaminated too.} Retention at $\gamma=0.40$ relative to $\gamma=0$, from seed means over seeds 1 to 3, with the validation negatives contaminated at the same rate $\gamma$ as the training negatives.}}
\label{tab:contam-val}
\begin{center}
\small
\setlength{\tabcolsep}{4pt}
\begin{tabular}{lccccc}
\toprule
Method & Cora & CiteSeer & PPI & WN18RR & Ohmnet \\
\midrule
\rowcolor{GroupRow}\multicolumn{6}{l}{\textit{Trained with negatives}} \\
NCNC & \rev{0.953} & \rev{0.974} & \rev{0.998} & \rev{0.945} & \rev{0.994} \\
BUDDY & \rev{0.963} & \rev{0.975} & \rev{0.934} & \rev{0.879} & \rev{0.974} \\
\midrule
\rowcolor{GroupRow}\multicolumn{6}{l}{\textit{Observed positives only, selected on contaminated validation}} \\
\rowcolor{OursRow}\textbf{\method{} (Ours)} & \rev{0.997} & \rev{1.000} & \rev{0.997} & \rev{1.001} & \rev{0.972} \\
\bottomrule
\end{tabular}
\end{center}
\end{table*}

\section{Class-as-Positive Discovery}
\label{app:class45}
This appendix supports \Cref{sec:analysis}. The class-as-positive study contains 45 tasks from eight graphs, namely the five heterophilous benchmarks of \citet{platonov2024criticallookevaluationgnns} (Roman-empire, Amazon-ratings, Minesweeper, Tolokers, and Questions) and Cora, CiteSeer, and PubMed \citep{10.1609/aimag.v29i3.2157}, with four reveal ratios $\kappa\in\{0.05, 0.10, 0.20, 0.50\}$, the fraction of the class that is observed, 10 seeds, and 1,800 runs. The main metric is lift, the AUPRC divided by the positive rate of the evaluation set, with ROC-AUC as a secondary summary. We fix one recipe in advance for every task: the node configuration of \Cref{app:node-dti}, scored by the conditional log-density ($w=0$, the readout selected in node PU ranking) and rank-fused at $\alpha=0.5$ with the node PSE, the $k$-hop walk counts into the observed positives. This is \method{} at a fixed fusion weight $\alpha=0.5$. The construction differs from node PU ranking, which we report in \Cref{app:node-dti}.

\textbf{What labeled negatives add.}
To measure how much of the remaining gap is due to supervision, we train one supervised network per cell on the same observed positives plus labeled negatives that no other row in this study uses, reporting GCN and GAT separately and without encoder selection, for $1{,}080$ cells over the same classes, reveal ratios, and three seeds. The comparison is paired over (graph, class, reveal ratio, seed). A supervised GCN gains $0.071$ ROC-AUC and $2.21$ lift on average and leads on $366$ of $540$ shared cells; GAT gains $0.059$ and $1.56$ and leads on $344$. \textbf{The supervised network is an aggregate ceiling rather than a cell-by-cell one}: on $32\%$ to $36\%$ of cells, \method{}, which uses no negative labels, matches or exceeds it. The two metrics also move in opposite directions as more positives are observed. The ROC-AUC gain falls from $0.095$ to $0.029$ between $\kappa=0.05$ and $\kappa=0.50$, while the lift gain rises from $0.86$ to $3.50$, so clean negatives add global separation when positives are scarce and precision at the top of the ranking when they are plentiful. We report this network as an oracle. Its candidate set is smaller than that of the positive-only cells by the negatives it trains on, so lift, not AUPRC, is the comparable quantity.

\textbf{What the unlabeled candidates add.}
GPL \citep{3692070.3694282} is a graph PU method: it trains on the observed positives and the unlabeled nodes, with the observed-positive rate as its class prior. We ran our reimplementation, described in \Cref{app:bl-gpl}, on all $1{,}800$ cells and scored the same held-out and negative nodes. GPL exceeds chance AUPRC in $98.1\%$ of cells, against $95.4\%$ for \method{}. In paired comparison, GPL leads by $1.48$ lift and $0.057$ ROC-AUC on average, and \method{} matches or exceeds it on $33\%$ of cells, close to its share against the negative-label oracle above. The gap lies mainly on the citation graphs, with $-3.11$ lift on Cora and $-0.87$ on CiteSeer, while the two are level on Amazon-ratings and Tolokers. On Roman-empire, \method{} with $\alpha=0$ is $7.56$ lift above GPL, while \method{} at $\alpha=0.5$ is $2.10$ below it, which reflects the fusion cost discussed below. GPL belongs to the PU group, so it measures the benefit of training on the unlabeled candidates, not where \method{} ranks among positive-only methods.

\begin{table*}[t]
\caption{\textbf{Lift grows with the reveal ratio on the citation graphs and stays close to chance on most heterophilous benchmarks.} Mean lift of \method{} at $\alpha=0.5$ over each dataset's classes and ten seeds, for four reveal ratios $\kappa$, followed by the mean ROC-AUC at the lowest and highest $\kappa$.}
\label{tab:class45}
\begin{center}
\small
\begin{tabular}{lcccccc}
\toprule
Dataset & $\kappa=0.05$ & $0.10$ & $0.20$ & $0.50$ & ROC-AUC, $0.05$ & ROC-AUC, $0.50$ \\
\midrule
\rowcolor{GroupRow}\multicolumn{7}{l}{\textit{Citation graphs}} \\
Cora & 1.9 & 2.1 & 2.8 & 7.2 & .624 & .880 \\
CiteSeer & 1.5 & 1.7 & 2.4 & 5.6 & .534 & .852 \\
PubMed & 2.5 & 2.7 & 3.0 & 4.0 & .857 & .917 \\
\midrule
\rowcolor{GroupRow}\multicolumn{7}{l}{\textit{Heterophilous benchmarks}} \\
Roman-empire & 5.6 & 5.3 & 5.0 & 4.7 & .705 & .803 \\
Amazon-ratings & 1.4 & 1.5 & 1.8 & 2.0 & .569 & .659 \\
Questions & 1.3 & 1.4 & 1.5 & 1.6 & .523 & .554 \\
Tolokers & 1.2 & 1.3 & 1.3 & 1.4 & .560 & .565 \\
Minesweeper & 1.1 & 1.1 & 1.2 & 1.2 & .572 & .597 \\
\bottomrule
\end{tabular}
\end{center}
\end{table*}
We report lift by dataset in \Cref{tab:class45}. Across all runs, $95.4\%$ exceed chance AUPRC. Fusion is not uniformly beneficial: on Cora, PSE-only reaches $6.67\times$ chance against $3.48\times$ for \method{} at $\alpha=0.5$ and is higher in $88\%$ of the $280$ Cora runs, while on Roman-empire \method{} with $\alpha=0$ reaches $14.83\times$, PSE-only $1.06\times$, and \method{} at $\alpha=0.5$ reaches $5.17\times$. Pooled feature separability correlates with the reported lift at Spearman $\rho=0.822$, compared with $\rho=0.180$ for adjusted homophily \citep{3666122.3666147}. The pooled correlation between the PSE gain and adjusted homophily is high ($\rho=0.809$) but weak within the one graph with enough classes to test it, as we show in \Cref{app:priorgain}, so we do not interpret it as a within-graph effect.

\section{Dataset Controls on the Recoverability Claim}
\label{app:recov-controls}
This appendix supports \Cref{sec:analysis}. The recoverability correlation in the main text pools $45$ class-as-positive tasks from eight graphs. A pooled correlation over eight datasets does not distinguish a property that predicts recovery from a between-dataset difference that happens to co-vary with it. We therefore apply three controls to the $1{,}800$ individual runs behind these tasks, with no new runs. At this run level the pooled correlations with lift are $0.686$ for feature separability, $0.187$ for label informativeness, and $0.010$ for adjusted homophily; the task-level values of the main text average each task's $40$ runs.

\textbf{Within-dataset correlations.}
Computed separately inside each graph, feature separability stays positive on all five
graphs with at least three classes, and is largest on Roman-empire ($+0.657$, $18$ classes)
and PubMed ($+0.782$). Adjusted homophily \citep{3666122.3666147} behaves differently: $+0.158$ within CiteSeer,
$+0.201$ within Roman-empire, $-0.100$ within Amazon-ratings and $-0.546$ within PubMed,
while its pooled value over the runs is $+0.010$.

\textbf{Leave-one-dataset-out.}
Refitting the pooled correlation eight times, each time holding out one graph, feature
separability stays in $[+0.616,+0.740]$ so no single dataset drives it. Adjusted homophily
ranges over $[-0.099,+0.608]$ and label informativeness over $[+0.098,+0.627]$; both are
therefore statements about which graphs are in the pool.

\textbf{Dataset fixed effects.}
To control for dataset membership and the other diagnostics simultaneously, we regress the standardized lift of \method{} with $\alpha=0$ on all five standardized diagnostics plus dataset indicators, with standard errors clustered by class ($45$ clusters, CR1 finite-sample correction). Feature separability has the largest and most precisely estimated coefficient, $\beta=+1.419$ with $t$-statistic $3.63$. Adjusted homophily has $\beta=+1.093$ with $t$-statistic $1.83$ and is not distinguishable from zero. Label informativeness has a pooled run-level correlation of $+0.187$ but a fitted coefficient of $-1.007$ with $t$-statistic $-2.11$: its sign flips once graph identity is controlled for, the pattern expected of a between-dataset artifact. The two size variables are small and negative: mean degree within the class has $\beta=-0.265$ with $t$-statistic $-2.08$, and class prevalence has $\beta=-0.308$ with $t$-statistic $-2.47$, so denser and more common classes are marginally harder to recover once the other diagnostics are held fixed.

\textbf{Summary.}
Feature separability is both the largest pooled correlate and the one that holds under all three controls, and we report the adjusted homophily comparison as a within-graph observation only.

\section{Which Component Helps, and Where}
\label{app:priorgain}
This appendix supports \Cref{sec:analysis}. The class-as-positive study records \method{} at $\alpha=0$ and $\alpha=0.5$ and PSE-only, which lets us compare the contributions of the flow and the PSE. We define, per class and in lift units, the PSE gain as the lift of PSE-only minus the lift of \method{} with $\alpha=0$. Pooled over the 45 classes, it correlates with adjusted homophily at $\rho=+0.809$ and with label informativeness at $+0.631$, and negatively with feature separability at $-0.332$; the cost of fusing is largest where features are strong ($\rho=-0.695$). Within graphs, however, the association does not hold: the correlation is $+0.106$ over the 18 classes of Roman-empire and $-0.071$ over the seven of Cora, while CiteSeer ($+0.714$) and Amazon-ratings ($+0.700$) have only six and five classes, too few for a within-graph estimate. The pooled association is therefore largely between datasets, and it should not be used to select the fusion weight per class. It agrees with the observation that graph structure is not uniformly useful \citep{3692070.3692201,3666122.3667373,lee2024netinfofframeworkmeasuringexploiting}.

\section{Runtime Measurements}
\label{app:runtime}
This appendix supports \Cref{sec:analysis}. We time one scoring call on Cora as the number of candidates grows, for \method{} and for the sampled-negative baselines, each timed at its own prediction step so that both sides of the comparison are measured, and we report the medians of three repeats in \Cref{tab:runtime}. BUDDY, LPFormer, and SEAL scale linearly with the candidate set, whereas NCNC and \method{} have a fixed cost followed by linear growth; the fixed cost of \method{}, about $1.34$\,s per call, dominates up to roughly 10k candidates. At 1k candidates \method{} has the highest cost of the five; past its knee it is cheaper than SEAL beyond about $7{,}400$ candidates and more expensive than LPFormer at all sizes. The comparison is not fully symmetric: the SEAL time is a lower bound because it covers the forward pass over already extracted subgraphs, and the NCNC encoder forward pass ($0.4$\,ms) lies outside its timed region, whereas the \method{} time includes all computation, which inflates its constant. In \Cref{app:qcost}, we vary the scoring budget itself and find that the default budget is about four times larger than the knee of the quality--cost curve on six of the eight graphs.

\begin{table*}[t]
\caption{\textbf{Scoring time on Cora.} Seconds per scoring call, median of three repeats; the last column is the cost of $100\times$ more candidates. $^\ddagger$SEAL covers only the forward pass over already extracted subgraphs, so it is a lower bound.}
\label{tab:runtime}
\begin{center}
\small
\setlength{\tabcolsep}{6pt}
\begin{tabular}{lcccccc}
\toprule
Method & 1k & 5k & 10k & 50k & 100k & $100\times$ cost \\
\midrule
NCNC & 0.002 & 0.002 & 0.002 & 0.003 & 0.006 & $3.5\times$ \\
BUDDY & 0.006 & 0.024 & 0.045 & 0.354 & 0.556 & $94.5\times$ \\
LPFormer & 0.026 & 0.123 & 0.238 & 1.181 & 2.372 & $92.6\times$ \\
SEAL$^\ddagger$ & 0.186 & 0.913 & 1.819 & 9.065 & 18.219 & $97.9\times$ \\
\rowcolor{OursRow}\textbf{\method{} (Ours)} & 1.342 & 1.344 & 1.373 & 4.863 & 9.676 & $7.2\times$ \\
\bottomrule
\end{tabular}
\end{center}
\end{table*}

\section{Scoring Budget and the Quality--Cost Frontier}
\label{app:qcost}
This appendix supports \Cref{sec:method-ranking,sec:analysis}. The scoring cost is set by a Monte Carlo budget chosen at evaluation time, so it can be varied without retraining. We re-score the same candidate sets with the same trained ensembles at each setting, so the comparison is paired: the same weights and candidates, with only the budget changing. These runs use the search seed, which is not one of the reported evaluation seeds, so the ROC-AUC values below describe the shape of the frontier rather than the values reported elsewhere.

The relevant budget depends on the selected readout. The residual readouts, selected on CiteSeer and WN18RR, spend their time on the number of time samples $K$, default $32$, whereas the other six graphs select $s_w$, which is built from the conditional log-density and is governed by the number of integration steps of the change-of-variables solver, default $20$.

\textbf{Residual readouts.} The residual readouts avoid integrating \Cref{eq:cnf-density}. They use the per-example value of \Cref{eq:cfm} as a transport residual,
\begin{equation}
R(z_1,c)=\mathbb E_{z_0,t}\left[\left\|v_\theta(z_t,t,c)-(z_1-z_0)\right\|_2^2\right],
\label{eq:transport-cost}
\end{equation}
estimated with $K$ independent draws of $(z_0,t)$; it is small when the velocity field already transports noise onto $z_1$ under context $c$. The transport-cost readout scores $-R(z_1,c)$, and two contrasts play the role that \Cref{eq:ratio} plays for the log-density,
\begin{equation}
\begin{aligned}
r^{\rm tr}(z_1,c)&=R(z_1,\varnothing)-R(z_1,c),\\
r^{\rm rel}(z_1,c)&=R(z_1,\tilde c)-R(z_1,c),
\end{aligned}
\label{eq:residual-readouts}
\end{equation}
for the transport-contrast and relative-cost readouts, where $\tilde c$ is the context of another candidate in the same batch rather than a sampled non-edge. The first asks whether the relation context helps at all, the second whether this context helps more than an unrelated one. Both are combined across endpoints as in \Cref{eq:pair-score}.

\begin{table*}[t]
\caption{\textbf{Integration-step budget.} ROC-AUC at each number of integration steps for the six graphs whose readout integrates \Cref{eq:cnf-density}; the default of $20$ steps is in bold; single seed (the search seed).}
\label{tab:qcost}
\begin{center}
\small
\setlength{\tabcolsep}{5pt}
\begin{tabular}{llccccc}
\toprule
Dataset & Readout & $2$ & $5$ & $10$ & $\mathbf{20}$ & $40$ \\
\midrule
Cora & $s_{w=1}$ & .8952 & .9130 & .9130 & \textbf{.9132} & .9129 \\
UMLS & $s_{w=0.75}$ & .8462 & .8807 & .8891 & \textbf{.8954} & .8994 \\
DISEASES & $s_{w=0.75}$ & .9117 & .9208 & .9220 & \textbf{.9263} & .9263 \\
PPI & $s_{w=0.75}$ & .7825 & .8116 & .8189 & \textbf{.8209} & .8221 \\
Drug--Disease & $s_{w=0.75}$ & .5732 & .6185 & .6368 & \textbf{.6458} & .6502 \\
Ohmnet & $s_{w=1}$ & .8324 & .8259 & .7962 & \textbf{.7851} & .7810 \\
\bottomrule
\end{tabular}
\end{center}
\end{table*}

\begin{table*}[t]
\caption{\textbf{Time-sample budget of the residual readouts.} ROC-AUC at each number of time samples $K$ for the two graphs that select a residual readout; the default $K=32$ is in bold; single seed (the search seed).}
\label{tab:qcost-resid}
\begin{center}
\small
\setlength{\tabcolsep}{5pt}
\begin{tabular}{llcccccc}
\toprule
Dataset & Readout & $2$ & $4$ & $8$ & $16$ & $\mathbf{32}$ & $64$ \\
\midrule
CiteSeer & transport contrast & .9072 & .9179 & .9307 & .9340 & \textbf{.9356} & .9406 \\
WN18RR & relative cost & .6519 & .6524 & .6533 & .6556 & \textbf{.6607} & .6600 \\
\bottomrule
\end{tabular}
\end{center}
\end{table*}

We report the integration-step sweep in \Cref{tab:qcost} and the time-sample sweep in \Cref{tab:qcost-resid}. The residual readouts change by at most $0.007$ ROC-AUC beyond $K=16$ time samples. Three observations follow. First, the default budget is about $4\times$ larger than the knee on the likelihood path: at $5$ steps the six graphs run $3.3$ to $4.0\times$ faster for a median ROC-AUC cost of $0.007$, and on Cora the cost is $0.0002$. Below $5$ steps the solver degrades on every graph, by $0.018$ on Cora and $0.073$ on Drug--Disease. Second, two graphs are slightly under-budgeted: CiteSeer gains $0.0050$ at $K=64$ and Drug--Disease gains $0.0044$ at $40$ steps, so the default has not converged there. Third, Ohmnet inverts: its curve decreases monotonically in the budget, and the cheapest setting is its most accurate by $0.047$. Ohmnet selects $s_{w=1}$, the full contrast, in which both terms are integrated, so their errors may partially cancel; we report this as a single-graph observation, not as a mechanism. Peak memory is unaffected by either budget on all eight graphs and varies only with the candidate-set size, from $79$\,MB at $1{,}366$ candidates to $778$\,MB at $26{,}853$, because both budgets are accumulated and not materialized, so only compute time is traded here.

\section{\texorpdfstring{\rev{Degree-Aware Evaluation and Positive-Only Decision Thresholds}}{Degree-Aware Evaluation and Positive-Only Decision Thresholds}}
\label{app:degree}
\rev{This appendix supports \Cref{sec:dti-main,sec:pair-information,sec:conclusion}. Standard link-prediction protocols pair each test positive with uniformly sampled non-edges, which are concentrated on low-degree pairs, so a scorer that prefers well-connected endpoints is rewarded by the protocol itself \citep{pmlr-v267-aiyappa25a,doi:10.1073/pnas.2416646122}; the PSE contains endpoint degrees, so this applies to it directly. We therefore re-evaluate \method{} and the parameter-free scores of \Cref{tab:mainlink-revised} on the same test positives against two further negative sets, drawn with the splits and seeds of \Cref{tab:mainlink-revised}: \emph{degree-corrected} non-edges, in which each endpoint is drawn with probability proportional to its training degree (the configuration-model null, so the negatives have the positives' endpoint-degree distribution in expectation), and \emph{degree-matched} non-edges, one per test positive $(u,v)$ with endpoints in the same $\log_2$-degree bins as $u$ and $v$, side-aware on the bipartite graphs. Known edges are excluded from both. We also report a degree-stratified ROC-AUC, with the test positives split into tertiles of endpoint-degree sum and each tertile ranked against all negatives of the set.}

\rev{\textbf{Results.} \Cref{tab:degree-aware} reports the positive-only scorers and \Cref{tab:degree-aware-baselines} the methods trained with sampled negatives, scored on identical negatives. The correction does what it is meant to: on Cora the mean endpoint-degree sum is $16.4$ for test positives and $6.6$ for the standard non-edges, and $17.3$ and $15.7$ for the degree-corrected and degree-matched sets. Two groups of graphs emerge. On Cora, CiteSeer, UMLS, and DISEASES the flow keeps $0.840$ to $0.915$ ROC-AUC on degree-corrected non-edges, while the PSE alone falls to $0.540$ on Cora, $0.459$ on CiteSeer, and $0.530$ on DISEASES: on these graphs the PSE is largely a degree score and the flow is not. On WN18RR, Drug--Disease, PPI, and Ohmnet, whose attributes carry little pair information, \method{} and the PSE fall to $0.505$ to $0.630$ and the parameter-free baselines to $0.500$ to $0.666$. Degree stratification of the standard negatives shows the same split: on the lowest-degree tertile of test positives the flow reaches $0.831$ on Cora and $0.874$ on CiteSeer against $0.408$ and $0.219$ for the PSE, whereas on PPI and Ohmnet the PSE is higher on that tertile ($0.761$ against $0.727$, and $0.729$ against $0.628$).}

\begin{table*}[t]
\caption{\rev{\textbf{Positive-only scorers on standard, degree-corrected, and degree-matched non-edges.} Test ROC-AUC $\uparrow$, mean over the three reported seeds, with the splits and configurations of \Cref{tab:mainlink-revised}; best in \textbf{bold}, second \underline{underlined} within each block; 3-path is defined only on the bipartite graphs. The standard rows are recomputed here and agree with \Cref{tab:pse-ablation} to within $0.003$, except the flow alone on Ohmnet ($0.814$ here, $0.746_{\pm.110}$ there). The last block gives the mean endpoint-degree sum (training degrees) of the test positives and of each negative set.}}
\label{tab:degree-aware}
\begin{center}
\small
\setlength{\tabcolsep}{4pt}
\begin{tabular}{lcccccccc}
\toprule
Scorer & Cora & CiteSeer & UMLS & WN18RR & DISEASES & Drug--Dis. & PPI & Ohmnet \\
\midrule
\rowcolor{GroupRow}\multicolumn{9}{l}{\textit{Standard non-edges}} \\
\rowcolor{OursRow}\method{}, $\alpha=0$ & \rev{\best{.913}} & \rev{\best{.935}} & \rev{.911} & \rev{.655} & \rev{\second{.920}} & \rev{.639} & \rev{.828} & \rev{.814} \\
\rowcolor{OursRow}\method{}, with the PSE & \rev{\second{.908}} & \rev{\second{.909}} & \rev{\best{.937}} & \rev{\best{.751}} & \rev{\best{.922}} & \rev{.796} & \rev{\best{.889}} & \rev{\best{.894}} \\
PSE-only & \rev{.695} & \rev{.592} & \rev{.856} & \rev{\second{.735}} & \rev{.708} & \rev{\second{.800}} & \rev{\second{.884}} & \rev{.870} \\
Feature cosine & \rev{.763} & \rev{.833} & \rev{.781} & \rev{.573} & \rev{.522} & \rev{.518} & \rev{.473} & \rev{.620} \\
Adamic--Adar & \rev{.718} & \rev{.664} & \rev{\second{.923}} & \rev{.565} & \rev{.500} & \rev{.500} & \rev{.867} & \rev{\second{.882}} \\
3-path & -- & -- & -- & -- & \rev{.914} & \rev{\best{.825}} & -- & -- \\
\rowcolor{GroupRow}\multicolumn{9}{l}{\textit{Degree-corrected non-edges}} \\
\rowcolor{OursRow}\method{}, $\alpha=0$ & \rev{\best{.867}} & \rev{\best{.903}} & \rev{.840} & \rev{\second{.630}} & \rev{\best{.915}} & \rev{.549} & \rev{.505} & \rev{.535} \\
\rowcolor{OursRow}\method{}, with the PSE & \rev{\second{.849}} & \rev{\second{.849}} & \rev{\best{.877}} & \rev{.571} & \rev{\second{.885}} & \rev{\second{.591}} & \rev{\second{.546}} & \rev{.621} \\
PSE-only & \rev{.540} & \rev{.459} & \rev{.759} & \rev{.529} & \rev{.530} & \rev{.587} & \rev{.545} & \rev{.559} \\
Feature cosine & \rev{.755} & \rev{.834} & \rev{.787} & \rev{\best{.655}} & \rev{.495} & \rev{.510} & \rev{.502} & \rev{\second{.663}} \\
Adamic--Adar & \rev{.712} & \rev{.658} & \rev{\second{.857}} & \rev{.564} & \rev{.500} & \rev{.500} & \rev{\best{.647}} & \rev{\best{.666}} \\
3-path & -- & -- & -- & -- & \rev{.845} & \rev{\best{.614}} & -- & -- \\
\rowcolor{GroupRow}\multicolumn{9}{l}{\textit{Degree-matched non-edges}} \\
\rowcolor{OursRow}\method{}, $\alpha=0$ & \rev{\best{.893}} & \rev{\best{.893}} & \rev{\second{.792}} & \rev{\second{.640}} & \rev{\best{.892}} & \rev{\second{.539}} & \rev{.514} & \rev{.531} \\
\rowcolor{OursRow}\method{}, with the PSE & \rev{\second{.881}} & \rev{\second{.868}} & \rev{\best{.847}} & \rev{\best{.662}} & \rev{\second{.877}} & \rev{\best{.543}} & \rev{\second{.546}} & \rev{.612} \\
PSE-only & \rev{.637} & \rev{.584} & \rev{.634} & \rev{.634} & \rev{.611} & \rev{.537} & \rev{.545} & \rev{.550} \\
Feature cosine & \rev{.765} & \rev{.833} & \rev{.789} & \rev{.627} & \rev{.496} & \rev{.506} & \rev{.502} & \rev{\best{.660}} \\
Adamic--Adar & \rev{.717} & \rev{.657} & \rev{.788} & \rev{.565} & \rev{.500} & \rev{.500} & \rev{\best{.646}} & \rev{\second{.657}} \\
\rowcolor{GroupRow}\multicolumn{9}{l}{\textit{Mean endpoint-degree sum}} \\
Test positives & \rev{16.4} & \rev{10.3} & \rev{118.9} & \rev{37.4} & \rev{37.8} & \rev{143.3} & \rev{95.0} & \rev{190.0} \\
Standard non-edges & \rev{6.6} & \rev{4.6} & \rev{76.4} & \rev{6.7} & \rev{11.3} & \rev{82.5} & \rev{30.3} & \rev{53.4} \\
Degree-corrected & \rev{17.3} & \rev{12.1} & \rev{92.3} & \rev{39.2} & \rev{32.8} & \rev{126.2} & \rev{89.8} & \rev{175.7} \\
Degree-matched & \rev{15.7} & \rev{9.9} & \rev{105.9} & \rev{35.8} & \rev{37.1} & \rev{135.7} & \rev{90.1} & \rev{181.8} \\
\bottomrule
\end{tabular}
\end{center}
\end{table*}

\rev{The methods trained with sampled negatives lose $0.01$ to $0.06$ under degree correction on Cora, CiteSeer, and UMLS, about as much as the flow ($0.03$ to $0.07$). On WN18RR, PPI, and Ohmnet they lose $0.06$ to $0.30$ relative to \Cref{tab:additional-pairs-revised} but keep $0.58$ to $0.87$ ROC-AUC.}

\begin{table*}[t]
\caption{\rev{\textbf{Methods trained with sampled negatives on the same degree-aware negatives.} Test ROC-AUC $\uparrow$, mean $\pm$ population standard deviation over the three reported seeds, each method trained as in \Cref{tab:additional-pairs-revised} and scored on the negatives of \Cref{tab:degree-aware}; the bipartite graphs are not run, as in \Cref{tab:additional-pairs-revised}. Best in \textbf{bold}, second \underline{underlined} within each block.}}
\label{tab:degree-aware-baselines}
\begin{center}
\small
\setlength{\tabcolsep}{3pt}
\begin{tabular}{lcccccc}
\toprule
Method & Cora & CiteSeer & UMLS & WN18RR & PPI & Ohmnet \\
\midrule
\rowcolor{GroupRow}\multicolumn{7}{l}{\textit{Degree-corrected non-edges}} \\
SEAL & \rev{.836$_{\pm.025}$} & \rev{.835$_{\pm.019}$} & \rev{\second{.972}$_{\pm.003}$} & \rev{\best{.870}$_{\pm.015}$} & \rev{\best{.634}$_{\pm.009}$} & \rev{\best{.731}$_{\pm.009}$} \\
BUDDY & \rev{.885$_{\pm.010}$} & \rev{\second{.922}$_{\pm.003}$} & \rev{\best{.975}$_{\pm.001}$} & \rev{.686$_{\pm.005}$} & \rev{.575$_{\pm.002}$} & \rev{.706$_{\pm.002}$} \\
NCNC & \rev{\best{.936}$_{\pm.013}$} & \rev{\best{.949}$_{\pm.001}$} & \rev{.938$_{\pm.002}$} & \rev{\second{.762}$_{\pm.003}$} & \rev{.601$_{\pm.007}$} & \rev{.715$_{\pm.008}$} \\
LPFormer & \rev{\second{.888}$_{\pm.010}$} & \rev{.917$_{\pm.010}$} & \rev{.946$_{\pm.009}$} & \rev{.752$_{\pm.018}$} & \rev{\second{.612}$_{\pm.006}$} & \rev{\second{.730}$_{\pm.002}$} \\
\rowcolor{OursRow}\method{}, $\alpha=0$ & \rev{.867$_{\pm.011}$} & \rev{.903$_{\pm.006}$} & \rev{.840$_{\pm.017}$} & \rev{.630$_{\pm.005}$} & \rev{.505$_{\pm.003}$} & \rev{.535$_{\pm.011}$} \\
\rowcolor{OursRow}\method{}, with the PSE & \rev{.849$_{\pm.007}$} & \rev{.849$_{\pm.007}$} & \rev{.877$_{\pm.013}$} & \rev{.571$_{\pm.005}$} & \rev{.546$_{\pm.005}$} & \rev{.621$_{\pm.003}$} \\
\rowcolor{GroupRow}\multicolumn{7}{l}{\textit{Degree-matched non-edges}} \\
SEAL & \rev{.851$_{\pm.022}$} & \rev{.772$_{\pm.025}$} & \rev{\best{.960}$_{\pm.005}$} & \rev{\best{.864}$_{\pm.005}$} & \rev{\best{.633}$_{\pm.002}$} & \rev{\second{.713}$_{\pm.007}$} \\
BUDDY & \rev{.903$_{\pm.004}$} & \rev{\second{.927}$_{\pm.006}$} & \rev{\second{.959}$_{\pm.003}$} & \rev{.701$_{\pm.006}$} & \rev{.575$_{\pm.003}$} & \rev{.703$_{\pm.002}$} \\
NCNC & \rev{\best{.949}$_{\pm.004}$} & \rev{\best{.949}$_{\pm.009}$} & \rev{.882$_{\pm.002}$} & \rev{.770$_{\pm.003}$} & \rev{.598$_{\pm.001}$} & \rev{.712$_{\pm.006}$} \\
LPFormer & \rev{\second{.907}$_{\pm.002}$} & \rev{.924$_{\pm.011}$} & \rev{.920$_{\pm.012}$} & \rev{\second{.783}$_{\pm.006}$} & \rev{\second{.613}$_{\pm.003}$} & \rev{\best{.728}$_{\pm.003}$} \\
\rowcolor{OursRow}\method{}, $\alpha=0$ & \rev{.893$_{\pm.004}$} & \rev{.893$_{\pm.005}$} & \rev{.792$_{\pm.006}$} & \rev{.640$_{\pm.004}$} & \rev{.514$_{\pm.001}$} & \rev{.531$_{\pm.005}$} \\
\rowcolor{OursRow}\method{}, with the PSE & \rev{.881$_{\pm.004}$} & \rev{.868$_{\pm.006}$} & \rev{.847$_{\pm.000}$} & \rev{.662$_{\pm.001}$} & \rev{.546$_{\pm.002}$} & \rev{.612$_{\pm.004}$} \\
\bottomrule
\end{tabular}
\end{center}
\end{table*}

\rev{\textbf{Drug--target interaction.} We repeat the evaluation on the four DTI families of \Cref{sec:dti-main}. For every outer fold of the nested protocol (\Cref{app:node-dti}) we retrain the two configurations that the fold's validation selected, the flow alone and the flow with the PSE, with the same seeds, and score them and the positive-only baselines of \Cref{tab:dti-full} on three negative sets: the fold's own test negatives, degree-corrected non-interactions of the same number, and degree-matched non-interactions, drawn as above with drugs and targets on their own sides and excluding every known interaction and every pair used in selection. On the standard negatives the retrained models reproduce the nested ROC-AUC of every fold to within $10^{-4}$. \Cref{tab:degree-aware-dti} reports the result. The standard DTI negatives are as degree-biased as those of the link graphs (a mean endpoint-degree sum of $34.2$ for the Enzyme test positives against $8.5$ for its standard negatives), but here the flow keeps its ranking: the validation-selected \method{} loses $0.018$ to $0.055$ on Enzyme, Ion channel, and GPCR and $0.043$ to $0.077$ on Nuclear receptor, staying at $0.777$ to $0.946$, whereas the weighted profile loses $0.06$ to $0.19$, the PSE alone falls to $0.296$ to $0.584$, below $0.5$ on GPCR and Nuclear receptor with degree-corrected negatives, and Deep SVDD / OCGNN falls to $0.460$ to $0.763$. The drug and target similarity profiles carry pair information, and the DTI results do not rest on degree. The flow alone is the more robust of the two settings: with the PSE, \method{} loses $0.05$ to $0.09$ under degree correction, and on Nuclear receptor, where validation selects the PSE in $59\%$ of the folds, the validation-selected row is $0.028$ below the flow alone ($0.811$ against $0.839$). Fewer than $0.2\%$ of the degree-matched negatives fall back to a degree-corrected draw for lack of an unseen pair in the same bins.}

\begin{table*}[t]
\caption{\rev{\textbf{Drug--target interaction on standard, degree-corrected, and degree-matched non-interactions.} Test ROC-AUC $\uparrow$ over the folds of the nested protocol, mean $\pm$ population standard deviation over the three seeds; the standard block is recomputed with the same code as the other two and its means agree with \Cref{tab:dti-full}. The validation-selected row is the nested-selection row of \Cref{tab:dti-main-revised}, and the two settings it selects between are listed below it. Best in \textbf{bold}, second \underline{underlined} within each block. The last block gives the mean endpoint-degree sum (training degrees) of the test positives and of each negative set.}}
\label{tab:degree-aware-dti}
\begin{center}
\small
\setlength{\tabcolsep}{4pt}
\begin{tabular}{lcccc}
\toprule
Method & Enzyme & Ion channel & GPCR & Nuclear receptor \\
\midrule
\rowcolor{GroupRow}\multicolumn{5}{l}{\textit{Standard non-interactions}} \\
Feature cosine & \rev{.545$_{\pm.000}$} & \rev{.510$_{\pm.000}$} & \rev{.477$_{\pm.000}$} & \rev{.484$_{\pm.000}$} \\
Weighted profile & \rev{.758$_{\pm.000}$} & \rev{.709$_{\pm.000}$} & \rev{.790$_{\pm.000}$} & \rev{.738$_{\pm.000}$} \\
PSE-only & \rev{.798$_{\pm.000}$} & \rev{.825$_{\pm.000}$} & \rev{.661$_{\pm.000}$} & \rev{.487$_{\pm.007}$} \\
Deep SVDD / OCGNN & \rev{.798$_{\pm.008}$} & \rev{.805$_{\pm.005}$} & \rev{.732$_{\pm.006}$} & \rev{.554$_{\pm.021}$} \\
\rowcolor{OursRow}\method{} (validation-selected) & \rev{\best{.963}$_{\pm.002}$} & \rev{\second{.966}$_{\pm.000}$} & \rev{\best{.954}$_{\pm.001}$} & \rev{\second{.854}$_{\pm.006}$} \\
\rowcolor{OursRow}\method{}, $\alpha=0$ & \rev{\best{.963}$_{\pm.002}$} & \rev{\best{.967}$_{\pm.001}$} & \rev{\best{.954}$_{\pm.001}$} & \rev{.853$_{\pm.004}$} \\
\rowcolor{OursRow}\method{}, with the PSE & \rev{\second{.948}$_{\pm.002}$} & \rev{.962$_{\pm.000}$} & \rev{\second{.924}$_{\pm.001}$} & \rev{\best{.855}$_{\pm.003}$} \\
\rowcolor{GroupRow}\multicolumn{5}{l}{\textit{Degree-corrected non-interactions}} \\
Feature cosine & \rev{.503$_{\pm.000}$} & \rev{.514$_{\pm.000}$} & \rev{.477$_{\pm.000}$} & \rev{.486$_{\pm.000}$} \\
Weighted profile & \rev{.630$_{\pm.000}$} & \rev{.578$_{\pm.000}$} & \rev{.602$_{\pm.000}$} & \rev{.650$_{\pm.000}$} \\
PSE-only & \rev{.511$_{\pm.001}$} & \rev{.562$_{\pm.001}$} & \rev{.438$_{\pm.002}$} & \rev{.296$_{\pm.007}$} \\
Deep SVDD / OCGNN & \rev{.735$_{\pm.008}$} & \rev{.656$_{\pm.010}$} & \rev{.563$_{\pm.012}$} & \rev{.460$_{\pm.030}$} \\
\rowcolor{OursRow}\method{} (validation-selected) & \rev{\best{.945}$_{\pm.003}$} & \rev{\second{.943}$_{\pm.001}$} & \rev{\second{.899}$_{\pm.002}$} & \rev{\second{.811}$_{\pm.013}$} \\
\rowcolor{OursRow}\method{}, $\alpha=0$ & \rev{\best{.945}$_{\pm.003}$} & \rev{\best{.952}$_{\pm.001}$} & \rev{\best{.900}$_{\pm.002}$} & \rev{\best{.839}$_{\pm.009}$} \\
\rowcolor{OursRow}\method{}, with the PSE & \rev{\second{.894}$_{\pm.003}$} & \rev{.911$_{\pm.001}$} & \rev{.834$_{\pm.000}$} & \rev{.793$_{\pm.006}$} \\
\rowcolor{GroupRow}\multicolumn{5}{l}{\textit{Degree-matched non-interactions}} \\
Feature cosine & \rev{.505$_{\pm.000}$} & \rev{.509$_{\pm.000}$} & \rev{.480$_{\pm.000}$} & \rev{.475$_{\pm.001}$} \\
Weighted profile & \rev{.651$_{\pm.000}$} & \rev{.613$_{\pm.001}$} & \rev{.619$_{\pm.001}$} & \rev{.675$_{\pm.002}$} \\
PSE-only & \rev{.583$_{\pm.001}$} & \rev{.584$_{\pm.001}$} & \rev{.524$_{\pm.001}$} & \rev{.538$_{\pm.002}$} \\
Deep SVDD / OCGNN & \rev{.763$_{\pm.008}$} & \rev{.692$_{\pm.010}$} & \rev{.628$_{\pm.010}$} & \rev{.607$_{\pm.009}$} \\
\rowcolor{OursRow}\method{} (validation-selected) & \rev{\best{.945}$_{\pm.003}$} & \rev{\second{.946}$_{\pm.001}$} & \rev{\best{.902}$_{\pm.002}$} & \rev{\second{.777}$_{\pm.008}$} \\
\rowcolor{OursRow}\method{}, $\alpha=0$ & \rev{\best{.945}$_{\pm.003}$} & \rev{\best{.953}$_{\pm.001}$} & \rev{\best{.902}$_{\pm.002}$} & \rev{.767$_{\pm.007}$} \\
\rowcolor{OursRow}\method{}, with the PSE & \rev{\second{.910}$_{\pm.003}$} & \rev{.919$_{\pm.000}$} & \rev{\second{.850}$_{\pm.001}$} & \rev{\best{.779}$_{\pm.007}$} \\
\rowcolor{GroupRow}\multicolumn{5}{l}{\textit{Mean endpoint-degree sum}} \\
Test positives & \rev{34.2} & \rev{31.4} & \rev{17.6} & \rev{6.3} \\
Standard non-interactions & \rev{8.5} & \rev{10.6} & \rev{7.3} & \rev{3.8} \\
Degree-corrected & \rev{34.3} & \rev{28.4} & \rev{17.7} & \rev{7.7} \\
Degree-matched & \rev{33.3} & \rev{29.6} & \rev{17.1} & \rev{5.8} \\
\bottomrule
\end{tabular}
\end{center}
\end{table*}

\rev{\textbf{Decisions from positives alone.} By \Cref{prop:pmi} the score is the posterior log-odds up to $\log\{\pi\zeta_w/(1-\pi)\}$, so a calibrated probability needs the class prior $\pi$, which positives alone do not identify \citep{10.1145/1401890.1401920}. What positives do give is control of recall: the flow score is a log-density contrast with an absolute scale, so a threshold can be set as a quantile of the scores of held-out validation positives. We retrain the selected flow configuration ($\alpha=0$) with the validation positives held out, as in model selection, set the threshold $\tau_q$ at the $q$-quantile of their scores, and report the test recall and the false-positive rate on the sampled test non-edges at $q\in\{0.02,0.05,0.10,0.20,0.50\}$, i.e.\ at target recall $1-q$. \Cref{tab:thresholds} reports the result. The target recall is met on test to within $0.03$ on seven of eight graphs; on DISEASES the test recall falls short ($0.882$ at a target of $0.95$), because validation positives score higher than test positives there. At a target recall of $0.80$ the false-positive rate on the other seven graphs is $0.14$ to $0.64$, whatever the ranking gives. Recall is controlled from positives alone; the false-positive rate is not, and controlling it needs unlabeled or negative pairs at evaluation time.}

\begin{table*}[t]
\caption{\rev{\textbf{Decision thresholds set from held-out positives alone.} The flow ($\alpha=0$) retrained with the validation positives held out; the threshold is the $q$-quantile of their scores. Each cell is test recall\,/\,false-positive rate on the sampled test non-edges at target recall $1-q$, mean over the three reported seeds; ROC-AUC is that of the retrained model.}}
\label{tab:thresholds}
\begin{center}
\small
\setlength{\tabcolsep}{4pt}
\begin{tabular}{lcccccc}
\toprule
 & & \multicolumn{5}{c}{Target recall $1-q$} \\
\cmidrule(lr){3-7}
Dataset & ROC-AUC & $0.98$ & $0.95$ & $0.90$ & $0.80$ & $0.50$ \\
\midrule
Cora & \rev{.904} & \rev{.982\,/\,.697} & \rev{.959\,/\,.500} & \rev{.900\,/\,.327} & \rev{.796\,/\,.149} & \rev{.501\,/\,.024} \\
CiteSeer & \rev{.919} & \rev{.980\,/\,.571} & \rev{.949\,/\,.409} & \rev{.896\,/\,.256} & \rev{.813\,/\,.142} & \rev{.519\,/\,.010} \\
UMLS & \rev{.904} & \rev{.979\,/\,.586} & \rev{.946\,/\,.440} & \rev{.905\,/\,.332} & \rev{.822\,/\,.183} & \rev{.496\,/\,.023} \\
WN18RR & \rev{.642} & \rev{.964\,/\,.929} & \rev{.933\,/\,.828} & \rev{.877\,/\,.702} & \rev{.771\,/\,.579} & \rev{.507\,/\,.334} \\
DISEASES & \rev{.913} & \rev{.951\,/\,.483} & \rev{.882\,/\,.228} & \rev{.816\,/\,.119} & \rev{.661\,/\,.054} & \rev{.295\,/\,.011} \\
Drug--Disease & \rev{.636} & \rev{.985\,/\,.956} & \rev{.952\,/\,.895} & \rev{.905\,/\,.804} & \rev{.804\,/\,.640} & \rev{.502\,/\,.298} \\
PPI & \rev{.821} & \rev{.987\,/\,.830} & \rev{.958\,/\,.598} & \rev{.912\,/\,.461} & \rev{.813\,/\,.300} & \rev{.506\,/\,.117} \\
Ohmnet & \rev{.812} & \rev{.980\,/\,.911} & \rev{.950\,/\,.784} & \rev{.901\,/\,.609} & \rev{.803\,/\,.359} & \rev{.500\,/\,.066} \\
\bottomrule
\end{tabular}
\end{center}
\end{table*}

\rev{\textbf{A calibration map from positives alone.} With the true prior plugged into the score, the contrast ranks well but is overconfident: on the eight link graphs the expected calibration error (ECE, 15 bins) of $\sigma(r_1 + \log\{\pi/(1-\pi)\})$ is $0.06$ to $0.75$. We therefore fit a temperature and bias, $\sigma(a\,r_1 + b)$, from positives alone: $15\%$ of the training positives are held out, the flow is trained on the rest, and the map is fitted on the held-out positives against their recombination (second endpoints permuted, known edges removed), so no pair is ever labeled a non-edge; at test time the fitting-sample prior is replaced by the known one. \Cref{tab:calibration-posonly} reports the result. On Cora, CiteSeer, UMLS, and DISEASES the held-out positives are separable from their recombination (ROC-AUC $0.87$ to $0.96$ on the fitting sample), the map is a temperature of $2$ to $9$, and ECE falls to $0.03$ to $0.05$, with lower Brier score and negative log-likelihood. On WN18RR the map is nearly flat, and on Drug--Disease, PPI, and Ohmnet the score does not separate a positive from its recombination (ROC-AUC $0.52$ to $0.54$), so the fitted map degenerates to the constant prior and its low ECE is that of a constant predictor. These are the graphs on which the degree-aware evaluation above finds little pair information beyond endpoint degree, which recombination preserves: positive-only calibration is available exactly where the score carries pair information, and the recombination fit itself marks the boundary.}

\begin{table*}[t]
\caption{\rev{\textbf{Positive-only calibration.} ECE, Brier score, and negative log-likelihood (NLL) on the test candidates at the known prior, uncalibrated $\to$ with the map fitted on held-out positives against their recombination; the fitted temperature $1/a$; and the ROC-AUC of $r_1$ on the fitting sample. Mean over seeds 1--3; the flow ($\alpha=0$) trained on $85\%$ of the training positives.}}
\label{tab:calibration-posonly}
\begin{center}
\scriptsize
\setlength{\tabcolsep}{3pt}
\begin{tabular}{lcccccccc}
\toprule
 & Cora & CiteSeer & UMLS & WN18RR & DISEASES & Drug--Dis. & PPI & Ohmnet \\
\midrule
ECE & \rev{.332 $\to$ .040} & \rev{.328 $\to$ .049} & \rev{.121 $\to$ .027} & \rev{.482 $\to$ .056} & \rev{.062 $\to$ .028} & \rev{.749 $\to$ .000} & \rev{.372 $\to$ .001} & \rev{.253 $\to$ .077} \\
Brier & \rev{.318 $\to$ .125} & \rev{.317 $\to$ .116} & \rev{.106 $\to$ .060} & \rev{.484 $\to$ .202} & \rev{.064 $\to$ .054} & \rev{.721 $\to$ .083} & \rev{.364 $\to$ .096} & \rev{.253 $\to$ .185} \\
NLL & \rev{3.41 $\to$ .40} & \rev{4.79 $\to$ .37} & \rev{.34 $\to$ .20} & \rev{7.02 $\to$ .61} & \rev{.58 $\to$ .20} & \rev{9.35 $\to$ .30} & \rev{4.62 $\to$ .34} & \rev{6.97 $\to$ .56} \\
Temperature $1/a$ & \rev{6.3} & \rev{8.9} & \rev{2.1} & \rev{85} & \rev{4.7} & \rev{$\infty$} & \rev{$\infty$} & \rev{$\infty$} \\
Fitting-sample ROC-AUC & \rev{.870} & \rev{.873} & \rev{.870} & \rev{.680} & \rev{.964} & \rev{.536} & \rev{.520} & \rev{.540} \\
\bottomrule
\end{tabular}
\end{center}
\end{table*}

\end{document}